\documentclass{article}

\usepackage{iclr2027_conference,times}
\usepackage{amsmath,amssymb,amsthm,mathtools}
\usepackage{bm}
\usepackage{booktabs}
\usepackage{enumitem}
\usepackage{xcolor}
\usepackage{microtype}
\usepackage{dsfont}
\usepackage{url}
\usepackage{hyperref}
\hypersetup{hidelinks}
\usepackage{algorithm}
\usepackage{algorithmic}
\usepackage{subcaption}

\usepackage{graphicx}
\usepackage{tikz}
\usepackage{wrapfig}

\usetikzlibrary{
    arrows.meta,
    positioning,
    calc,
    shapes.geometric,
    shapes.misc
}

\usepackage{multirow}
\usepackage{titlesec}

\titlespacing*{\paragraph}
  {0pt}
  {0pt}
  {1em}

\setcitestyle{sort&compress}
\definecolor{citationblue}{RGB}{40,80,140}
\hypersetup{
    colorlinks=true,
    citecolor=citationblue,
    linkcolor=citationblue,
    urlcolor=citationblue
}

\newtheorem{theorem}{Theorem}
\newtheorem{proposition}{Proposition}

\newtheorem{remark}{Remark}
\newtheorem{definition}{Definition}

\newcommand{\E}{\mathbb{E}}

\newcommand{\R}{\mathbb{R}}

\newcommand{\Y}{\mathcal{Y}}

\newcommand{\method}{\textsc{MA-BED}}

\DeclareMathOperator*{\argmin}{argmin\,}

\title{
Beyond Terminal Objectives: Bayesian Experimental Design with Multistep Actions \& Losses}

\author{Tom Rossa, Sahel Iqbal \& Tom Rainforth \\
Department of Statistics, University of Oxford \\
\texttt{\{tom.rossa,sahel.iqbal,rainforth\}@stats.ox.ac.uk}
}

\iclrfinalcopy

\begin{document}
\maketitle

\begin{abstract}
% TODO: (Sahel) Stability over long rollouts is now claimed as a secondary contribution. We can revisit this once we know the results of the 500-step experiment.
%\looseness=-1
Existing loss-driven Bayesian experimental design (BED) methods learn policies that target a terminal loss evaluated at a fixed end point.
We argue that this terminal formulation is ill-suited to cases where we can take intermediary actions or our experiment endpoint is unknown.
To address this, we introduce \method{}~(Multistep Action-BED), which extends the loss-driven BED formulation to include intermediary actions and losses throughout the acquisition trajectory. 
This assignment of value to incomplete trajectories allows us to encourage the data to be as informative as possible at every stage of the experiment, such that we are encouraged to learn quickly.
%, rather than only requiring our data to be sufficient to solve our problem at a fixed endpoint.
In turn, this allows us to support problems where separate actions must be taken during acquisition, and problems with unknown, stochastic, or adaptively chosen experiment endpoints.
%, where no single terminal point is the right one to optimize for. 
The intermediate signal additionally shortens credit assignment, stabilizing optimization over long rollouts. Indeed, because of the practical training benefits this provides, we find \method{} not only improves intermediate decisions compared with terminal-loss baselines on target tracking, adaptive stopping, and classical design problems, 
it can also improve the terminal decisions for longer rollouts.
%whenever the experimental rollout length is sufficiently long.
\end{abstract}

%\vspace{-3pt}
\section{Introduction}
\label{sec:introduction}
%\vspace{-3pt}

Collecting data requires committing to design decisions before knowing what the resulting experiments will reveal. Bayesian experimental design~(BED) targets designs that maximize the value of the information they are expected to provide for a downstream inferential, prediction, or decision problem~\citep{lindley1956measure, chaloner1995bayesian,huan_optimal_2024,rainforth2024modern}.
In sequential settings, this choice must itself adapt to what has already been observed, and recent policy-based approaches therefore learn entire design strategies that enable fast, adaptive, and non-myopic decision making at deployment~\citep{foster2021dad,ivanova2021idad,huan2016sequential}. In parallel, recent developments have begun to move BED beyond generic information-acquisition criteria, allowing designs to be optimized directly for the downstream actions and loss that ultimately matter~\citep{filstroff2021targeted, huang2024amortized, huang2026loss, rossa2026actionbed, go2026goal}.

\looseness=-1
Across this otherwise diverse literature, one structural assumption is almost invariably shared: the loss is evaluated at a single point, with actions only taken at the end of a trajectory whose length is fixed in advance.
We highlight that many sequential decision problems are not naturally expressed in this form.
In some, actions and losses accrue throughout. For example, in tracking, the goal is to maintain an 
estimate of an object's state as noisy observations arrive, and every
intermediate estimate carries its own loss~\citep{kreucher2007information,
hurtado2008adaptive}. In others, the 
endpoint of the experiment is not known when the policy is trained, 
because costs or data availability are uncertain, or we adaptively stop once sufficient evidence has accrued.
%and we are unsure when our budget will be reached,
%because collection stops adaptively once sufficient evidence has accrued, or
%simply because an experiment is interrupted. 
Such settings arise, for example, in adaptive clinical trials and biostatistics~\citep{pallmann2018adaptive}, environmental and epidemiological 
monitoring~\citep{CASE2024102329,kang2016bayesian}
%monitoring~\citep{kang2016bayesian, fairley2022surveillance, CASE2024102329}, 
and active sensing and robotics~\citep{hero2011sensor, jones2013receding}.

\looseness=-1
Terminal evaluation also makes policies harder to learn: sparse, delayed reward gives long credit-assignment paths and weak gradient signal, a difficulty that grows with the horizon and which is well documented in reinforcement learning~(RL)~\citep{ng1999policy, andrychowicz2017hindsight}. Consequently, existing policy-based BED methods have rarely been successfully applied to problems with more than a few dozen experiment steps~\citep{rossa2026actionbed}, even when using telescoping tricks and RL techniques to aid training~\citep{huang2024amortized,huang2025aline,iqbal2024nesting,huang2026efficientadaptivedataacquisition,blau2022rlbed}.

% In most policy-based BED formulations, the entire acquisition trajectory is evaluated through a criterion defined at a prescribed terminal horizon $T$. This terminal perspective creates two related but distinct problems. First, it makes long-horizon policies increasingly difficult to learn: the influence of early designs on the objective must be propagated through many subsequent design--observation updates, leading to long credit-assignment paths and potentially poorly conditioned, high-variance, or weak gradient signals. Dense rewards and local utility increments have been explored to alleviate this difficulty, but largely within RL or policy-gradient formulations and for particular information-theoretic or terminal utilities \cite{blau2022rlbed,lim2022rldad,huang2025aline, huang2026efficientadaptivedataacquisition}. A general mechanism for providing intermediate supervision in loss-driven, differentiable BED remains comparatively underdeveloped.

To address these limitations, we introduce \method{}~(Multistep Action-BED), which extends the loss-driven BED formulation to include intermediary actions and losses throughout the acquisition trajectory, thereby explicitly assigning value to intermediate decisions. 
Specifically, rather than using only a single loss at a fixed trajectory endpoint, \method{} pairs every acquisition step with a separate action and
evaluates a corresponding intermediary loss, with the overall loss then formed by the accumulation of the per-step losses.
Building on the terminal loss-driven framework Action-BED~\citep{rossa2026actionbed}, \method{} then formulates a joint policy for designs and \emph{all} actions that maps from previous data to the next design decision and the intermediary action to be taken at that step.
This then allows the \method{} policy to be trained using fully end-to-end gradients of the expected overall loss, while providing supervision to this policy at each step of the rollout.

\looseness=-1
The upshot of this setup is first that \method{} provides a natural framework for expressing experimental design problems with intermediary actions, such as tracking problems.
Second, it allows us to work with dynamic endpoints and learn policies that provide anytime learning.
%and early stopping when needed~(by having part of the chosen intermediate actions be whether to stop or continue).
Finally, it can improve the training signal for policy training even in cases where we only care about the terminal reward, allowing better policies to be learned in practice.
In particular, we show theoretically that for any given terminal-only problem, there always exists a set of intermediate losses whose resulting multistep objective has the same Bayes-optimal policies as the original terminal-only problem, while allowing design decisions to be made greedily without backpropagating gradients through the trajectory.

We empirically confirm these benefits across three problems: target tracking, preference elicitation, and location-finding.
In each case we find that, not only does \method{} provide improved performance for intermediary actions and early stopping, but it also often improves performance on the terminal loss for long-horizon experiments without any notable increase in training costs.

\section{Background}
\label{sec:background}

\looseness=-1
\paragraph{Bayesian experimental design.}
BED~\citep{lindley1956measure, rainforth2024modern} provides a principled framework for selecting experiments to learn about an unknown quantity of interest or to inform some other downstream task. Let $\theta\sim p(\theta)$ denote latent variables of interest and let $\xi\in\Xi$ denote an experimental design. Given $\theta$ and $\xi$, an observation $y\in\Y$ is generated according to a probabilistic model $y \sim p(\cdot\mid \theta,\xi)$, which, together with the prior $p(\theta)$, defines the data-generating process.
% Classical BED has largely been formulated through \emph{expected uncertainty reduction} criteria, which quantify the expected reduction in uncertainty about $\theta$ induced by an experiment. A canonical example is the expected information gain (EIG), which measures the expected discrepancy between the prior and posterior distributions over $\theta$.
Classical BED has largely been formulated as a problem of reducing the expected uncertainty from the prior to the posterior for suitable uncertainty functions~\citep{DeGroot1962, dawid1998coherent}. A canonical example is the expected information gain~(EIG)~\citep{lindley1956measure}, which uses Shannon entropy.

\paragraph{Sequential and policy-based BED.}
In sequential BED, experiments are selected adaptively as observations are collected. At step $t$, the experimenter has access to the history
$h_{t-1}
\coloneq
\{(\xi_1,y_1),\ldots,(\xi_{t-1},y_{t-1})\}$,
 $h_0 \coloneq \emptyset$,
%\looseness=-1
and selects the next design according to a data-acquisition policy $\xi_t = \pi_d(\cdot\mid h_{t-1})$. The corresponding observation is then generated from $y_t \sim p(\cdot\mid \theta,\xi_t,h_{t-1})$,
and the history is augmented as $h_t=(h_{t-1},(\xi_t,y_t))$. Rather than solving a new design optimization problem after every observation, \emph{policy-based BED} amortizes the adaptive experimental strategy into a parameterized policy $\pi_d$ trained over simulated trajectories \citep{foster2021dad,ivanova2021idad,blau2022rlbed,lim2022rldad, iqbal2024nesting, dong_variational_2025, bracher_jadai_2025, huang2025aline, huang2026efficientadaptivedataacquisition}. 
Compared with traditional iterative approaches, this dramatically reduces computation at deployment and often produces better designs by learning policies that plan ahead and avoid direct posterior inference.
For a prescribed horizon $T$, the policy is optimized according to the expected utility of the complete experimental trajectory, where the expectation is taken over the latent state, observations, and possibly stochastic design decisions induced by $\pi_d$. In classical formulations, the utility is most commonly information-theoretic, so that the policy is trained to collect observations that maximally reduce uncertainty, typically entropy, about $\theta$. 

\paragraph{Loss-driven BED.}
Many data-acquisition problems are ultimately driven by the need to make an explicit downstream decision~\citep{huang2024amortized,rossa2026actionbed,dawid1998coherent}. Let $\mathcal A$ denote an action space and let
$\ell:\mathcal A\times\Theta\times\mathcal H_T\to\mathbb R$
be a task-specific loss encoding the cost of taking action $a$ under latent state $\theta$ after observing history $h_T$. Given a design policy $\pi_d$, the Bayes-optimal terminal decision minimizes the posterior risk~\citep{berger1985statistical}, and its expected value before data acquisition defines the expected future loss (EFL),
\begin{equation}
    \operatorname{EFL}_{\ell}^{B,T}(\pi_d)
    :=
    \mathbb E_{p(h_T;\pi_d)}
    \left[
        \inf_{a\in\mathcal A}
        \mathbb E_{p(\theta\mid h_T)}
        \big[
            \ell(a,\theta,h_T)
        \big]
    \right],
\end{equation}
which can then be optimized to learn the policy.
This, though, can be computationally demanding due to the nested minimisation, and methods have generally relied on using losses that yield analytic~(but typically themselves intractable) optima~\citep{huang2026loss}, often coupled with learning amortized artifacts that help with the resulting nested estimation that must be performed.

Action-BED, introduced in \citet{rossa2026actionbed}, instead lifts this pointwise Bayesian decision problem to one of joint policy optimization by introducing an action policy
$\pi_a \in \Pi_a := \{\pi \mid \pi:\mathcal H_T\to\mathcal A\}$. Under the usual conditions ensuring the existence of Bayes decision rules, this yields%~\citep{},
\[
    \operatorname{EFL}_{\ell}^{B,T}(\pi_d)
    =
    \inf_{\pi_a \in \Pi_a}
    \mathbb E_{p(\theta)p(h_T\mid\theta;\pi_d)}
    \left[
        \ell\!\left(\pi_a(h_T),\theta,h_T\right)
    \right],
\]
so the design and action policies can be optimized jointly to yield loss-driven design policies. Note here that the downstream action is terminal and only evaluated after all data is collected.

\section{Multistep Action-BED}
\label{sec:multistep}

\looseness=-1
To address this restriction to terminal actions, we introduce \method{}, which extends loss-driven BED to settings
where task-relevant decisions are taken \emph{throughout} data acquisition,
rather than only once it is complete. 
The key idea will be to first allow for actions between each step of the data acquisition, with corresponding intermediate losses, and then to jointly learn a policy that both dictates how designs are chosen and maps from the data gathered so far to the intermediate action to take.

%\subsection{Trajectory-valued expected future loss}
\subsection{Decision-making Along the Acquisition Trajectory}
\label{sec:multistep-losses}

%Starting from the characterization of Bayes-optimal experimental policies as minimizers of an expected future loss (EFL) under a given belief model and task-specific loss, \cite{rossa2026actionbed} introduces an action policy $\pi_a$ to lift the nested optimization over downstream actions into a joint optimization over the data-acquisition policy $\pi_d$ and the policy governing the task-level decisions induced by the collected data. 
In the formulation of Bayes-optimal experimental policies as minimizers of an EFL, the loss captures the downstream consequences of data acquisition through the quality of the action taken to solve the task. However, the resulting class of data-gathering problems is all based on terminal actions.
%, as in most classical formulations of sequential BED, observations are actively collected with the objective of supporting a single downstream decision once the acquisition trajectory has been completed.

\looseness=-1
Many sequential decision problems also require task-relevant actions to be taken \emph{during} data acquisition. In addition to the sequence of experimental designs, we therefore consider a sequence of actions $a_{1:T} \in \prod_{t=1}^T \mathcal A_t$, where $a_t$ is taken after observing the outcome of the $t$-th experiment, based on the data available at this stage, $h_t\in\mathcal H_t$. The quality of the data then depends on the decisions it supports at multiple stages, rather than exclusively at the terminal step. This motivates replacing a single terminal loss by a trajectory-valued objective that assigns value to the sequence of decisions.

\begin{figure}[t]
    \centering
    \resizebox{\linewidth}{!}{% Okabe--Ito palette (colour-blind safe), plus a deep purple for theta
\definecolor{cDesign}{HTML}{0072B2}
\definecolor{cObs}{HTML}{009E73}
\definecolor{cDec}{HTML}{D55E00}
\definecolor{cTheta}{HTML}{6A3D9A}
\colorlet{fDesign}{cDesign!12}
\colorlet{fObs}{cObs!28}
\colorlet{fHist}{cObs!8}
\colorlet{fDec}{cDec!12}
\colorlet{fLoss}{cDec!5}

\begin{tikzpicture}[
    >=Latex,
    font=\Large,
    design/.style={draw=cDesign, fill=fDesign, line width=0.9pt, rectangle,
        minimum width=0.9cm, minimum height=0.75cm, inner sep=2pt},
    obs/.style={draw=cObs, fill=fObs, line width=0.9pt, circle,
        minimum size=0.9cm, inner sep=1pt},
    hist/.style={draw=cObs, fill=fHist, line width=0.6pt, circle, double, double distance=1.2pt,
        minimum size=0.9cm, inner sep=1pt},
    dec/.style={draw=cDec, fill=fDec, line width=0.9pt, rectangle,
        minimum width=0.9cm, minimum height=0.75cm, inner sep=2pt},
    loss/.style={draw=cDec, fill=fLoss, line width=0.9pt, chamfered rectangle,
        chamfered rectangle xsep=4pt, minimum height=0.75cm, inner xsep=1pt, inner ysep=3pt},
    latent/.style={draw=cTheta, fill=white, line width=1.4pt, circle,
        minimum size=1.0cm, inner sep=1pt},
    fwd/.style={->, line width=0.8pt},
    adapt/.style={->, dashed, draw=cDesign, line width=0.9pt},
    learn/.style={->, dotted, draw=cDec, line width=1.1pt},
    thetaedge/.style={->, draw=cTheta, line width=0.8pt}
]
\def\xsep{4.2}
\def\ytop{1.4}
\def\ymid{0}
\def\ybot{-1.6}
\def\yloss{-1.6}
\def\thetay{2.9}
\def\busY{2.2}
\def\hoff{1.35}

\node[latent] (theta) at ({1.5*\xsep+0.72},\thetay) {$\theta$};

\node[design] (x1) at (0,\ytop) {$\xi_1$};
\node[obs]    (y1) at (0,\ymid) {$y_1$};
\node[hist]   (h1) at (\hoff,\ymid) {$h_1$};
\node[dec]    (a1) at (\hoff,\ybot) {$a_1$};
\node[loss, anchor=west] (l1) at ([xshift=0.25cm]a1.east) {$\ell_1(a_1, h_1, \theta)$};

\node[design] (x2) at (\xsep,\ytop) {$\xi_2$};
\node[obs]    (y2) at (\xsep,\ymid) {$y_2$};
\node[hist]   (h2) at ({\xsep+\hoff},\ymid) {$h_2$};
\node[dec]    (a2) at ({\xsep+\hoff},\ybot) {$a_2$};
\node[loss, anchor=west] (l2) at ([xshift=0.25cm]a2.east) {$\ell_2(a_2, h_2, \theta)$};

\node (dots1x) at ({2*\xsep},\ytop) {$\cdots$};
\node (dots1y) at ({2*\xsep},\ymid) {$\cdots$};
\node (dots1a) at ({2*\xsep+\hoff},\ybot) {$\cdots$};

\node[design] (xT) at ({3*\xsep},\ytop) {$\xi_T$};
\node[obs]    (yT) at ({3*\xsep},\ymid) {$y_T$};
\node[hist]   (hT) at ({3*\xsep+\hoff},\ymid) {$h_T$};
\node[dec]    (aT) at ({3*\xsep+\hoff},\ybot) {$a_T$};
\node[loss, anchor=west] (lT) at ([xshift=0.25cm]aT.east) {$\ell_T(a_T, h_T, \theta)$};

\foreach \x/\y/\h/\a in {x1/y1/h1/a1, x2/y2/h2/a2, xT/yT/hT/aT}{
    \draw[fwd] (\x) -- (\y);
    \draw[fwd] (\y) -- (\h);
    \draw[adapt] (\h) -- node[midway, right, text=cDesign] {$\pi_a$} (\a);
    %\draw[adapt] (\h) -- (\a);
}

\draw[fwd] (h1.east) -- (y2.west);
\draw[fwd] (h2.east) -- (dots1y.west);
\draw[fwd] (dots1y.east) -- (yT.west);

\foreach \h/\x in {h1/x2, h2/dots1x}{
  \draw[adapt] (\h.north) .. controls +(0.0,0.65) and +(-0.9,0.25) .. (\x.north west);
  \node[text=cDesign, anchor=south] at ([yshift=0.75cm]\h.north) {$\pi_d$};
}
%\foreach \h/\x in {h1/x2, h2/dots1x}{
%  \draw[adapt] (\h.north) .. controls +(0.0,0.65) and +(-0.9,0.25) .. (\x.north west);
%}

\draw[-, draw=cTheta, line width=0.8pt] (theta.south) -- (theta.south |- 0,\busY);
\draw[-, draw=cTheta, line width=0.8pt] (0.72,\busY) -- ({3*\xsep+0.72},\busY);
\foreach \n in {y1,y2,yT}{
    \draw[thetaedge] ([xshift=0.72cm]\n.center |- 0,\busY) -- ([xshift=0.72cm]\n.center |- 0,{\ymid+0.75}) -- (\n.north east);
}

\foreach \l/\a in {l1/a1, l2/a2, lT/aT}{
  \draw[learn] (\l.south west) .. controls +(-0.1,-0.65) and +(0.1,-0.65) .. (\a.south);
}

\node[anchor=east, text=cDesign] at (-0.6,\ytop) {Design};
\node[anchor=east, text=cObs]    at (-0.6,\ymid) {Observation / History};
\node[anchor=east, text=cDec]    at (-0.6,\ybot) {Decision};
\end{tikzpicture}}
    \vspace{-15pt}
    \caption{
    \looseness=-1
        \textbf{\method{} dependency structure.}
        \emph{Solid arrows} describe the construction of the experimental trajectory: a design $\xi_t$ generates an observation $y_t$, then appended together to the current history to form $h_t$. \emph{Dashed arrows} represent decisions produced from the current history by the joint policy: $h_t$ determines both the intermediate action $a_t$ and the next design $\xi_{t+1}$. Each action is evaluated through the stepwise loss $\ell_t$, and \emph{dotted arrows} indicate the learning signal propagated from this loss back through the rollout. The multistep objective aggregates these intermediate losses across the trajectory.
        }
    \vspace{-8pt}
    \label{fig:dependency-graph}
\end{figure}
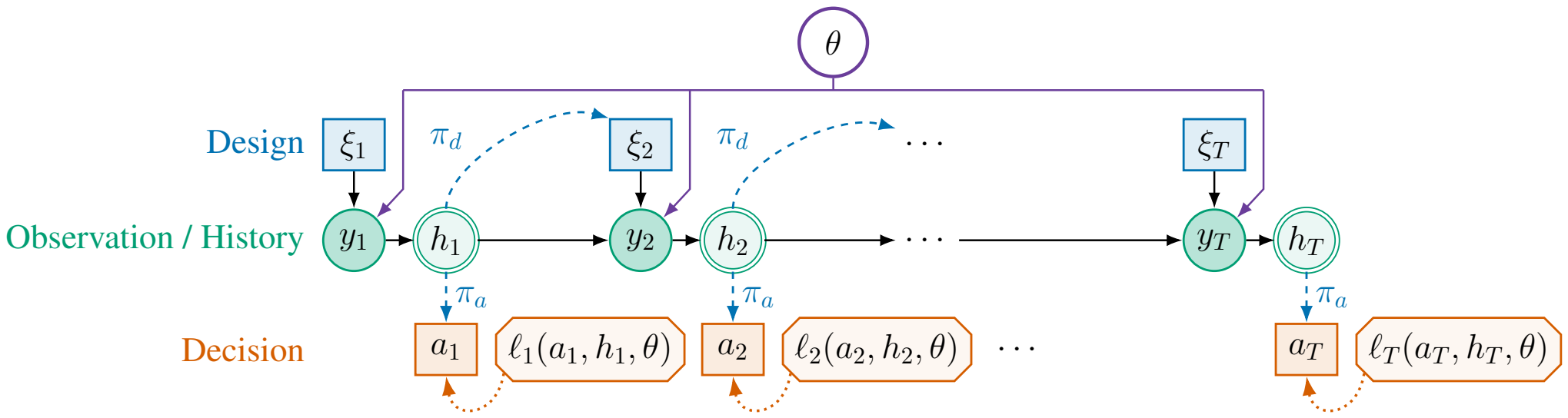

\begin{definition}[Multistep trajectory loss]
\label{def:multistep-loss}
Let $\ell
    \coloneq
    (\ell_t)_{t=1}^{T},
    \
    \ell_t:
    \mathcal A_t \times \Theta \times \mathcal H_t
    \to \mathbb R$,
be a family of measurable stage-wise losses, and let $\lambda \coloneq (\lambda_1,\ldots,\lambda_T) \in \mathbb R_+^T$ be a vector of non-negative temporal weights. The associated multistep trajectory loss is defined by
    \begin{equation}
    \label{eq:multistep-trajectory-loss}
        L_{\ell,\lambda}
        (a_{1:T},\theta,h_T)
        :=
        \sum\nolimits_{t=1}^{T}
        \lambda_t \,
        \ell_t(a_t,\theta,h_t).
        % , 
        % \quad
        % L_{\ell,\lambda}
        % :
        % \left(\prod\nolimits_{t=1}^{T}\mathcal A_t\right)
        % \times\mathcal H_T\times\Theta
        % \to\mathbb R.
    \end{equation}
\end{definition}
\vspace{-6pt}
\looseness=-1
Here, $\ell_t(a_t,\theta,h_t)$ measures the quality of the decision taken at step $t$, while $\lambda_t$ controls the relative importance of that stage; the terminal formulation is recovered by setting $\lambda_t=0$ for $t<T$. The latent state $\theta$ should be understood broadly: different losses may depend on different latent aspects of the underlying problem, which may coincide with model parameters or represent only task-relevant latent quantities. The dependence on $h_t$ further allows the loss to vary with the current information state. Figure~\ref{fig:dependency-graph} summarizes the sequential decision structure adopted by~\method{}, with the explicit dependencies between the components of the experimental rollout. 

Following Bayesian decision theory, the resulting objective for the design, or acquisition, policy, $\pi_d$,
is the expected multistep loss attained when, at each stage, a rational agent takes the Bayes-optimal action given the information acquired up to that point, yielding the \emph{multistep} EFL:
\begin{equation}
\label{eq:bayes-multistep-efl-pointwise}
\operatorname{EFL}^{B,\mathrm{MS}}_
{\ell,\lambda}
(\pi_d)
:=
\sum\nolimits_{t=1}^{T}
\lambda_t \,
\mathbb E_{p(h_t;\pi_d)}
\left[
\inf_{a_t\in\mathcal A_t}
\mathbb E_{p(\theta\mid h_t)}
\left[
\ell_t(a_t,\theta,h_t)
\right]
\right].
\end{equation}
Thus, the design policy is assessed by the quality of the Bayes-optimal decisions supported by the information it provides throughout the trajectory.

\subsection{Joint Optimization of the Multistep EFL}
\label{sec:method-obj}

The decision problem defined in~\eqref{eq:bayes-multistep-efl-pointwise} involves a collection of nested pointwise optimizations, one at each step of the acquisition. Following the policy-lifting principle of \cite{rossa2026actionbed}, we instead reformulate these optimizations as learning a set of measurable action policies acting directly on the gathered data. 
%Let the design policy $\pi_d\in\Pi_d$ sequentially map the history $h_t$ to the next experimental design, and let 
Specifically, we introduce a sequence of decision rules, or action policies, $\pi_a=(\pi_{a,t})_{t=1}^T\in\Pi_a^{1:T}$,
% with
% \[
%     \Pi_d
%     :=
%     \prod_{t=1}^T
%     \left\{
%         \pi_{d,t}:\mathcal H_{t-1}\to\Xi_t
%         \ \text{measurable}
%     \right\},
%     \qquad
%     \Pi_a^{1:T}
%     :=
%     \prod_{t=1}^T
%     \left\{
%         \pi_{a,t}:\mathcal H_t\to\mathcal A_t
%         \ \text{measurable}
%     \right\}.
% \]
% Hence 
such that $\xi_t=\pi_{d}(h_{t-1}), \ a_t=\pi_{a,t}(h_t)$, and each design and action depends only on the information available when it is taken. 
The co-optimisation of the resulting lifted multistep objective with respect to all policies now admits a Bayes-optimal design strategy for our problem, as formalized in the following result.
%We show that co-optimising all these policies yields a Bayes-optimal design strategy.
%, the pointwise problem in~\eqref{eq:bayes-multistep-efl-pointwise} admits the equivalent lifted representation.

\begin{proposition}[Multistep policy lifting]
\label{prop:multistep-policy-lifting-main}
Under standard measurability and integrability assumptions detailed in Appendix~\ref{app:multistep-efl-decomposition}, for any $\pi_d \in \Pi_d$ and any weights $\lambda \in \R^T_+$, 
\begin{align}
\label{eq:multistep-policy-lifting}
    \operatorname{EFL}^{B,\mathrm{MS}}_
    {\ell,\lambda}
    (\pi_d)
    &=\inf_{\pi_a\in\Pi_a^{1:T}}
    \operatorname{EFL}^{\mathrm{MS}}_
    {\ell,\lambda}
    (\pi_d,\pi_a), \\ 
    \text{where} \quad     
    \operatorname{EFL}^{\mathrm{MS}}_
    {\ell,\lambda}
    (\pi_d,\pi_a)
    &\coloneq
    \mathbb E_{p(\theta)p(h_T\mid\theta;\pi_d)}
    \left[
    \sum\nolimits_{t=1}^{T}
    \lambda_t
    \ell_t\left(
    \pi_{a,t}(h_t),\theta,h_t
    \right)
    \right].
\end{align}
Consequently, the joint optimization problem is $(\pi_d^B,\pi_a^B) \in \argmin_{ \pi_d\in\Pi_d,\, \pi_a\in\Pi_a^{1:T}} \operatorname{EFL}^{\mathrm{MS}}_{\ell,\lambda}(\pi_d,\pi_a)$.
\end{proposition}
% The policy lifting is applied at every stage of the acquisition trajectory: each pointwise Bayes-optimal action is replaced by a mapping $\pi_{a,t}:h_t\mapsto a_t$, allowing the acquisition and action policies to be optimized jointly over all horizons. 
We thus see that the resulting multistep objective is a weighted sum of horizon-specific EFLs, each evaluating the decision enabled by a successive prefix $h_t$ of the same acquisition trajectory. The proof, together with the decomposition into horizon-specific EFLs, is given in Appendix~\ref{app:multistep-efl-decomposition}.

%This leads naturally to the following joint optimization over both policies
%\begin{equation}
%\label{eq:joint-opt-multistep}
%(\pi_d^B,\pi_a^B)
%\in
%\argmin_{
%\pi_d\in\Pi_d,
%\pi_a\in\Pi_a^{1:T}
%}
%\operatorname{EFL}^{\mathrm{MS}}_
%{\ell,\lambda}
%(\pi_d,\pi_a).
%\end{equation}
In practice, we parameterize the policies as neural networks $\pi_d^\phi$ and $\pi_a^\psi$, with respective parameters $\phi$ and $\psi$.
% with $(\phi,\psi)\in\Phi\times\Psi$. 
In principle, one could use a separate action network at each stage, since each $\pi_{a,t}$ solves a stage-wise decision problem from the information available in $h_t$. Typically, and in our experiments, however, the same task is solved repeatedly as information accumulates, with successive histories forming extensions of the same acquisition trajectory. We therefore share action-policy parameters across horizons and use a single network that maps each $h_t$ to the corresponding action $a_t$. Other architectures are equally compatible with the framework, including stage-specific action networks or shared representations between $\pi_d^\phi$ and $\pi_a^\psi$ themselves. Architectural details are given in Appendix~\ref{app:architecture}.

We optimize the multistep objective with stochastic gradient-based methods, which require an unbiased estimate of its gradient. 
Assuming the observation model is differentiably reparameterisable~\citep{kingma2014autoencoding} and that the usual regularity conditions hold~\citep{mohamed_monte_2020}, we can use the pathwise estimator 
\begin{equation}
\label{eq:multistep-mc-gradient}
\widehat{\nabla}_{\phi,\psi}
=
\frac{1}{B}
\sum\nolimits_{b=1}^{B}
\nabla_{\phi,\psi}
\left[
\sum\nolimits_{t=1}^{T}
\lambda_t\,
\ell_t\!\left(
\pi_{a,t}^{\psi}(h_t^{(b)}),
\theta^{(b)},
h_t^{(b)}
\right)
\right],
\qquad
h_t^{(b)}
=
h_t(\theta^{(b)},\epsilon_{1:t}^{(b)};\phi),
\end{equation}
\looseness=-1
where ${(\theta^{(b)},\epsilon_{1:T}^{(b)})}_{b=1}^{B}$ are independent samples from $p(\theta)q(\epsilon_{1:T})$ and $q(\epsilon_{1:T})$ is a noise outsourcing distribution. 
Pathwise gradients propagate through the entire acquisition trajectory, and a single rollout therefore provides supervision at all horizons while preserving the non-myopic dependence of future designs on past observations; see Appendix~\ref{app:pathwise-grad-decomp} for full derivation of the pathwise gradient.
%derive the pathwise gradient estimator under this assumption. 
%This assumption is not essential: when it does not hold, 
When reparameterisation is not possible, score-function~(REINFORCE) estimators~\citep{williams1992reinforce} can be used instead. 

\section{Beyond Terminal Objectives}
\label{sec:beyond_terminal_objective}

\looseness=-1
Multistep objectives affect both \emph{what} sequential BED problems can represent and \emph{how} policies are optimized. 
We now discuss important aspects of each, and provide some associated theoretical insights.
%Valuing intermediate stages naturally extends the framework to online decision-making, adaptive-stopping, and uncertain-horizon settings, where decisions may be required before a fixed endpoint. Even for intrinsically terminal tasks, the same intermediate losses provide denser temporal supervision and can improve the optimization of long adaptive rollouts.

%We discuss these two roles in turn, emphasizing both the optimization mechanisms induced by intermediate supervision and the additional problem classes that become directly representable within \method{}.

\subsection{Beyond Fixed-Horizon Decision Problems}
\label{sec:new-multistep-problems}

%As discussed above, multistep supervision need not alter an underlying terminal decision problem: for a particular Bellman-consistent choice of intermediate losses, it provides an equivalent dense representation of the same terminal objective. The scope of \method{}, however, is deliberately broader. 

%General multistep losses assign decision-theoretic value to multiple prefixes of the acquisition trajectory, making them natural whenever utility is not concentrated at a single predetermined endpoint. This includes 
\method{} allows us to generalize from the standard experimental design setting to a more general notion of
\emph{online decision-making}, where actions must be taken repeatedly from the information available so far, as in adaptive tracking, sequential monitoring, or online prediction.
%In such settings, intermediate performance is itself part of the deployment objective and cannot, in general, be represented by a purely terminal loss.
An important special case of this is \emph{anytime decision-making}, where a single policy should perform well across a range of possible horizons rather than being specialised to one fixed budget. The weights $\lambda$ then encode the desired trade-off between performance at different stages of the rollout.  

Multistep objectives also arise naturally when the deployment horizon is uncertain. At deployment, if a decision is required at a single, but random, stopping time \(\tau\in\{1,\ldots,T\}\), then we set each $\lambda_t$ to the stopping probabilities $\mathbb P(\tau=t)$.
% \begin{equation}
%     \mathbb E_{p(\tau)p(\theta)p(h_\tau \mid \theta, \tau; \pi_d})\left[
%         \ell_\tau\!\left(
%             \pi_{a,\tau}(h_\tau),\theta,h_\tau
%         \right)
%     \right]
%     =
%     \sum_{t=1}^T
%     \mathbb P(\tau=t)\,
%     \operatorname{EFL}_{\ell_t}^{t}(\pi_d, \pi_a),
% \end{equation}
% which is exactly a multistep objective with $\lambda_t=\mathbb P(\tau=t)$. 
Alternatively, we can use \(\lambda_t = \mathbb P(\tau\geq t)\) if decisions incur losses continuously until a random interruption time.
%, the corresponding cumulative objective induces weights proportional to the survival probabilities \(\mathbb P(\tau\geq t)\). 

% Perhaps most interesting though is when we want to adaptively choose the stopping time ourselves.
% %Finally, the stopping time itself may be \emph{adaptive}: the experimenter can jointly decide what to acquire and when to stop. 
% The objective then trades decision quality against acquisition cost of further experiments, as in the recent optimal-stopping formulation of \cite{cheng2025optimal}. We consider this setting on one of our experimental tasks, stopping acquisition once the policy is sufficiently confident that a predefined threshold of performance has been reached. 

%favoring policies that reach useful decisions with as few experiments as necessary, as in the recent optimal-stopping formulation of \cite{cheng2025optimal}.

\subsection{Existence of terminal-problem-preserving intermediate losses}
%For inherently terminal problems, multistep supervision is more than a convenient optimization proxy. By the Bellman principle \cite{bellman1952theory}, a terminal sequential decision problem admits continuation values that summarize, at each history, the effect of all future observations and subsequent optimal decisions. These continuation values induce a particular sequence of intermediate losses $\ell^{\mathrm{BC}}$, for which densifying the objective does not change the underlying decision problem: the resulting multistep objective agrees with the terminal objective up to an additive constant and therefore has exactly the same optimal design policies,

%For inherently terminal problems, multistep supervision is more than a convenient optimization proxy. 
We now show that any terminal decision problem admits a series of non-trivial intermediary losses whose multistep objective $\operatorname{EFL}^{B,\mathrm{MS}}_{\ell,\lambda}(\pi_d)$ preserves the minima of the original terminal problem regardless of what temporal weights we use. In other words, dense intermediate supervision can, in principle, leave the terminal problem exactly unchanged, as formalized in the following result.

\begin{theorem}[Bellman-consistent intermediate losses]
\label{thm:bellman-consistent-main}
Let \((\pi_d^B,\pi_a^B)\) be Bayes-optimal for the terminal-only problem.
Retain the original terminal loss \(\ell_T\) at \(T\). For \(t<T\) use the next design \(\xi_{t+1}\) as the local action and define the Bellman-consistent intermediate losses for $0\leq t\leq T-1$ (with $h_0=\emptyset$):
%for \(t<T\) let \(\ell_t^{\mathrm{BC}}\) be 
\begin{align}
\ell_t^{\mathrm{BC}}(\xi_{t+1},\theta,h_t)
:=&~\mathbb{E}_{p(h_T\mid \theta,h_t,\xi_{t+1};\pi_d^B)}
\left[
\ell_T\!\left(\pi_a^B(h_T),\theta,h_T\right)
\right]
-
V_t^\star(h_t), \\
\mathrm{where} \quad V_t^\star(h_t) :=&~\inf_{\xi_{t+1}\in \Xi_{t+1}} \mathbb{E}_{p(\theta|h_t)p(h_T\mid \theta,h_t,\xi_{t+1};\pi_d^B)}
\left[
\ell_T\!\left(\pi_a^B(h_T),\theta,h_T\right)
\right],
\end{align}
is the optimal continuation value, and $p(h_T|\theta,h_t,\xi_{t+1};\pi_d^B)$ indicates the distribution on data if we choose design $\xi_{t+1}$ now and then follow the Bayes-optimal design policy of our original terminal-only problem thereafter.
%defined as above for \(t<T\), 
%and retain the original terminal loss \(\ell_T\) at \(T\). 
Then, for any non-negative temporal weights $(\lambda_1, \cdots, \lambda_T) \in \R^{T}_+$, with \(\lambda_T>0\),
\[
\argmin_{\pi_d\in\Pi_d} 
%\operatorname{EFL}^{B,\mathrm{MS}}_
%    {\ell_1^{\mathrm{BC}},\dots,\ell_{T-1}^{\mathrm{BC}},\ell_T,\lambda}
%    (\pi_d)
\left\{
\sum_{t=1}^{T-1}
\lambda_t\,
\mathbb{E}_{p(\theta,h_t;\pi_d)}
\left[
\ell_t^{\mathrm{BC}}\!\left(\pi_d(h_t),\theta,h_t\right)
\right]
+
\lambda_T\,
\operatorname{EFL}^{B,T}_{\ell_T}(\pi_d)
\right\}
=
\argmin_{\pi_d\in\Pi_d}
\operatorname{EFL}^{B,T}_{\ell_T}(\pi_d).
\]
Furthermore, the Bayes optimal design policy can be retrieved by greedily minimising the expected Bellman-consistent intermediate loss at each step,
\begin{align}
\label{eq:belman_policy}
    \pi_d^B(h_{t})
    \in
    \argmin_{\xi_{t+1} \in \Xi_{t+1}}
    \mathbb E_{p(\theta \mid h_{t})}
    \left[\ell_t^{\mathrm{BC}}(\xi_{t+1},\theta,h_t)\right], \quad \forall t \in \{0, \cdots, T-1\}.
\end{align}
%such that if $\lambda_t/\lambda_T \to \infty$, we recover a design problem that can be solved greedily at each step using the intermediate loss, while recovering the Bayes-optimal policy of the original terminal problem.
\end{theorem}
Although $\ell_0^{\mathrm{BC}}$ is not included in the multistep objective, it characterizes the optimal first design through the greedy condition in~\eqref{eq:belman_policy}. The terminal loss, which retains positive weight, already accounts for the first design's contribution to terminal suboptimality. A more comprehensive and formal version of this theorem, including the required regularity constraints and proof, is provided in Appendix~\ref{app:bellman-multistep}.

Theorem~\ref{thm:bellman-consistent-main} can be viewed as a decision-theoretic analogue of potential-based reward shaping \citep{ng1999policy}. Indeed, the posterior expected Bellman-consistent loss is the optimal Bellman advantage, corresponding to an expected increment of the optimal cost-to-go. However, unlike standard telescoping constructions, invariance holds for arbitrary  non-negative temporal weights because each conditional advantage is non-negative and vanishes under terminal-optimal policies. The result thus shows that dense intermediate supervision can, in principle, preserve the Bayes-optimal policies of the original terminal problem under arbitrary temporal weighting.
%The upshot of the result is that not only can, in principle, dense intermediate supervision leave the terminal problem exactly unchanged under arbitrary weighting of the intermediate losses, 
Moreover, the resulting formulation allows decisions to be made greedily, while maintaining Bayes-optimality of the original problem (which is equivalent to setting each $\lambda_t/\lambda_{t+1}\to \infty$ in the multistep formulation, as the next loss then always dominates future losses), thereby forgoing the need to backpropagate gradients between steps. 
%it can also produce a variant of the problem where decisions can be made greedily 

% The complete statement, assumptions, and proof are given in Appendix~\ref{app:bellman-consistent-sequence-loss}. Thus, dense intermediate supervision can, in principle, leave the terminal problem exactly unchanged: each intermediate loss measures the local excess terminal risk induced by the next design decision, and arbitrary non-negative reweighting of these terms preserves the Bayes-optimal design policies as long as the terminal objective retains positive weight.

\looseness=-1
This approach is not usually directly followed in practice as the required Bellman-consistent intermediate losses are generally intractable. 
%Moreover, exact Bellman shaping preserves the original terminal objective and therefore does not by itself remove the long end-to-end gradient paths discussed above. 
%Indeed, many existing RL-based BED approaches resort to myopic approximations of the original terminal loss problem~\citep{huang2025aline,huang2026efficientadaptivedataacquisition} because the true continuation values cannot be estimated with sufficient reliability.
However, introducing multistep losses when we only really care about the terminal action can now be viewed as tractable, decision-aware surrogates for this inaccessible stage-wise notion of terminal progress. They will generally alter the optimization problem unless they match the Bellman-consistent intermediate losses, but they can provide local supervision at intermediate horizons while remaining aligned with the downstream task if chosen appropriately. 

\subsection{Dense Supervision for Long-Horizon Terminal Objectives}
\label{sec:optimization}

\looseness=-1
A recurring empirical observation in policy-based BED is that performance deteriorates as the acquisition horizon increases \citep{foster2021dad,blau2022rlbed}.
%While recent loss-driven formulations alleviate some BED-specific difficulties associated with objectives such as expected information gain, they do not remove the more general optimization problems induced by long sequential computation graphs.
Similar issues arise across machine learning whenever supervision must propagate through many dependent transformations, motivating approaches based on denser or more local learning signals~\citep{ng1999policy, andrychowicz2017hindsight}. Our multistep formulation brings this principle to BED: intermediate losses shorten credit-assignment paths and reduce reliance on long products of rollout Jacobians, limiting the multiplicative attenuation or amplification of sensitivities that can lead to vanishing, exploding, or high-variance gradients. This can ease policy optimization and, as we show empirically, even improve terminal performance relative to methods that directly optimize the terminal loss. Appendix~\ref{app:multistep-gradients} formalizes this path-length effect.

In short, introducing intermediary losses if we only care about terminal performance introduces a trade-off between improving the signal-to-noise ratio of our gradients through providing shorter paths, and biasing the gradients away from the true objective.
Let $g_T=\nabla_\phi \mathcal J_T$, $g_A=\nabla_\phi \mathcal J_A$, $g_\beta=g_T+\beta g_A$, where $\mathcal J_T$ denotes the terminal EFL and $\mathcal J_A$ only collects the intermediate objectives.
Further, let $G_T$ and $G_A$ be stochastic estimators of $g_T$ and $g_A$, and $u=g_T/\|g_T\|$. For sufficiently small $\beta>0$, the signal-to-noise ratio along the terminal-gradient direction improves whenever
%, and define $\mu_A=u^\top g_A$, $V_T=\operatorname{Var}(u^\top G_T)$, and $C=\operatorname{Cov}(u^\top G_T,u^\top G_A)$. 
\begin{equation}
\label{eq:main-snr-condition}
\frac{u^\top g_A}{\|g_T\|} > \frac{\operatorname{Cov}(u^\top G_T,u^\top G_A)}{\operatorname{Var}(u^\top G_T)},
\end{equation}
with the difference between these terms indicating the level of improvement.
%auxiliary supervision can make the terminal-gradient signal more reliable. Projecting stochastic terminal and auxiliary gradients $G_T$ and $G_A$ onto the terminal-gradient direction, a first-order expansion of the corresponding signal-to-noise ratio around $\beta=0$ shows that adding a small amount of auxiliary supervision improves this SNR whenever
%\begin{equation}
%\label{eq:main-snr-condition}
%\frac{\langle g_T,g_A\rangle}{\|g_T\|^2}
%>
%\frac{
%\operatorname{Cov}\left(g_T^\top G_T,
%g_T^\top G_A\right)
%}{
%\operatorname{Var}\left(g_T^\top G_T\right)
%}.
%\end{equation}
The left-hand side measures the relative gain in terminally aligned signal, while the right-hand side captures the first-order increase in terminal-direction variance due to correlated gradient noise. Hence, multistep supervision is most useful when shorter credit-assignment paths contribute sufficiently aligned signal without introducing commensurate noise. See Appendices~\ref{app:gradient-alignment}--\ref{app:terminal-snr} for full derivations.

%Shorter paths alone, however, do not guarantee better terminal optimization: the resulting auxiliary gradients must remain compatible with the terminal task. Let $g_T=\nabla_\phi \mathcal J_T$, $g_A=\nabla_\phi \mathcal J_A$, $g_\beta=g_T+\beta g_A$, where $\mathcal J_T$ denotes the terminal EFL and $\mathcal J_A$ only collects the intermediate objectives. 
The multistep update remains a strict first-order descent direction for the terminal objective when
%\begin{equation}
%\label{eq:main-alignment-condition}
$\|g_T\|^2
+
\beta
\langle g_T,g_A\rangle
>0.$
%\end{equation}
Thus, aligned auxiliary gradients preserve terminal descent for any $\beta\geq0$, whereas conflicting gradients require a sufficiently small auxiliary weight. Moreover, under $L$-smoothness, Proposition~\ref{cor:finite_step_improvement} gives a stronger sufficient condition for a single exact multistep gradient update to achieve lower terminal loss than a terminal-only update. Together with the gradient-SNR condition above, these results provide diagnostics for assessing the potential terminal benefits of multistep supervision and heuristics for choosing $\beta$ and $(\lambda_t)_{t=1}^T$ based on gradient alignment and noise.

\section{Related Work}
\label{sec:related}

\looseness=-1
Policy-based BED is typically cast as a finite-horizon decision problem in which a design policy is learned by optimizing a terminal objective~\citep{foster2021dad, ivanova2021idad, hedman2025stepdad}. This objective is usually information-theoretic, though recent work targets downstream decision losses instead~\citep{filstroff2021targeted, huang2024amortized, huang2026loss, go2026goal, rossa2026actionbed}. Typically, only the terminal history is valued. The sequential OED framework of \citet{huan2016sequential} already accommodates cumulative stage utilities, but its solution relies on approximate dynamic programming and posterior-based value-function approximation. In contrast, \method{} directly incorporates intermediate downstream actions and losses, enabling joint end-to-end optimization of design and action policies without explicit posterior inference or Bellman recursion.
%\method{} changes the objective itself: by pairing every design with an intermediate action and loss, it covers problems where decisions are made as data arrive, or where there is no fixed endpoint.

% Such decompositions leave the terminal return intact and only change how the RL estimator assigns credit. By contrast, our framework promotes intermediate losses, allowing utility to be defined directly across multiple horizons rather than only at a fixed terminal step.

\looseness=-1
The \method{} formulation is closely related to partially observable Markov decision processes~\citep[POMDPs;][]{astrom1965optimal,aoki1967optimization,littman1995learning}. In particular, its sequential decision structure can be represented through composite actions $(a_t,\xi_{t+1})$, where $a_t$ determines the current decision loss and $\xi_{t+1}$ governs future observations. This mirrors POMDPs with information rewards~\citep[POMDP-IR;][]{spaan2015decision,satsangi2018exploiting}, which introduce prediction actions alongside sensing actions, and is closely related to belief-dependent reward formulations in $\rho$POMDPs~\citep{araya2010pomdp}. While these frameworks establish related decision-theoretic formulations, their solutions primarily rely on POMDP planning algorithms. \method{} instead casts these objectives within loss-driven BED and jointly learns amortized acquisition and decision policies through end-to-end optimization, avoiding explicit posterior inference and planning at deployment.

\looseness=-1
Several methods ease long-horizon training by telescoping a terminal information-theoretic objective into per-step increments used as dense rewards~\citep{blau2022rlbed, iqbal2024nesting, lim2022rldad, shen2023bayesian, shen2025variational, cheng2025optimal}, akin to reward shaping in RL~\citep{ng1999policy}. The increments sum back to the terminal quantity, so the optimal policy is unchanged, and benefits are only seen when using RL-based policy training, not end-to-end gradients.
Moreover, the construction does not extend to general decision losses and no intermediate actions are produced. Intermediate learning signals have also been used to jointly amortize adaptive design and posterior inference \citep{bracher_jadai_2025}. In contrast, in \method{}, dense supervision arises naturally from the decision problem itself through the explicit introduction of intermediate actions and their associated task-specific losses.

\looseness=-1
%\method{} also accommodates variable horizons. 
Optimal stopping in sequential design has a long history~\citep{haggstrom1966optimal}, and existing methods either decide only when to stop a fixed sampling process~\citep{rossell2013sequential}, derive stopping rules for a specific criterion such as cost-adjusted simple regret~\citep{xie2026costaware}, or jointly learn design and stopping policies for information-theoretic objectives~\citep{cheng2025optimal}. Unlike \citet{cheng2025optimal}, however, \method{} accommodates arbitrary decisions and losses. In addition, because the policy is trained to make a good decision at every step, the stopping criterion need not be fixed in advance, and can be an exhausted budget, interruption, or user-specified threshold on the confidence of the current action, chosen at deployment without retraining~(Section~\ref{sec:lf}).

% More broadly, long computational and temporal horizons have repeatedly motivated intermediate learning signals throughout machine learning. Recurrent neural networks exposed the difficulty of propagating gradients over long dependencies~\cite{bengio1994learning}, motivating gated architectures such as LSTMs~\cite{hochreiter1997long}; deep supervision introduced auxiliary intermediate objectives to shorten gradient paths in deep networks~\cite{lee2015deeply}; and reinforcement learning developed temporal-difference and reward-redistribution mechanisms to address delayed credit assignment~\cite{arjona2019rudder}. \method{} follows the same general principle of bringing informative supervision closer to earlier decisions, but does so within differentiable sequential experimental design, where intermediate losses can simultaneously improve long-horizon optimization and represent genuine decision utility at multiple acquisition horizons.

\section{Experiments}
\label{sec:experiments}

\looseness=-1
We evaluate \method{} across a range of complementary BED tasks that highlight the main benefits of multistep supervision. We first consider \emph{anytime} scenarios where decisions are needed during acquisition, including intrinsically online tasks, and stochastic deployment horizons. We then examine two secondary effects: whether better intermediate predictions reduce the number of acquisitions needed to reach a target accuracy, and whether multistep supervision can also improve terminal performance.  

%o illustrate the different benefits of multistep supervision discussed above. Our experimental study has three main objectives. First, we investigate problems for which intermediate actions are part of the natural deployment formulation itself. Second, we assess whether \method{} can improve performance on intrinsically terminal tasks as the experimental horizon grows, while incurring only limited additional computational cost under otherwise matched settings. Finally, we study whether multistep supervision improves temporal efficiency, allowing \method{} to reach a target downstream performance with fewer experiments.

%, including settings with unknown or stochastic acquisition horizons, adaptive early stopping, and online decision-making tasks in which actions must be produced throughout the rollout. 

\looseness=-1
\paragraph{Baselines and Experimental Protocol.} We compare \method{} against competitive policy-based BED baselines, including \textsc{Action-BED} and \textsc{DAD}~\citep{foster2021dad}, together with random design. Each method is trained on its native objective, with auxiliary action networks additionally trained when needed to evaluate downstream predictive performance. To ensure a fair comparison, we match training and evaluation protocols whenever possible, use conservative choices for \method{} when exact matching is not feasible, and keep the policy backbone architecture fixed across methods so that performance differences cannot be attributed to architectural or protocol discrepancies.

\subsection{Dynamic Tracking}
\label{sec:dynamic_tracking}

We consider a dynamic tracking problem in which predictions must be made \emph{during} data acquisition. Each episode is governed by latent parameters $\theta$ specifying the initial state and target dynamics, under which the target evolves stochastically in $\mathbb{R}^2$ according to a regime-switching motion model alternating between straight, left-turn, and right-turn dynamics. At each step $t$, the design policy places a sensor at $\xi_t\in\mathbb{R}^2$ and observes a noisy distance-dependent signal $y_t\in\mathbb{R}$. From the history available at that step, the action policy predicts the current target position, $\hat{x}_t=\pi_a(h_t)$. Since tracking naturally requires accurate predictions throughout the trajectory, we evaluate policies using
%\[
$\ell_{\mathrm{track}}^{MS}(\hat{x}, x)
=
\frac{1}{T}
\sum_{t=1}^{T}
||\hat{x}_t-x_t||_2^2$.
%\]
The task is therefore intrinsically online as the relevant quantity is the evolving state $x_t$, and a prediction must be made from every prefix $h_t$. This also makes EIG-based methods such as \textsc{DAD}, which target episode-level latent parameters $\theta$, less directly aligned with the deployment objective; full details are provided in Appendix~\ref{app:dynamic_tracking}.

Figure~\ref{fig:track_per_step} shows that \method{} achieves lower trajectory-averaged tracking loss $\ell_{\mathrm{track}}^{MS}$ than all baselines at every horizon, closely matching the oracle policy in weighted MSE. The cumulative excess-error curves further show that \method{} remains consistently closer to the oracle throughout acquisition, accumulating substantially less prediction error than competing policies as the rollout progresses. Together, these results show that multistep supervision enables the design policy to adapt its acquisition strategy to support accurate predictions throughout the trajectory. These improvements remain substantial across different levels of uncertainty in the target's initial position and velocity, as shown by the robustness ablation in Appendix Table~\ref{tab:tracking-initialization-robustness}.

%The per-step curves further show that this advantage holds throughout the rollout: \method{} yields lower average prediction error at essentially every step than the competing policy-based methods, and also achieves lower terminal error than \textsc{Action-BED} at all horizons except $T=50$. Together, these results show that multistep supervision improves the quality of decisions throughout acquisition.

%Figure~\ref{fig:track_per_step} shows that \method{} rapidly localizes the target and maintains low prediction error throughout the rollout, yielding substantially lower trajectory-averaged loss than the other policy-based methods across all horizons. The gap also tends to widen for longer rollouts, highlighting the increasing value of direct intermediate supervision as the acquisition horizon grows. Importantly, \method{} matches or improves the terminal error of \textsc{Action-BED} at all horizons except $T=50$, despite \textsc{Action-BED} being trained specifically for the terminal decision. Thus, multistep supervision enables accurate online decisions throughout acquisition without sacrificing terminal performance, and can even improve it. 
%The particle filter becomes stronger at longer horizons, but serves primarily as a model-based reference given its additional access to the realized dynamical parameters.

\begin{figure*}[t]
    \centering
    \includegraphics[width=0.96\textwidth]{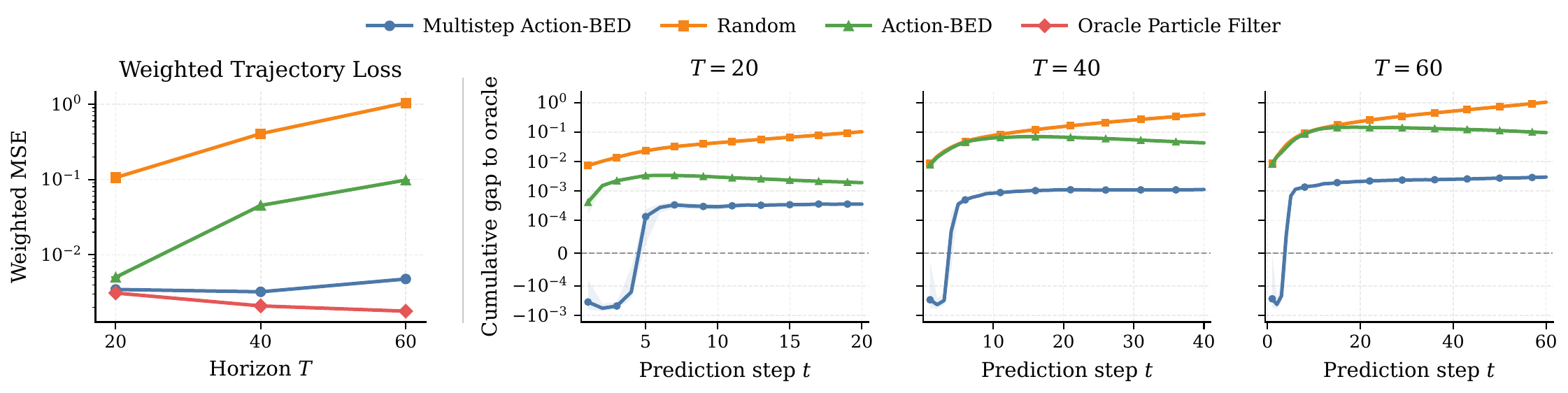}
    \caption{
    \textbf{Dynamic tracking performance across horizons.}
    Results are averaged over $10{,}000$ simulated trajectories. 
    \textbf{Left:} Trajectory-level tracking loss, $\ell_{\mathrm{track}}^{MS}$, obtained by uniformly averaging the prediction loss over all steps of the rollout.
    \textbf{Right:} Cumulative excess tracking error relative to the oracle, i.e., the average prediction-error gap accumulated up to each step $t$. The particle filter is a privileged-information oracle that uses the true dynamics and observation model.
    }
    \label{fig:track_per_step}
    \vspace{-0.5cm}
\end{figure*}

\subsection{Decision-Oriented CES with Stochastic Participation}

\looseness=-1
We next consider the Constant Elasticity of Substitution (CES) model, a standard BED benchmark \citep{foster2019variational,foster2021dad,kerrigan2025geometric,hedman2025stepdad,blau2022rlbed,huang2025aline}, originally introduced in behavioural economics to model substitution between goods \citep{arrow1961capital}. A participant has hidden preferences $\theta$ over baskets of three goods. At each step, the design policy presents a pair of baskets and observes the participant's relative preference, with the downstream goal of recommending a high-utility basket under a fixed budget $B$. We modify the standard CES setting so that the participant may leave after any step with constant dropout rate $q$; the departure time therefore determines a stochastic recommendation horizon. The objective is therefore the expected normalized regret at departure: as $q$ increases, useful recommendations must be obtained earlier because the participant is less likely to remain for later experiments. Full task and training details are given in Appendix~\ref{app:ces}.

\looseness=-1
Table~\ref{tab:ces-stochastic-horizon} shows that \method{} achieves the lowest expected normalized regret for every hazard rate considered. This indicates that accounting explicitly for when a recommendation may be required changes the optimal acquisition strategy: the policy must trade off refining the eventual recommendation against obtaining useful recommendations early enough to be presented before the participant leaves. This adaptation is visible as $q$ increases: \method{} becomes increasingly better compared to \textsc{Action-BED} and shifts information gathering toward earlier decisions when early departure is more likely. These gains are further confirmed across five independent training seeds, with larger average improvements over Action-BED than in the single-seed analysis and substantially lower training variability for \method{} (Appendix Table~\ref{tab:ces-seed-robustness}).
% These results show that \method{} adapts the acquisition policy itself to the deployment-time stopping distribution, rather than merely reweighting a fixed sequence of designs.

%Consistent with this interpretation, the per-step regret curves in Figure~\ref{fig:ces_per_step} show that, as $q$ increases, \method{} increasingly improves the early-stage recommendations relative to competing methods, reflecting designs that identify useful regions of the recommendation space more rapidly. Conversely, for small $q$, when departure is unlikely and its regret trajectory becomes close to that of \textsc{Action-BED}. 

\begin{table}[h]
\centering
\small
\caption{
\textbf{Stochastic-horizon CES ($T=10$).}
Expected normalized recommendation regret $(10^{-2})$ under the stopping-time distribution
induced by each participant dropout rate $q$.
}
\label{tab:ces-stochastic-horizon}
\begin{tabular}{lcccccc}
\toprule
Method
%& $q=0.01$
& $q=0.05$
& $q=0.1$
& $q=0.2$
& $q=0.3$
& $q=0.4$
\\
\midrule
    \textsc{Random}
    & $12.15 \pm 0.08$ & $13.80 \pm 0.09$ & $16.91 \pm 0.10$ & $18.97 \pm 0.12$ & $20.35 \pm 0.13$ \\

    \textsc{DAD}
    & $8.69 \pm 0.05$ & $12.95 \pm 0.06$ & $19.42 \pm 0.09$ & $23.90 \pm 0.12$ & $26.54 \pm 0.14$ \\

    \textsc{Action-BED}
    & $1.66 \pm 0.01$ & $3.17 \pm 0.02$ & $6.21 \pm 0.04$ & $8.84 \pm 0.05$ & $11.46 \pm 0.07$ \\

    \method{}
    & $\mathbf{1.24 \pm 0.01}$ & $\mathbf{2.36 \pm 0.02}$ & $\mathbf{4.43 \pm 0.03}$ & $\mathbf{6.50 \pm 0.05}$ & $\mathbf{8.26 \pm 0.06}$ \\

    \bottomrule
\end{tabular}
\vspace{-0.5cm}
\end{table}

\subsection{Source Location Finding}
\label{sec:lf}

%Source location finding is a standard benchmark in the BED literature \cite{foster2021dad, ivanova2021idad, huang2025aline, blau2022rlbed, rossa2026actionbed, scorebed_angus}, inspired by the acoustic energy attenuation model of \cite{location}. The unknown parameter $\theta \in \mathbb{R}^{2\times d}$ encodes the locations of two sources in a $d$-dimensional space. At each step $t$, a sensor is placed at a design $\xi_t$ and records a noisy aggregate of the signals emitted by the sources, whose intensities decay with their distance to the sensor. The goal is to learn an adaptive design policy that sequentially selects informative sensor locations so as to accurately recover the unknown source positions. Full details of the data-generating process, architectures, baselines, and training procedures are provided in Appendix~\ref{app:lf}.

%We train and evaluate using two decision losses: the standard \emph{Mean Squared Error} (MSE), and the \emph{Random-Horizon MSE} (RH-MSE), defined as the expected prediction error at a deployment stochastic horizon \(\tau\sim p(\tau)\). 

Source location finding is a standard BED benchmark \citep{foster2021dad, ivanova2021idad, huang2025aline, blau2022rlbed, rossa2026actionbed, scorebed_angus}, based on the acoustic energy attenuation model of \cite{location}. The unknown parameter $\theta\in\mathbb{R}^{2\times d}$ gives the locations of two sources in a $d$-dimensional space. At each step, the policy places a sensor at $\xi_t$ and observes a noisy aggregate signal whose intensity decays with distance to the sources. The objective is to sequentially select informative sensor locations so as to accurately predict both source positions, evaluated with the permutation-invariant MSE, $\ell^{MSE}$; full details are provided in Appendix~\ref{app:lf}.

%\vspace{1cm}

\begin{wrapfigure}{r}{0.48\linewidth}
    \centering
    \vspace{-1.1em}
    \includegraphics[width=0.4\textwidth]{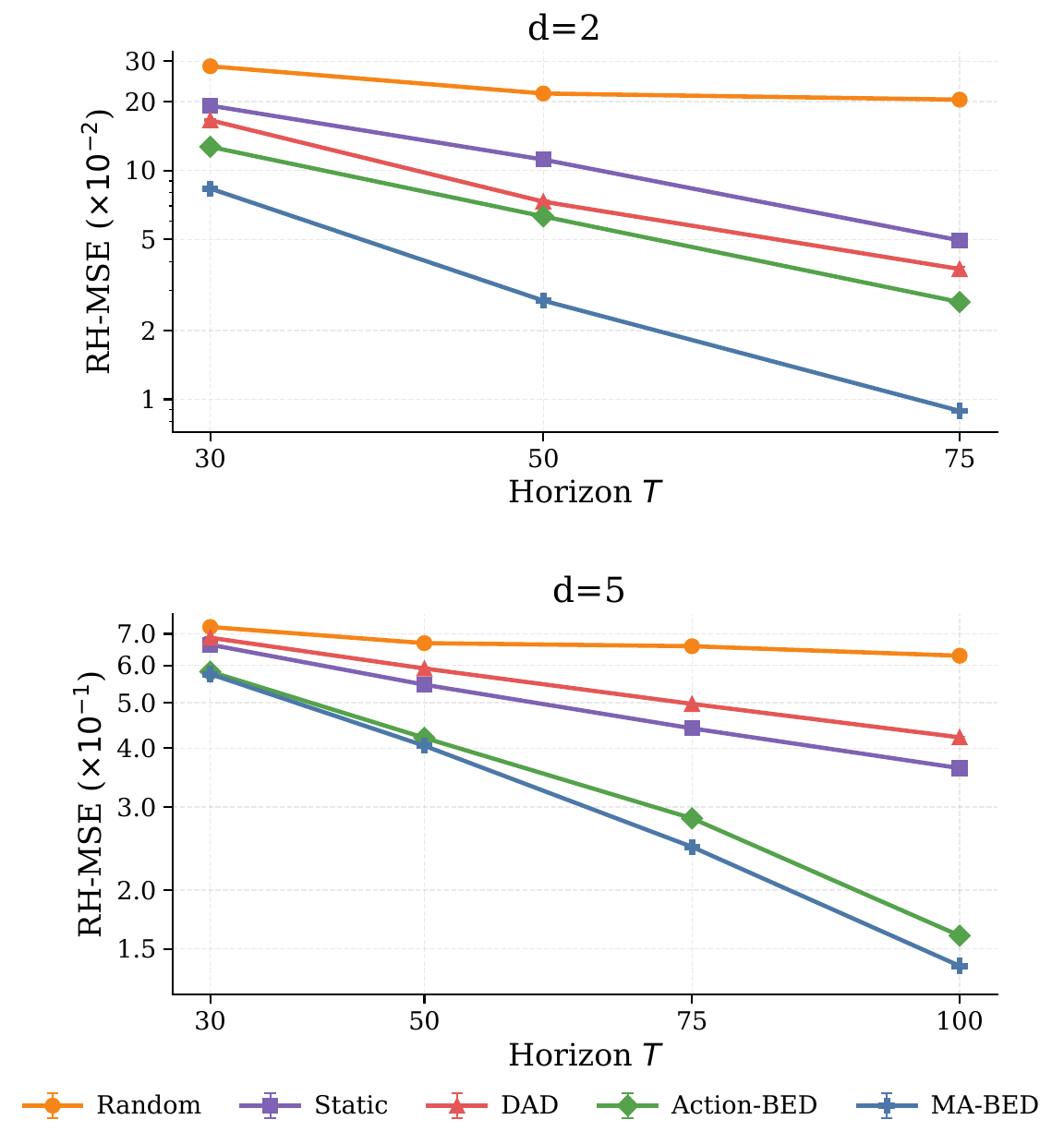}
     \caption{
        \textbf{Random-horizon MSE,  $\E_{\tau}[\ell^{MSE}_\tau]$.}
        Evaluates source-location prediction at a stochastic deployment horizon, averaged over $50{,}000$ rollouts per setting.
        }
    \label{fig:lf_rh_mse}
    \vspace{-1em}
\end{wrapfigure}

\paragraph{Anytime and Stochastic-Horizon Performance.}
We consider deployment at an exogenous stochastic horizon $\tau$, with $p(\tau=t)=\lambda_t\propto0.95^{T-t}$, and evaluate the corresponding \emph{Random-Horizon MSE} (RH-MSE), $\E_{\tau}[\ell^{MSE}_\tau]$. Figure~\ref{fig:lf_rh_mse} shows its evolution for varying horizons $T$ across dimensions $d$ and methods. \method{} achieves substantially lower RH-MSE throughout the considered settings, showing that multistep supervision learns policies that support effective predictions when the available experimental budget is uncertain. This comparison isolates the design strategy because each baseline is equipped with its own multistep action network, retrained on the trajectories induced by that policy with the same optimization budget used for policy training. The per-step losses reported in Appendix Figures~\ref{fig:lf_per_step_d2} and~\ref{fig:lf_per_step_d5} complement this analysis by showing that \method{} yields lower prediction error than the closest policy baseline, \textsc{Action-BED}, at nearly every step of the trajectory.

%with the advantage becoming systematic in the more challenging high-dimensional settings from $T\geq75$.

%We consider deployment with a stochastic horizon $\tau$, where the stopping time satisfies $p(\tau=t)=\lambda_t\propto 0.95^{T-t}$. The corresponding \emph{Random-Horizon MSE} (RH-MSE), $\mathbb{E}_{\tau}[\ell_\tau]$, measures the expected prediction error at the actual deployment horizon. This is precisely the objective induced by the multistep objective of \method{}, which achieves the lowest RH-MSE for every $(T,d)$ considered in Tables~\ref{tab:location-finding-d2} and~\ref{tab:location-finding-d5}. Importantly, this comparison controls for downstream prediction quality: each baseline receives its own multistep action network, conservatively retrained on their induced trajectories for as many optimization steps as the entire policy-training budget. The improvement therefore reflects the acquisition strategy itself rather than a stronger predictor. Consistent with this interpretation, figures~\ref{fig:lf_per_step_d2} and~\ref{fig:lf_per_step_d5} further report prediction loss at each step. \method{} consistently outperforms \textsc{Action-BED} throughout the rollout, reaching a given prediction accuracy with fewer acquisitions. Thus, multistep supervision produces policies that are not only effective at the terminal horizon, but also substantially better \emph{anytime} and under uncertain deployment budgets.

\begin{figure*}[t]
    \centering
    \includegraphics[width=0.9\textwidth]{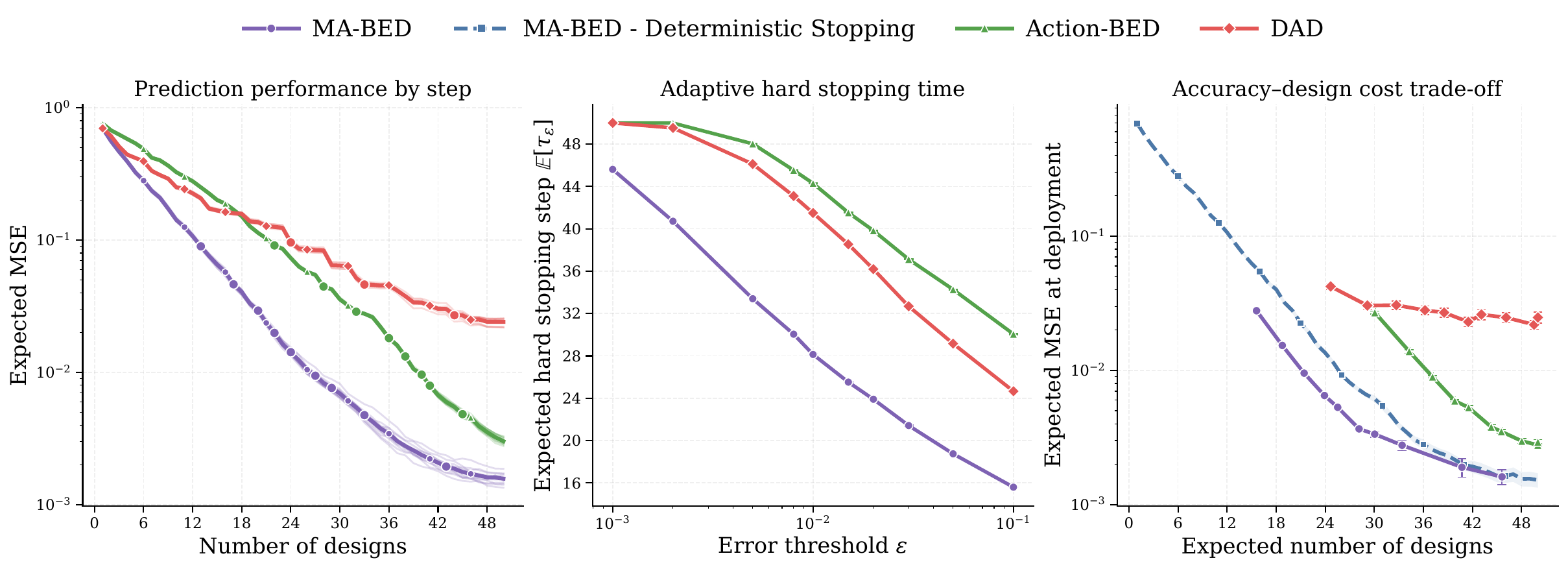}
     \caption{
        \textbf{Adaptive stopping for source location finding ($T=50, \ d=2$).}
        \textbf{Left:} expected prediction MSE versus acquisition step $t$; markers indicate, for each method and threshold $\epsilon$, the first fixed design count at which its mean MSE falls below $\epsilon$, without adaptive stopping.
        \textbf{Middle:} expected stopping time \(\mathbb{E}[\tau_{\epsilon,\delta}]\) of the adaptive stopping rule, shown as a function of the error threshold \(\epsilon\), for a fixed confidence level of \(0.95\).
        \textbf{Right:} accuracy--design-cost trade-off, reporting the expected deployment MSE versus expected number of designs under adaptive stopping. All methods use their learned confidence head; we additionally show \method{} without adaptive stopping as a reference.
        }
    \label{fig:lf-adaptive-stopping-time}
    \vspace{-1em}
\end{figure*}

\paragraph{Adaptive Time-Stopping for Cheaper Source-Location Identification.}
The previous results show that \method{} performs better on average at intermediate horizons, suggesting that multistep supervision puts greater pressure on the policy to reach accurate predictions earlier. We test this through adaptive stopping while keeping each design policy and its multistep action network frozen. On top of the resulting rollout trajectories, we train a confidence head to estimate $\operatorname{Pr}(\ell_t^{MSE} \leq \epsilon)$, and stop acquisition once this probability exceeds $1-\delta$. As a non-adaptive reference, we also evaluate \method{} at the first fixed acquisition step whose average prediction loss falls below each $\epsilon$. Across a range of target accuracies $\epsilon$, Figure~\ref{fig:lf-adaptive-stopping-time} shows that \method{} satisfies this stopping criterion substantially earlier than competing policies. This indicates that, within the diversity of trajectories induced by a fixed policy, prediction quality can be assessed adaptively and exploited to stop acquisition earlier on easier instances while allocating additional measurements to harder ones. Thus, the improved intermediate predictions learned by \method{} translate directly into a lower effective acquisition cost.

%We now exploit this property when the stopping time is itself determined online. We augment each policy and its multistep action network with a lightweight confidence network, trained from rollout histories to predict whether the current prediction error lies below a prescribed threshold $\epsilon$, and stop acquisition once this is predicted with confidence at least $1-\delta$. 

%reaches prescribed accuracy levels earlier and consequently requires fewer acquisitions for a given target accuracy. More importantly, adapting the stopping time to each realization further improves the performance--cost trade-off over fixed-horizon deployment: easy trajectories terminate early, while harder ones receive additional measurements, yielding lower average error for a given expected acquisition budget. Thus, \method{} naturally accommodates endogenous stopping times and can leverage its stronger intermediate predictions to further reduce the effective cost of data acquisition.

\paragraph{Long-Horizon Terminal Performance.}
As a secondary benefit, we examine whether \method{} also improves the final decision, despite not being designed specifically for terminal performance. Across increasingly challenging settings, with varying horizons $T$ and dimensions $d$, we evaluate the terminal performance with $\ell_T^{MSE}$. The terminal-MSE results reported in Appendix Tables~\ref{tab:location-finding-d2} and~\ref{tab:location-finding-d5} show that \method{} outperforms every baseline and, in particular, \textsc{Action-BED}, which directly optimizes the terminal objective, at all horizons for $d=2$ and at the longest horizons $T\in\{75,100\}$ for $d=5$. Thus, beyond improving intermediate predictions, multistep supervision can also lead optimization to better terminal solutions, with the benefit becoming most apparent for longer and more challenging rollouts. We observe similar improvements in both intermediate and terminal performance on a stochastic double-pendulum benchmark, further illustrating the benefits of multistep supervision in nonlinear dynamical systems (Appendix~\ref{app:double_pendulum}).

\paragraph{Ablations and Optimization Diagnostics.}
We further investigate the benefits of multistep supervision through four complementary analyses. First, to disentangle objective matching from dense supervision, we introduce a random-endpoint variant of \textsc{Action-BED} that samples a single training horizon from the deployment distribution, thereby optimizing the same multistep objective as \method{} in expectation, but without supervising every intermediate step. This improves RH-MSE over terminal-only training, often at the expense of terminal performance. However, \method{} consistently achieves lower RH-MSE, demonstrating additional benefits from dense supervision (Appendix Tables~\ref{tab:location-finding-d2} and \ref{tab:location-finding-d5}). To better understand why multistep supervision can also improve terminal performance, we monitor the alignment of auxiliary gradients with the terminal gradient and the relative gradient SNR throughout training. Both the terminal-descent and SNR conditions introduced in Section~\ref{sec:optimization} hold during the first $75\%$ of training, when \method{} converges faster and achieves lower terminal MSE. These quantities thus provide useful diagnostics for assessing whether intermediate losses are beneficial to terminal optimization (Appendix Table~\ref{tab:gradient_diagnostics}). Temporal weighting also controls the trade-off between late-horizon and intermediate supervision. Varying $\lambda_t\propto\gamma^{T-t}$, we find that $\gamma=0.6$ achieves the lowest terminal MSE among the tested schedules, but all choices lead to an improvement over \textsc{Action-BED} in terms of terminal loss; see Appendix Table~\ref{tab:lf-weights-ablation}. Finally, we investigate RL-based optimization of the \method{} objective, finding that a direct adaptation of RL-BOED~\citep{blau2022rlbed} substantially underperforms our end-to-end pathwise implementation (see Appendix Table~\ref{tab:rl_ablation}).

%We first study how policy-based BED methods scale to increasingly long adaptive rollouts in a purely terminal setting, evaluating all methods solely by the final permutation-invariant Mean Squared Error (MSE) over source locations. Sequential policy optimization becomes increasingly difficult with rollout length and dimension, and existing work has largely focused on moderate horizons, with recent experiments reaching $T=50$ \cite{huang2026efficientadaptivedataacquisition}. We therefore vary only the horizon $T$ and spatial dimension $d$, keeping all other settings fixed. For $d=2$, Table~\ref{tab:location-finding-d2} shows that \method{} achieves the best terminal performance at every horizon, including against \textsc{Action-BED}, which directly optimizes the terminal objective; for $d=5$, the same holds at the longest horizons, $T\in{75,100}$ (Table~\ref{tab:location-finding-d5}). Thus, even when only the terminal decision matters, intermediate supervision can improve the terminal solution reached by optimization, especially when the horizon increases. These gains persist across five independent training runs (Table~\ref{tab:lf-seed-robustness}) and require little to no additional design-policy training cost relative to \textsc{Action-BED} (Table~\ref{tab:lf-training-time}). The latter also highlights the favorable scaling of the loss-driven formulation with horizon compared with EIG-based \textsc{DAD}, whose optimization cost grows rapidly with $T$ and becomes impractical for sufficiently long rollouts under our compute budget.

\paragraph{Robustness and Computational Cost.}
Across five independent training seeds, we confirm consistent improvements in RH-MSE and terminal gains most pronounced in two-dimensional and longer-horizon experiments. \method{} generally exhibits lower variability than \textsc{Action-BED}, suggesting improved training stability (Appendix Table~\ref{tab:lf-seed-robustness}). These gains come at little to no additional training cost under matched optimization budgets (Appendix Table~\ref{tab:lf-training-time}).

\section{Conclusion}
\label{sec:conclusion}

\looseness=-1
We introduced \method{}, a loss-driven framework that extends policy-based BED from fixed terminal decisions to trajectory-valued objectives defined throughout data acquisition. This broader formulation enables adaptive design in settings where useful decisions must be made during the rollout or where the deployment horizon is uncertain. Across our experiments, \method{} supports accurate online decisions and adapts acquisition to uncertain deployment horizons, illustrating how multistep objectives broaden the range of sequential decision problems accessible to policy-based BED. As an additional empirical benefit, intermediate supervision can also facilitate optimization when the underlying task remains purely terminal. In our long-horizon experiments, \method{} yields stronger intermediate predictions and, in challenging regimes, improved terminal performance, suggesting that multistep supervision can also facilitate the training of long adaptive acquisition policies.

\section*{AI Use Statement}

Generative AI tools were used during the preparation of this work to assist with improving the clarity of the manuscript, to double-check the correctness of the mathematical derivations and proofs, and to assist with the implementation and debugging of parts of the experimental code. All AI-assisted code was reviewed and tested against the intended experimental procedures, while the final versions of all mathematical derivations and proofs were directly written and checked by the authors. The authors take full responsibility for the complete content of the paper, including all text, mathematical claims, and experimental results. 

\section*{Reproducibility Statement}

We provide the information required to reproduce both the theoretical and empirical results of this work in the appendices. Appendices~\ref{app:multistep-efl-decomposition}--\ref{app:multistep-gradients} state the assumptions used in our theoretical analysis and provide the complete derivations and proofs of the results presented in the main text. Appendix~\ref{app:architecture} specifies the neural architectures used for the design and action policies. Appendix~\ref{app:experimental_details} provides the full experimental setup for each task, including the data-generating processes, loss functions, baseline definitions, model architectures, exact environment parameters, optimization hyperparameters, training procedures, and evaluation protocols. We also report the computational resources used for the experiments and additional robustness and computational-cost results. The code implementing \method{}, the baselines, and all experiments will be made publicly available upon publication to facilitate reproduction of the reported results.

%\newpage
%\bibliographystyle{unsrtnat}
\bibliographystyle{apalike}
\bibliography{references}

\newpage
\appendix

\section{Decision-Theoretic Interpretation of the Multistep Objective}
\label{app:multistep-efl-decomposition}

This section formalizes two complementary aspects of the multistep objective. We first show that the pointwise Bayes decision problem induced by each history can be lifted to an admissible action policy under standard measurable-selection conditions. We then show that the multistep expected future loss decomposes as a weighted sum of horizon-specific EFLs, and consequently of their Bayes counterparts.

\subsection{Lifting Bayes-Optimal Problems to Multistep Action Policies}
\label{app:multistep-policy-lifting}

We first lift the collection of pointwise Bayes decision problems arising at the different acquisition horizons to an optimization over measurable multistep action policies. At any fixed horizon, this is the same measurable-selection argument used to relate Bayes-optimal actions and action policies in the Action-BED formulation \citep{rossa2026actionbed}. We apply this result to each experimental prefix and then show that the resulting problems can be lifted jointly.

\paragraph{Per-horizon decision problems.}
Fix an admissible design policy $\pi_d \in \Pi_d$.  For $h\in\mathcal H_t$, define the conditional risk
\begin{equation}
\label{eq:prefix-conditional-risk}
    L_t(a,h)
    :=
    \mathbb E\!\left[
        \ell_t(a,\theta,h)
        \mid h_t=h
    \right],
    \qquad a\in\mathcal A_t ,
\end{equation}
and the corresponding pointwise Bayes value
\begin{equation}
\label{eq:prefix-pointwise-bayes-risk}
    B_t(h)
    :=
    \min_{a\in\mathcal A_t} L_t(a,h).
\end{equation}

\paragraph{Regularity assumptions.}
For every $t\in\{1,\ldots,T\}$, we assume that:
\begin{enumerate}
    \item $\mathcal H_t$ is a standard Borel space and $\mathcal A_t$ is a non-empty compact metric space equipped with its Borel $\sigma$-algebra;

    \item $L_t:\mathcal A_t\times\mathcal H_t\to\mathbb R$ admits a jointly measurable version and, for every $h\in\mathcal H_t$, $a\mapsto L_t(a,h)$ is lower semicontinuous;

    \item the expectations below are well defined. A convenient sufficient condition is the existence of an integrable envelope $m_t$ such that
    \[
        |\ell_t(a,\theta,h_t)|
        \leq
        m_t(\theta,h_t)
        \qquad
        \text{for all }a\in\mathcal A_t,
        \qquad
        \mathbb E[m_t(\theta,h_t)]<\infty .
    \]
\end{enumerate}
These conditions ensure that the Bayes correspondence $h \mapsto \argmin_{a\in\mathcal A_t} L_t(a,h)$ is non-empty and admits a measurable selector. In particular, defining
\begin{equation}
\label{eq:measurable-prefix-policy-class}
    \Pi_{a,t}^{\mathrm{meas}}
    :=
    \left\{
        \pi_{a,t}:\mathcal H_t\to\mathcal A_t
        \;:\;
        \pi_{a,t}\text{ measurable}
    \right\},
\end{equation}
there exists
$\pi_{a,t}^{B}\in\Pi_{a,t}^{\mathrm{meas}}$ satisfying
\[
    \pi_{a,t}^{B}(h)
    \in
    \argmin_{a\in\mathcal A_t}L_t(a,h)
\]
for $p(h_t;\pi_d)$-almost every $h$. Accordingly, the standard single-horizon lifting gives
\begin{equation}
\label{eq:single-prefix-lifting}
    \mathbb E_{p(h_t;\pi_d)}
    \left[
        \min_{a\in\mathcal A_t}L_t(a,h_t)
    \right]
    =
    \min_{\pi_{a,t}\in\Pi_{a,t}^{\mathrm{meas}}}
    \mathbb E_{p(h_t;\pi_d)}
    \left[
        L_t(\pi_{a,t}(h_t),h_t)
    \right].
\end{equation}

We now lift these pointwise problems jointly across all horizons. Define the multistep action-policy class
\begin{equation}
\label{eq:multistep-measurable-policy-class}
    \Pi_a^{1:T}
    :=
    \prod_{t=1}^{T}
    \Pi_{a,t}^{\mathrm{meas}},
    \qquad
    \pi_a
    =
    (\pi_{a,1},\ldots,\pi_{a,T}).
\end{equation}

\begin{proposition}[Multistep policy lifting, full statement of Proposition~\ref{prop:multistep-policy-lifting-main}]
\label{prop:multistep-policy-lifting}
Under the assumptions above, for any fixed design policy $\pi_d \in \Pi_d$ and any weights $\lambda\in\mathbb R_+^T$,
\begin{equation}
\sum_{t=1}^{T}
\lambda_t \,
\mathbb E_{p(h_t;\pi_d})
\left[
    \min_{a_t\in\mathcal A_t}
    L_t(a_t,h_t)
\right]
\nonumber
=
\min_{\pi_a\in\Pi_a^{1:T}}
\sum_{t=1}^{T}
\lambda_t \,
\mathbb E_{p(h_t;\pi_d})
\left[
    L_t(
        \pi_{a,t}(h_t),
        h_t
    )
\right].
\label{eq:multistep-policy-lifting-dup}
\end{equation}
Equivalently,
\begin{align}
\sum_{t=1}^{T}
\lambda_t \
\mathbb E_{p(h_t;\pi_d)}
\left[
    \min_{a_t\in\mathcal A_t}
    \mathbb E_{p(\theta\mid h_t)}
    \left[
        \ell_t(a_t,\theta,h_t)
    \right]
\right]
=
\min_{\pi_a\in\Pi_a^{1:T}}
\sum_{t=1}^{T}
\lambda_t \
\mathbb E_{p(\theta)p(h_t\mid\theta;\pi_d)}
\left[
    \ell_t(
        \pi_{a,t}(h_t),
        \theta,
        h_t
    )
\right].
\label{eq:multistep-policy-lifting-expanded}
\end{align}
\end{proposition}

\begin{proof}
For each horizon $t$, the single-horizon lifting \eqref{eq:single-prefix-lifting} implies that every admissible $\pi_{a,t}$ satisfies
\[
    \mathbb E
    \left[
        L_t(\pi_{a,t}(h_t),h_t)
    \right]
    \geq
    \mathbb E
    \left[
        B_t(h_t)
    \right].
\]
Since $\lambda_t\geq0$, any $\pi_a\in\Pi_a^{1:T}$ therefore satisfies
\[
    \sum_{t=1}^{T}
    \lambda_t
    \mathbb E
    \left[
        L_t(\pi_{a,t}(h_t),h_t)
    \right]
    \geq
    \sum_{t=1}^{T}
    \lambda_t
    \mathbb E
    \left[
        B_t(h_t)
    \right].
\]
For every $t$, let $\pi_{a,t}^{B}$ be a measurable Bayes selector guaranteed by the assumptions above. Since
\[
    \pi_a^{B}
    :=
    (\pi_{a,1}^{B},\ldots,\pi_{a,T}^{B})
    \in
    \prod_{t=1}^{T}\Pi_{a,t}^{\mathrm{meas}},
\]
all horizon-specific lower bounds are attained simultaneously:
\[
    L_t(
        \pi_{a,t}^{B}(h_t),
        h_t
    )
    =
    B_t(h_t)
    \qquad
    p(h_t;\pi_d)\text{-a.s.}
\]
for every $t$. Hence
\[
    \min_{\pi_a\in\Pi_a^{1:T}}
    \sum_{t=1}^{T}
    \lambda_t
    \mathbb E
    \left[
        L_t(
            \pi_{a,t}(h_t),
            h_t
        )
    \right]
    =
    \sum_{t=1}^{T}
    \lambda_t
    \mathbb E
    \left[
        B_t(h_t)
    \right],
\]
which proves the result.
\end{proof}

\begin{remark}[Shared parametric action policies]
The lifting above is stated over the product class
$\Pi_a^{1:T}=\prod_t\Pi_{a,t}$, for which the horizon-specific decision
rules may be chosen independently. In our implementation, a single neural
network is shared across horizons, coupling these rules through common
parameters. This restricts the practical policy class but does not alter the
underlying decision-theoretic formulation; it only introduces a possible
approximation gap relative to the unrestricted Bayes optimum.
\end{remark}

\subsection{The Multistep Objective as a Sum of Horizon-Specific EFLs}
\label{app:prefix-efl-decomposition}

We now use the lifting result above to give a direct decision-theoretic interpretation of the multistep objective. For each horizon $t\in\{1,\ldots,T\}$, define the policy-based horizon-specific EFL as
\begin{equation}
\label{eq:prefix-efl}
\operatorname{EFL}^{t}_{\ell_t}
(\pi_d,\pi_{a,t})
:=
\mathbb E_{p(\theta)p(h_t\mid\theta;\pi_d)}
\left[
    \ell_t\!\left(
        \pi_{a,t}(h_t),\theta,h_t
    \right)
\right],
\end{equation}
and its Bayes counterpart as
\begin{equation}
\label{eq:prefix-bayes-efl}
\operatorname{EFL}^{B,t}_{\ell_t}
(\pi_d)
:=
\mathbb E_{p(h_t;\pi_d)}
\left[
    \min_{a_t\in\mathcal A_t}
    \mathbb E_{p(\theta\mid h_t)}
    \left[
        \ell_t(a_t,\theta,h_t)
    \right]
\right].
\end{equation}
Thus, $\operatorname{EFL}^{B,t}_{\ell_t}$ is the Bayes risk of the decision supported by the information collected up to horizon $t$. Recall that
\begin{equation}
\label{eq:appendix-ms-efl}
\operatorname{EFL}^{\mathrm{MS}}_
{\ell,\lambda}
(\pi_d,\pi_a)
:=
\mathbb E_{p(\theta)p(h_T\mid\theta;\pi_d)}
\left[
    \sum_{t=1}^T
    \lambda_t
    \ell_t\!\left(
        \pi_{a,t}(h_t),\theta,h_t
    \right)
\right].
\end{equation}

\begin{proposition}[Horizon-specific EFL decomposition]
\label{prop:multistep-efl-decomposition}
Assume the stage-wise losses are integrable. Then, for every admissible $(\pi_d,\pi_a)$,
\begin{equation}
\label{eq:multistep-efl-decomposition}
\operatorname{EFL}^{\mathrm{MS}}_
{\ell,\lambda}
(\pi_d,\pi_a)
=
\sum_{t=1}^T
\lambda_t\,
\operatorname{EFL}^{t}_{\ell_t}
(\pi_d,\pi_{a,t}).
\end{equation}

Under the regularity assumptions of Section~\ref{app:multistep-policy-lifting}, the corresponding Bayes
multistep EFL satisfies
\begin{equation}
\label{eq:bayes-multistep-efl-decomposition}
\operatorname{EFL}^{B,\mathrm{MS}}_
{\ell,\lambda}
(\pi_d)
=
\sum_{t=1}^T
\lambda_t\,
\operatorname{EFL}^{B,t}_{\ell_t}
(\pi_d),
\end{equation}
where
\[
\operatorname{EFL}^{B,\mathrm{MS}}_
{\ell,\lambda}
(\pi_d)
:=
\min_{\pi_a\in\Pi_a^{1:T}}
\operatorname{EFL}^{\mathrm{MS}}_
{\ell,\lambda}
(\pi_d,\pi_a).
\]
Consequently,
\begin{equation}
\label{eq:multistep-design-policy}
\pi_d^B
\in
\argmin_{\pi_d\in\Pi_d}
\sum_{t=1}^T
\lambda_t\,
\operatorname{EFL}^{B,t}_{\ell_t}
(\pi_d).
\end{equation}
\end{proposition}

\begin{proof}
By linearity of expectation,
\[
\operatorname{EFL}^{\mathrm{MS}}_
{\ell,\lambda}
=
\sum_{t=1}^T
\lambda_t\,
\mathbb E_{p(\theta)p(h_T\mid\theta;\pi_d)}
\left[
    \ell_t(
        \pi_{a,t}(h_t),\theta,h_t
    )
\right].
\]
Since the $t$-th loss depends on the full rollout only through its prefix $h_t$, marginalizing the law of $h_T$ onto $h_t$ gives
\[
\mathbb E_{p(\theta)p(h_T\mid\theta;\pi_d)}
\left[
    \ell_t(
        \pi_{a,t}(h_t),\theta,h_t
    )
\right]
=
\operatorname{EFL}^{t}_{\ell_t}
(\pi_d,\pi_{a,t}),
\]
which proves \eqref{eq:multistep-efl-decomposition}. Equation~\eqref{eq:bayes-multistep-efl-decomposition} then follows directly from Proposition~\ref{prop:multistep-policy-lifting}, and minimizing over $\pi_d$ yields \eqref{eq:multistep-design-policy}.
\end{proof}

Hence, the multistep objective admits a simple interpretation: it scalarizes the Bayes decision problems induced by the different experimental prefixes. The weights $\lambda_t$ specify the relative decision-theoretic value assigned to performing well after each amount of acquired information.

\newpage
\section{Bellman Structure of Terminal and Multistep EFLs}
\label{app:bellman-multistep}

We complement the prefix-EFL decomposition of Appendix~\ref{app:multistep-efl-decomposition} with a dynamic-programming interpretation of the resulting design problem \citep{bellman1952theory}. Throughout this section, we reason after optimization of the downstream actions. At each horizon \(t\), the action \(a_t\) is a readout of the current history \(h_t\): it does not affect subsequent designs or observations, and, as in Appendix~\ref{app:multistep-efl-decomposition}, the action problems are not jointly constrained across horizons. They can therefore be optimized separately, yielding the prefix Bayes risk
\begin{equation}
\label{eq:app-prefix-bayes-risk}
B_t(h_t)
:=
\inf_{a_t\in\mathcal A_t}
\mathbb E_{p(\theta\mid h_t)}
\left[
\ell_t(a_t,\theta,h_t)
\right].
\end{equation}
We assume throughout that the relevant conditional expectations are finite and that the required measurable minimizers exist.

\subsection{Bellman recursion for the multistep objective}

By Proposition~\ref{prop:multistep-efl-decomposition}, the Bayes multistep EFL associated with a design policy $\pi_d$ can be written as
\begin{equation}
\label{eq:app-ms-bayes-objective}
    \operatorname{EFL}^{B,\mathrm{MS}}_
    {\ell,\lambda}
    (\pi_d)
    =
    \mathbb E_{p(h_T;\pi_d)}
    \left[
        \sum_{t=1}^{T}
        \lambda_t B_t(h_t)
    \right].
\end{equation}
Hence, after optimizing the downstream decisions, the design problem is a finite-horizon sequential control problem with stage cost $\lambda_t B_t(h_t)$. For $t\in\{0,\ldots,T\}$, define the optimal continuation value
\begin{equation}
\label{eq:app-ms-value}
    V_t^{\mathrm{MS}}(h_t)
    :=
    \inf_{\pi_{d, t+1:T}}
    \mathbb E_{
        p(h_{t+1:T}\mid h_t;\pi_{d, t+1:T})
    }
    \left[
        \sum_{s=t+1}^{T}
        \lambda_s B_s(h_s)
    \right],
\end{equation}
where the infimum is over admissible continuation policies from steps \(t+1\) to \(T\), and \(V_T^{\mathrm{MS}}\equiv 0\). Here, \(p(h_{t+1:T}\mid h_t;\pi_{d,t+1:T})\)
denotes the continuation law obtained by initializing the acquisition process at the current history \(h_t\) and rolling it out autoregressively under the continuation policy. Since the complete history is itself an information state, no additional Markov assumption is required. The principle of optimality gives
\begin{equation}
\label{eq:app-ms-bellman}
    V_{t-1}^{\mathrm{MS}}(h_{t-1})
    =
    \inf_{\xi_t\in\Xi_t}
    \mathbb E_{
        p(h_t\mid h_{t-1},\xi_t)
    }
    \left[
        \lambda_t B_t(h_t)
        +
        V_t^{\mathrm{MS}}(h_t)
    \right].
\end{equation}
Thus, the multistep formulation admits the usual Bellman decomposition, with the prefix Bayes risks acting as the stage-wise decision costs.

\begin{remark}[Admissible design-policy class $\Pi_d$]
The Bellman principle need not hold for an arbitrary parametrized class $\Pi_d$. In particular, with parameter sharing across horizons, the continuation after $h_t$ cannot generally be optimized independently of the policy at other steps. We therefore define the value functions over admissible \emph{continuation policies}. The standard Bellman recursion applies whenever the policy class is closed under continuation and splicing.
\end{remark}

\subsection{Terminal objectives and self-consistency}
\label{app:terminal-self-consistency}

Consider now the terminal problem obtained by placing value only on the final decision,
\begin{equation}
\label{eq:app-terminal-objective}
    J_T(\pi_d)
    :=
    \operatorname{EFL}^{B,T}_{\ell_T}(\pi_d)
    =
    \mathbb E_{p(h_T; \pi_d)}
    \left[
        B_T(h_T)
    \right].
\end{equation}

\paragraph{Continuation values.} 
The optimal continuation value is given by
\begin{equation}
\label{eq:app-terminal-value}
    V_t^\star(h_t)
    :=
    \inf_{\pi_{d, t+1:T}}
    \mathbb E_{
        p(h_{t+1:T}\mid h_t;\pi_{d, t+1:T})
    }
    \left[
        B_T(h_T)
    \right],
    \qquad
    V_T^\star=B_T ,
\end{equation}
where the infimum is taken over admissible continuation policies. In particular, for the fixed initial history $h_0$, 
\begin{equation}
\label{eq:initial-value}
    V_0^\star(h_0) = J_T^\star := \inf_{\pi_d \in \Pi_d} J_T(\pi_d)
\end{equation}
The continuation values satisfy the Bellman recursion
\begin{equation}
\label{eq:app-terminal-bellman}
    V_{t-1}^\star(h_{t-1})
    =
    \inf_{\xi_t\in\Xi_t}
    \mathbb E_{
        p(h_t\mid h_{t-1},\xi_t)
    }
    \left[
        V_t^\star(h_t)
    \right].
\end{equation}
Equation~\eqref{eq:app-terminal-bellman} gives the usual self-consistency property of an optimal sequential design policy. In particular, an optimal policy may be chosen such that, at every history reached under that policy,
\begin{equation}
\label{eq:app-terminal-optimal-selector}
    \pi_{d}^B(h_{t-1})
    \in
    \argmin_{\xi_t\in\Xi_t}
    \mathbb E_{
        p(h_t\mid h_{t-1},\xi_t)
    }
    \left[
        V_t^\star(h_t)
    \right].
\end{equation}
Thus, once the optimal continuation value is known, the current design can be selected locally: all consequences of future observations and future optimal designs have already been absorbed into $V_t^\star$.

\paragraph{Decomposition of the terminal objective into a sum of Bellman gaps.}
This also yields an exact decomposition of terminal suboptimality into local Bellman errors. Define the Bellman gap
\begin{equation}
\label{eq:app-bellman-gap}
\Delta_t^\star(h_{t-1},\xi_t)
:=
\mathbb E_{
p(h_t\mid h_{t-1},\xi_t)
}
\left[
V_t^\star(h_t)
\right]
-
V_{t-1}^\star(h_{t-1}).
\end{equation}
By~\eqref{eq:app-terminal-bellman},
\begin{equation}
\Delta_t^\star(h_{t-1},\xi_t)\geq 0,
\end{equation}
with equality if and only if \(\xi_t\) is Bellman-optimal at \(h_{t-1}\).

\begin{proposition}[Terminal suboptimality as accumulated Bellman gaps]
\label{prop:app-terminal-bellman-gap}
For any admissible design policy \(\pi_d\),
\begin{equation}
\label{eq:app-bellman-gap-decomposition}
J_T(\pi_d) - J_T^\star = \mathbb E_{p(h_T; \pi_d)}
\left[
\sum_{t=1}^{T}
\Delta_t^\star(h_{t-1},\xi_t)
\right].
\end{equation}
Hence, terminal suboptimality is exactly the expected accumulation of the local Bellman suboptimalities incurred along the acquisition trajectory.
\end{proposition}

\begin{proof}
By the tower property,
\begin{equation}
\mathbb E_{p(h_T; \pi_d)}
\left[
\Delta_t^\star(h_{t-1},\xi_t)
\right] =
\mathbb E_{p(h_T; \pi_d)}
\left[
V_t^\star(h_t)-V_{t-1}^\star(h_{t-1})
\right].
\end{equation}
Summing over \(t\) gives a telescoping sum,
\[
\mathbb E_{p(h_T; \pi_d)}
\left[
    \sum_{t=1}^{T}
    \Delta_t^\star(h_{t-1},\xi_t)
\right] = \mathbb E_{p(h_T; \pi_d)}
\left[
    V_T^\star(h_T)
\right] - V_0^\star(h_0).
\]

Using \(V_T^\star=B_T\) and \(V_0^\star(h_0)=J_T^\star\) yields~\eqref{eq:app-bellman-gap-decomposition}.
\end{proof}

\subsection{Bellman-consistent intermediate losses}
\label{app:bellman-consistent-sequence-loss}

The Bellman recursion also yields a stronger way to densify the terminal objective than the telescoping construction above. In particular, one can associate each intermediate history with a loss whose local action is the \emph{next design decision}, and whose conditional Bayes risk directly measures the excess terminal cost induced by that decision.

Let \((\pi_d^B,\pi_a^B)\) be a Bayes-optimal design and terminal-action policy for the terminal problem, and define the realized terminal loss under the Bayes-optimal terminal decision by
\[
L_T^B(\theta,h_T)
:=
\ell_T(\pi_a^B(h_T),\theta,h_T).
\]
We choose $\pi_a^B$ to be Bayes-optimal at every admissible terminal history $h_T$, and $\pi_d^B$ to admit Bayes-optimal continuations from every admissible intermediate history. The existence of such measurable selections is assumed throughout. Now, for each $t = 0, \cdots T-1$, with $h_0 = \emptyset$, consider committing to a candidate next design \(\xi_{t+1}\) at history \(h_t\), and following \(\pi_d^B\) thereafter (where $\pi_d^B$ is defined to make conditionally Bayes-optimal decisions given the current beliefs at each step in a recursive fashion, noting that formally the original $\pi_d^B$ is only defined ``on path'' where previous decisions were also Bayes-optimal, so we need to expand the definition to be future Bayes-optimal when previous decisions may not have been Bayes-optimal). Define the corresponding \(\theta\)-conditional terminal cost of that design decision as
\begin{equation}
\label{eq:app-theta-conditional-q}
\bar{\ell}_t^B(\xi_{t+1},\theta,h_t)
:=
\mathbb E_{
p(h_T\mid\theta,h_t,\xi_{t+1};\pi_d^B)
}
\left[
L_T^B(\theta,h_T)
\right].
\end{equation}
Averaging over the current posterior gives the usual optimal \(Q\)-function,
\begin{equation}
\label{eq:app-terminal-q}
Q_t^\star(h_t,\xi_{t+1})
:=
\mathbb E_{p(\theta\mid h_t)}
\left[
\bar{\ell}_t^B(\xi_{t+1},\theta,h_t)
\right].
\end{equation}
By the Bellman principle,
\begin{equation}
\label{eq:app-q-v-relation}
V_t^\star(h_t)
=\inf_{\xi_{t+1}\in\Xi_{t+1}}
Q_t^\star(h_t,\xi_{t+1}),
\end{equation}
and a Bayes-optimal policy may be chosen such that
\begin{align}
\label{eq:Q_function_min}
    \pi_d^B(h_t)
\in
\argmin_{\xi_{t+1}}
Q_t^\star(h_t,\xi_{t+1}).
\end{align}
We can therefore define, for \(t<T\), the Bellman-consistent intermediate losses
\begin{equation}
\label{eq:app-bc-action-loss}
\ell_t^{\mathrm{BC}}
(\xi_{t+1},\theta,h_t)
:=
\bar{\ell}_t^B(\xi_{t+1},\theta,h_t)
-V_t^\star(h_t).
\end{equation}
Although these losses need not be pointwise non-negative for every \(\theta\), their expectations over the posterior, i.e.~conditional Bayes risks, are always non-negative:
\begin{align}
\mathbb E_{p(\theta\mid h_t)}
\left[
\ell_t^{\mathrm{BC}}
(\xi_{t+1},\theta,h_t)
\right]
&=
Q_t^\star(h_t,\xi_{t+1})
-V_t^\star(h_t) \\
&=:A_t^\star(h_t,\xi_{t+1})
\geq0,
\label{eq:app-bc-advantage}
\end{align}
with equality if and only if \(\xi_{t+1}\) is Bellman-optimal at \(h_t\).
Thus, \(A_t^\star\) is the Bellman advantage, or equivalently the local excess terminal risk, associated with the candidate next design.

Consequently, for every $t = 0, \cdots, T-1$, a Bayes-optimal design policy satisfies
%Note here that we immediately have $\forall t \in \{1, \cdots, T-1\}:$
\begin{align}
\label{eq:greedy-bayes-opt-policy}
    \pi_d^B(h_{t})
    \in
\argmin_{\xi_{t+1}}
Q_t^\star(h_t,\xi_{t+1}) = \argmin_{\xi_{t+1} \in \Xi_{t+1}}   
    \mathbb E_{p(\theta \mid h_{t})}
    \left[\ell_t^{\mathrm{BC}}(\xi_{t+1},\theta,h_t)\right].
\end{align}
This follows because $V_t^\star(h_t)$ is independent of $\xi_{t+1}$. In particular, the characterization also applies to the first design $\xi_1$, since $\ell_0^{\mathrm{BC}}$ is well defined at $h_0=\emptyset$.
%because $V_t^\star(h_t)$ is independent of $\xi_{t+1}$, so we have proven the second part of Theorem~\ref{thm:bellman-consistent-main} from the main paper.
Although $\ell_0^{\mathrm{BC}}$ characterizes the optimal first design, we do not include it in the multistep objective. This preserves the $T$-stage indexing of the original MA-BED formulation, where stage-wise losses are evaluated after each acquisition, at $t=1,\ldots,T$. Importantly, omitting this auxiliary loss does not leave the first design unconstrained: its contribution to terminal suboptimality is already captured by the terminal objective, which retains strictly positive weight $\lambda_T>0$. As shown below, this suffices to preserve the complete set
of terminal-optimal design policies.

We are now also ready to more formally state, and prove, the first part of Theorem~\ref{thm:bellman-consistent-main} by proving the multistep and terminal objectives yield the same optimal policies as follows.

\begin{theorem}[Bellman-consistent intermediate losses, full statement of Theorem~\ref{thm:bellman-consistent-main}]
\label{thm:bellman-consistent-arbitrary-weights}
Assume the set of possible design-policies is closed under continuation and splicing (i.e.~it is sufficiently expressive that the set of possible piecewise defined policies is the same as that of end-to-end policies), and that the relevant expectations and measurable minimizers exist. Let \((\pi_d^B,\pi_a^B)\) be Bayes-optimal for the terminal problem, such that
\[
(\pi_d^B,\pi_a^B) \in \argmin_{\pi_d\in\Pi_d, \pi_a\in\Pi_a} \mathbb{E}_{p(\theta,h_T;\pi_d)}\left[\ell_T(\pi_a(h_T),\theta,h_T)\right].
% J_T(\pi_d)
% =
% \mathbb E_{p(\theta,h_T;\pi_d)}
% \left[
% L_T^B(\theta,h_T)
% \right].
\]
For \(t=0,\ldots,T-1\), let \(\ell_t^{\mathrm{BC}}\) be defined by \eqref{eq:app-bc-action-loss}, and retain the original Bayes-optimal terminal loss 
\[
\ell_T^{\mathrm{BC}}(\theta,h_T) := L_T^B(\theta,h_T) =
\ell_T(\pi_a^B(h_T),\theta,h_T).
\]
For any temporal weights $\lambda = (\lambda_1, \cdots, \lambda_T) \in \R^T_+$ with $\lambda_T>0$, define the corresponding design-stage multistep objective
\begin{align}
J_{\lambda}^{\mathrm{BC}}(\pi_d)
:=
\mathbb E_{p(\theta,h_T;\pi_d)}
\Bigg[
&
\sum_{t=1}^{T-1}
\lambda_t
\ell_t^{\mathrm{BC}}
\bigl(
\pi_d(h_t),\theta,h_t
\bigr)
+
\lambda_T
L_T^B(\theta,h_T)
\Bigg].
\label{eq:app-bc-weighted-objective}
\end{align}
Then
\begin{align}
\label{eq:app-bc-weight-invariance}
&\argmin_{\pi_d\in\Pi_d}
J_{\lambda}^{\mathrm{BC}}(\pi_d)
=\argmin_{\pi_d\in\Pi_d} J_T(\pi_d), \\
\mathrm{where} \quad 
&J_T(\pi_d) = \inf_{\pi_a\in\Pi_a} \mathbb{E}_{p(\theta,h_T;\pi_d)}\left[\ell_T(\pi_a(h_T),\theta,h_T)\right] = \mathbb{E}_{p(\theta,h_T;\pi_d)}\left[L_T^B(\theta,h_T)\right].
%J_T(\pi_d).
\end{align}
In particular, \(\pi_d^B\) is Bayes-optimal for
\(J_{\lambda}^{\mathrm{BC}}\) for every such choice of temporal weights.
\end{theorem}
Moreover, the greedy characterization in~\eqref{eq:greedy-bayes-opt-policy} holds at every acquisition step, including $t=0$, even though $\ell_0^{\mathrm{BC}}$ does not appear in $J_\lambda^{\mathrm{BC}}$.
\begin{proof}
For any admissible design policy \(\pi_d\) and $t=1, \cdots, T-1$, conditioning on the history \(h_t\) and using \eqref{eq:app-bc-advantage} gives
\begin{align}
\mathbb E_{
p(\theta,h_T;\pi_d)
}
\left[
\ell_t^{\mathrm{BC}}
\bigl(
\pi_d(h_t),\theta,h_t
\bigr)
%\mid h_t
\right]
\nonumber\
&=
\E_{p(h_T; \pi_d)} \big[
Q_t^\star
\bigl(
h_t,\pi_d(h_t)
\bigr)-V_t^\star(h_t)\big] \\
&=\E_{p(h_T; \pi_d)} \big[
A_t^\star
\bigl(
h_t,\pi_d(h_t)
\bigr)\big] \\
&= \E_{p(h_T; \pi_d)} \big[
\Delta_{t+1}^\star
\bigl(
h_t,\xi_{t+1}
\bigr)\big] \geq0.
\label{eq:app-bc-policy-nonnegative}
\end{align}
Where $\pi_d(h_t) = \xi_{t+1}$, and the last equality follows from the definitions of $A_t^\star$ and $\Delta_{t+1}^\star$. By Proposition~\ref{prop:app-terminal-bellman-gap}, terminal suboptimality decomposes as
\[
J_T(\pi_d) = J_T^\star+
\mathbb{E}_{p(h_T;\pi_d)}
\left[
\sum_{t=1}^T
\Delta_t^\star(h_{t-1},\xi_t)
\right].
\]
Substituting into the definition of $J_\lambda^{\mathrm{BC}}$ yields
\begin{align}
J_\lambda^{\mathrm{BC}}(\pi_d)
={}& \lambda_T J_T^\star
+\lambda_T
\mathbb{E}_{p(h_T;\pi_d)}
\left[
\Delta_1^\star(h_0,\xi_1)
\right]
\nonumber\\
&+
\sum_{t=1}^{T-1}
(\lambda_t+\lambda_T)
\mathbb{E}_{p(h_T;\pi_d)}
\left[
\Delta_{t+1}^\star(h_t,\xi_{t+1})
\right].
\end{align}
Since every Bellman gap is non-negative and $\lambda_t+\lambda_T>0$ for all $t<T$, we have
\[
J_\lambda^{\mathrm{BC}}(\pi_d)
\geq \lambda_T J_T^\star.
\]
Now let $\pi_d^B$ be any terminal-optimal design policy, so that $J_T(\pi_d^B)=J_T^\star$. By Proposition~\ref{prop:app-terminal-bellman-gap},
\[
\mathbb{E}_{p(h_T;\pi_d^B)}
\left[
\sum_{t=1}^T
\Delta_t^\star(h_{t-1},\xi_t)
\right]=0.
\]
As each Bellman gap is non-negative, all its expected contributions must vanish. Hence
\[
J_\lambda^{\mathrm{BC}}(\pi_d^B)
=
\lambda_T J_T^\star.
\]
Conversely, let $\pi_d$ minimize $J_\lambda^{\mathrm{BC}}$. Since any terminal-optimal
policy attains $\lambda_T J_T^\star$, the minimum value is exactly $\lambda_T J_T^\star$. As all coefficients in the decomposition above are strictly positive, equality requires
\[
\mathbb{E}_{p(h_T;\pi_d)}
\left[
\Delta_t^\star(h_{t-1},\xi_t)
\right]=0,
\qquad t=1,\ldots,T.
\]
Applying Proposition~\ref{prop:app-terminal-bellman-gap} again gives $J_T(\pi_d)=J_T^\star$.

Thus every minimizer of $J_\lambda^{\mathrm{BC}}$ is terminal-optimal, and every terminal-optimal policy minimizes $J_\lambda^{\mathrm{BC}}$, proving
\[
\arg\min_{\pi_d\in\Pi_d}
J_\lambda^{\mathrm{BC}}(\pi_d)
=
\arg\min_{\pi_d\in\Pi_d}
J_T(\pi_d).
\]
%Hence every intermediate term has non-negative expectation under any admissible policy. It follows that for any $\pi_d$,
%\begin{equation}
%\label{eq:app-bc-lower-bound}
%J_{\lambda}^{\mathrm{BC}}(\pi_d)
%\geq
%\lambda_T J_T(\pi_d)
%\geq
%\lambda_T J_T^\star,
%\end{equation}
%where \(J_T^\star=\inf_{\pi_d}J_T(\pi_d)\). Now let \(\pi_d^B\) be any terminal-optimal design policy, such that $J_T(\pi_d^B)=J_T^\star$. By Proposition~\ref{prop:app-terminal-bellman-gap},
%\[
%J_T(\pi_d^B)-J_T^\star
%=
%\mathbb E_{p(h_T;\pi_d^B)}
%\left[
%\sum_{s=1}^T
%\Delta_s^\star(h_{s-1},\xi_s)
%\right]=0,
%\]
%because $J_T(\pi_d^B)=J_T^\star$.
%Since every Bellman gap is non-negative, each of them must have zero expectation under the terminal-optimal policy $\pi_d^B$. Moreover,
%\[
%A_t^\star(h_t,\xi_{t+1})
%=
%\Delta_{t+1}^\star(h_t,\xi_{t+1}),
%\]
%so every intermediate Bellman-consistent loss in \eqref{eq:app-bc-weighted-objective} also has zero expectation. Therefore,
%\[
%J_{\lambda}^{\mathrm{BC}}(\pi_d^B)
%=
%\lambda_T J_T^\star
%\]
%for every terminal-optimal \(\pi_d^B\). Conversely, suppose that \(\pi_d\) minimizes \(J_{\lambda}^{\mathrm{BC}}\). Since a terminal-optimal policy achieves \(\lambda_TJ_T^\star\), the minimum value of \(J_{\lambda}^{\mathrm{BC}}\) is \(\lambda_TJ_T^\star\). Together with \eqref{eq:app-bc-lower-bound} and \(\lambda_T>0\), equality requires
%\[
%J_T(\pi_d)=J_T^\star.
%\]
%Thus every minimizer of the shaped objective is also terminal-optimal, and every terminal-optimal policy minimizes the shaped objective, proving \eqref{eq:app-bc-weight-invariance}.
\end{proof}

\paragraph{Interpretation.}
The result differs from a purely telescoping potential-based construction. The intermediate losses need not sum pathwise to the terminal loss, nor do their temporal weights need to be uniform. Instead, each loss is individually Bellman-consistent: after averaging over the current posterior, it is exactly the non-negative excess terminal risk associated with the next design decision. Hence arbitrary non-negative reweighting of these auxiliary terms cannot create a policy that improves upon the terminal optimum, while every terminal-optimal policy incurs zero expected auxiliary cost.

The construction is primarily structural rather than directly computational. Evaluating
\(\bar{\ell}_t^B\) requires access to an optimal continuation policy, or equivalently to the terminal-optimal \(Q\)- and value functions, which are generally intractable in the BED problems of interest. Practical multistep losses can therefore be interpreted as tractable surrogates for these ideal Bellman-consistent local objectives. Such surrogates need not preserve the original terminal problem exactly, but can provide intermediate supervision that approximates terminal progress while substantially shortening the optimization paths through long acquisition rollouts.

\newpage
\section{Pathwise Gradients and Optimization Properties of Multistep Supervision}
\label{app:multistep-gradients}

This appendix develops the optimization properties of multistep supervision discussed in Section~\ref{sec:optimization}. We first derive the exact pathwise-gradient decomposition of the multistep objective and make explicit the temporal paths through which each design decision receives supervision. We then characterize how the length of these paths controls sensitivity through products of rollout Jacobians, before studying when auxiliary multistep gradients improve the signal-to-noise ratio in the terminal descent direction. 

Throughout this section, the true deployment objective is assumed to be terminal,
\begin{equation}
\label{eq:app-terminal-objective}
    \mathcal J_T(\phi,\psi)
    :=
    \mathbb E_{p(\theta)p(h_T \mid \theta; \pi_d^\phi)}
    \left[
        \ell_T\!\left(
            \pi_{a,T}^{\psi}(h_T),
            \theta,
            h_T
        \right)
    \right],
\end{equation}
while intermediate losses are introduced only as auxiliary training signals.

\subsection{Differentiable rollout representation}

We assume the observation model $p(y \mid \theta, \xi)$ satisfies the reparameterization assumption, implying that, for every $\xi \in \Xi$ and $\theta \in \Theta$, there exists a function $g$ such that, 
\begin{equation}
\label{eq:app-reparameterized-observation}
    y
    =
    g(\theta,\xi,\varepsilon),
    \qquad
    \varepsilon\sim p_{\varepsilon},
\end{equation}
where the distribution of $\varepsilon$ is independent of the policy parameters. Let
\[
    \zeta
    :=
    (\theta,\varepsilon_{1:T})
\]
collect the exogenous randomness of a rollout. For the purpose of differentiation, let $s_t\in \R^{n_t}$ denote a finite-dimensional differentiable representation of the information contained in $h_t$. We allow its dimension to vary with $t$, in particular, when $s_t$ contains the complete growing history, $n_t\geq n_{t-1}$. The entire acquisition step can then be represented recursively as
\begin{equation}
\label{eq:app-rollout-recursion}
    s_t
    =
    F_t(s_{t-1},\theta,\varepsilon_t;\phi),
    \qquad
    t=1,\ldots,T,
\end{equation}
where $F_t$ maps $\mathbb R^{n_{t-1}}$ to $\mathbb R^{n_t}$ and includes both the design decision $\xi_t=\pi_{d}^{\phi}(h_{t-1})$ and the reparameterized observation \eqref{eq:app-reparameterized-observation}, followed by the update from $h_{t-1}$ to $h_t$. This notation is only introduced to make the computational graph explicit and does not impose any additional Markov assumption: $s_t$ may simply contain the complete history $h_t$. We also assume that the initial representation $s_0$ is independent of $\phi$. 

Then, we assume that the acquisition-policy parameters $\phi$ and the action-policy parameters $\psi$ are disjoint. We can therefore define the realized loss at horizon $t$ by
\begin{equation}
\label{eq:app-local-loss}
    c_t(s_t,\theta;\psi)
    :=
    \ell_t\!\left(
        \pi_{a,t}^{\psi}(h_t),
        \theta,
        h_t
    \right).
\end{equation}
For fixed temporal weights $\lambda$, the sample-level multistep loss is therefore
\begin{equation}
\label{eq:app-sample-ms-loss}
    \widehat{\mathcal J}_{\lambda}
    (\phi,\psi;\zeta)
    :=
    \sum_{t=1}^{T}
    \lambda_t c_t(s_t,\theta;\psi),
\end{equation}
with population objective
\begin{equation}
    \mathcal J_{\lambda}(\phi,\psi)
    :=
    \mathbb E_{\zeta}
    \left[
        \widehat{\mathcal J}_{\lambda}
        (\phi,\psi;\zeta)
    \right].
\end{equation}

We assume throughout that the relevant maps are differentiable almost surely and satisfy sufficient integrability conditions to interchange differentiation and expectation. 

\subsection{Pathwise-gradient decomposition}
\label{app:pathwise-grad-decomp}

We first make explicit how losses at different horizons propagate gradients back to earlier acquisition decisions. Define
\begin{equation}
\label{eq:app-jacobians}
    J_t
    :=
    \frac{\partial s_t}{\partial s_{t-1}}
    \in\mathbb R^{n_t\times n_{t-1}},
    \qquad
    B_t
    :=
    \frac{\partial s_t}{\partial \phi}
    \bigg|_{s_{t-1}}
    \in\mathbb R^{n_t\times d_\phi},
\end{equation}
and let
\begin{equation}
\label{eq:app-loss-state-gradient}
    q_t
    :=
    \nabla_{s_t}c_t(s_t,\theta;\psi)
    \in\mathbb R^{n_t},
\end{equation}
where $d_\phi$ is the dimension of the design-policy parameters. Here, $B_t$ measures the direct sensitivity of the $t$-th acquisition step to the acquisition-policy parameters, whereas $J_t$ propagates perturbations of the history through one additional acquisition step. For $i\leq t$, define the rollout Jacobian from step $i$ to step $t$ as
\begin{equation}
\label{eq:app-rollout-jacobian}
    P_{i\rightarrow t}
    :=
    \begin{cases}
        J_t J_{t-1}\cdots J_{i+1}, & i<t,\\
        I, & i=t.
    \end{cases}
\end{equation}

\begin{proposition}[Pathwise gradient decomposition]
\label{prop:pathwise-gradient-decomposition}
Under the differentiability and integrability conditions above,
\begin{equation}
\label{eq:app-pathwise-design-gradient}
    \nabla_{\phi}
    \mathcal J_{\lambda}
    =
    \mathbb E_\zeta
    \left[
        \sum_{i=1}^{T}
        \sum_{t=i}^{T}
        \lambda_t
        B_i^{\top}
        P_{i\rightarrow t}^{\top}
        q_t
    \right].
\end{equation}
Moreover, since the downstream actions do not affect subsequent data
acquisition,
\begin{equation}
\label{eq:app-pathwise-action-gradient}
    \nabla_{\psi}
    \mathcal J_{\lambda}
    =
    \mathbb E_\zeta
    \left[
        \sum_{t=1}^{T}
        \lambda_t
        \nabla_{\psi}
        c_t(s_t,\theta;\psi)
    \right].
\end{equation}
\end{proposition}

\begin{proof}
Differentiating the recursion \eqref{eq:app-rollout-recursion} gives
\begin{equation}
\label{eq:app-state-gradient-recursion}
    \frac{\mathrm d s_t}{\mathrm d\phi}
    =
    J_t
    \frac{\mathrm d s_{t-1}}{\mathrm d\phi}
    +
    B_t.
\end{equation}
Iterating this recursion yields
\begin{equation}
\label{eq:app-state-gradient-expansion}
    \frac{\mathrm d s_t}{\mathrm d\phi}
    =
    \sum_{i=1}^{t}
    P_{i\rightarrow t} B_i.
\end{equation}
Hence,
\begin{align}
    \nabla_{\phi}c_t
    &=
    \left(
        \frac{\mathrm d s_t}{\mathrm d\phi}
    \right)^{\top}
    q_t
    \nonumber\\
    &=
    \sum_{i=1}^{t}
    B_i^{\top}
    P_{i\rightarrow t}^{\top}
    q_t.
\end{align}
Using linearity of differentiation and expectation,
\begin{align}
    \nabla_{\phi}
    \mathcal J_{\lambda}
    &=
    \mathbb E_\zeta
    \left[
        \sum_{t=1}^{T}
        \lambda_t\nabla_{\phi}c_t
    \right]
    \nonumber\\
    &=
    \mathbb E_\zeta
    \left[
        \sum_{t=1}^{T}
        \lambda_t
        \sum_{i=1}^{t}
        B_i^{\top}
        P_{i\rightarrow t}^{\top}
        q_t
    \right],
\end{align}
which is equivalent to
\eqref{eq:app-pathwise-design-gradient} after exchanging the two finite sums. The action-policy parameters $\psi$ do not enter the rollout recursion \eqref{eq:app-rollout-recursion}. Therefore each $c_t$ depends on $\psi$ only through the causal action $\pi_{a,t}^{\psi}(h_t)$, which immediately gives \eqref{eq:app-pathwise-action-gradient}.
\end{proof}

Proposition~\ref{prop:pathwise-gradient-decomposition} makes the difference between terminal and multistep supervision explicit. Under terminal-only training, $\lambda_T=1$ and $\lambda_t=0$ for $t<T$, so
\begin{equation}
\label{eq:app-terminal-gradient-path}
    \nabla_{\phi}\mathcal J_T
    =
    \mathbb E
    \left[
        \sum_{i=1}^{T}
        B_i^{\top}
        P_{i\rightarrow T}^{\top}
        q_T
    \right].
\end{equation}
Thus, an acquisition decision made at an early step $i$ is supervised only through a path containing $T-i$ successive rollout Jacobians. By contrast, under multistep supervision its contribution is
\begin{equation}
\label{eq:app-ms-gradient-path}
    \mathbb E
    \left[
        \sum_{t=i}^{T}
        \lambda_t
        B_i^{\top}
        P_{i\rightarrow t}^{\top}
        q_t
    \right],
\end{equation}
which contains paths of lengths $\{0,1,\ldots,T-i\}$ whenever the corresponding $\lambda_t$ are non-zero. Multistep supervision therefore does not merely duplicate the terminal signal: it introduces additional supervision paths terminating at earlier prefixes of the trajectory.

\subsection{Path length and gradient sensitivity}
\label{app:gradient-path-length}

The gradient decomposition above highlights a fundamental difference between terminal and multistep supervision. The contribution of the loss at horizon \(t\) to the acquisition parameters acting at an earlier step \(i\) is
\[
    G_{t,i}
    :=
    B_i^{\top}P_{i\rightarrow t}^{\top}q_t,
    \qquad
    P_{i\rightarrow t}
    =
    J_tJ_{t-1}\cdots J_{i+1}.
\]
Hence, temporal credit assignment involves products of successive rollout Jacobians. As in other long computational graphs, this multiplicative structure can make gradient propagation increasingly sensitive to path length: depending on the rollout dynamics, long paths may attenuate or amplify the backpropagated signal. The following simple regime makes this dependence explicit. 

\begin{proposition}[Sensitivity along temporal gradient paths]
\label{prop:jacobian-path-length}
Suppose that $s_k\in\mathbb R^{n_k}$, with $n_k\geq n_{k-1}$, and that each $J_k\in\mathbb R^{n_k\times n_{k-1}}$ appearing in a temporal path has full column rank. Define the minimum singular value by
\[
    \sigma_{\min}(A)
    :=
    \min_{\|v\|=1}\|Av\|.
\]
Assume, almost surely, that for $k=2,\ldots,T$,
\begin{equation}
\label{eq:app-jacobian-bounds}
    0<m_k
    \leq
    \sigma_{\min}(J_k)
    \leq
    \|J_k\|_{\mathrm{op}}
    \leq
    M_k.
\end{equation}
Then, for every $1\leq i<t\leq T$,
\begin{equation}
\label{eq:app-product-singular-bounds}
    \prod_{k=i+1}^{t}m_k
    \leq
    \sigma_{\min}(P_{i\rightarrow t})
    \leq
    \|P_{i\rightarrow t}\|_{\mathrm{op}}
    \leq
    \prod_{k=i+1}^{t}M_k.
\end{equation}
Moreover, for every $q_t\in\mathbb R^{n_t}$,
\begin{equation}
\label{eq:app-adjoint-reachable-bounds}
    \left(\prod_{k=i+1}^{t}m_k\right)
    \left\|\Pi_{\operatorname{Im}(P_{i\rightarrow t})}q_t\right\|
    \leq
    \|P_{i\rightarrow t}^{\top}q_t\|
    \leq
    \left(\prod_{k=i+1}^{t}M_k\right)\|q_t\|,
\end{equation}
where $\Pi_{\operatorname{Im}(P_{i\rightarrow t})}$ denotes orthogonal projection onto the reachable subspace $\operatorname{Im}(P_{i\rightarrow t})$. In particular, if $\|J_k\|_{\mathrm{op}}\leq\rho<1$ along the path, then
\[
    \|P_{i\rightarrow t}^{\top}q_t\|
    \leq
    \rho^{t-i}\|q_t\|.
\]
Conversely, in the illustrative expansive regime $\sigma_{\min}(J_k)\geq\rho>1$ along the path,
\[
    \|P_{i\rightarrow t}^{\top}q_t\|
    \geq
    \rho^{t-i}
    \left\|\Pi_{\operatorname{Im}(P_{i\rightarrow t})}q_t\right\|.
\]
\end{proposition}

\begin{proof}
For any compatible matrices $A$ and $B$ that both have full column rank,
\[
    \|ABv\|
    \geq
    \sigma_{\min}(A)\|Bv\|
    \geq
    \sigma_{\min}(A)\sigma_{\min}(B)\|v\|.
\]
Iteration gives the lower singular-value bound in \eqref{eq:app-product-singular-bounds}, while submultiplicativity of the operator norm gives the upper bound. In particular, $P_{i\rightarrow t}$ has full column rank. Let $P=P_{i\rightarrow t}$ and decompose $q_t=q_{\parallel}+q_{\perp}$, where $q_{\parallel}=\Pi_{\operatorname{Im}(P)}q_t$ and $q_{\perp}\in\operatorname{Im}(P)^\perp$. Since $P^{\top}q_{\perp}=0$,
\[
    \|P^{\top}q_t\|
    =\|P^{\top}q_{\parallel}\|
    \geq\sigma_{\min}(P)\|q_{\parallel}\|.
\]
The last inequality holds because the non-zero singular values of $P^{\top}$ restricted to $\operatorname{Im}(P)$ are the singular values of $P$. Combining it with \eqref{eq:app-product-singular-bounds} gives the lower bound in \eqref{eq:app-adjoint-reachable-bounds}. The upper bound follows from $\|P^{\top}q_t\|\leq\|P\|_{\mathrm{op}}\|q_t\|$. The uniform contraction and expansion statements follow by taking $M_k=\rho$ and $m_k=\rho$, respectively.
\end{proof}

%\begin{proposition}[Sensitivity along temporal gradient paths]
%\label{prop:jacobian-path-length}
%Suppose that, almost surely,
%\begin{equation}
%\label{eq:app-jacobian-bounds}
%    m_k
%    \leq
%    \sigma_{\min}(J_k)
%    \leq
%    \|J_k\|_{\mathrm{op}}
%    \leq
%    M_k,
%    \qquad k=1,\ldots,T.
%\end{equation}
%Then, for every \(i<t\),
%\begin{equation}
%    \prod_{k=i+1}^{t}m_k
%    \leq
%    \sigma_{\min}(P_{i\rightarrow t})
%    \leq
%    \|P_{i\rightarrow t}\|_{\mathrm{op}}
%    \leq
%    \prod_{k=i+1}^{t}M_k.
%\end{equation}
%Consequently, if $ \|J_k\|_{\mathrm{op}} \leq \rho<1$, the propagated signal can be %attenuated as
%\[
%    \|P_{i\rightarrow t}^{\top}q_t\|
%    \leq
%    \rho^{t-i}\|q_t\|.
%\]
%Conversely, in the illustrative expansive regime $\sigma_{\min}(J_k) \geq \rho > 1$, 
%\[
% \|P_{i\rightarrow t}^{\top}q_t\|
%    \geq
%    \rho^{t-i}\|q_t\|.
%\]
%\end{proposition}

%\begin{proof}
%The upper bound follows from submultiplicativity of the operator norm, $\|AB\|_{\mathrm{op}} \leq \|A\|_{\mathrm{op}}\|B\|_{\mathrm{op}}$, which gives
%\[
%    \|P_{i\rightarrow t}\|_{\mathrm{op}}
%    \leq
%    \prod_{k=i+1}^{t}M_k.
%\]
%Similarly, for compatible matrices, $\sigma_{\min}(AB) \geq \sigma_{\min}(A)\sigma_{\min}(B)$, and iteration gives the lower bound. The uniform contraction (\emph{respectively expansion}) statement follows by setting \(M_k=\rho\) (\emph{respectively $m_k = \rho$}).
%\end{proof}

The proposition describes a deliberately simple and restrictive regime, intended only to isolate the multiplicative effect of composing rollout Jacobians over long temporal paths. In particular, in the illustrative contractive regime, for the directional amplification factor
\[
    R_{i,t}
    :=
    \frac{\|P_{i\rightarrow t}^{\top}q_t\|}
         {\|q_t\|},
    \qquad q_t\neq 0,
\]
the previous bounds imply $R_{i,t}\leq\rho^{t-i}$. In the expansive regime, however, they only imply
\[
    R_{i,t}
    \geq
    \rho^{t-i}
    \frac{\|\Pi_{\operatorname{Im}(P_{i\rightarrow t})}q_t\|}
         {\|q_t\|}.
\]
Thus, exponential amplification is guaranteed only for the component of $q_t$ lying in the reachable subspace. If $q_t$ is orthogonal to this subspace, $P_{i\rightarrow t}^{\top}q_t=0$ regardless of the minimum singular values of the forward Jacobians. The original unprojected expansive bound is recovered when $q_t\in\operatorname{Im}(P_{i\rightarrow t})$, in particular when the product is square and invertible.

These uniform contraction and expansion assumptions are not intended as realistic descriptions of a general nonlinear neural rollout, nor as necessary conditions for vanishing or exploding gradients. For example, if $s_t$ is the literal concatenation of the complete history, $J_t$ contains an identity block preserving earlier history coordinates, so $\|J_t\|_{\mathrm{op}}\geq1$ and the uniform contractive regime does not apply to that representation. Rather, these bounds illustrate how gradient propagation can depend on temporal path length in suitable state representations. In practice, the realized behavior is directional: it depends on the alignment of $q_t$ with the reachable subspace and the singular directions of the rollout Jacobians. The quantity $R_{i,t}$ captures this realized amplification or attenuation. Since
\[
    G_{t,i}=B_i^{\top}P_{i\rightarrow t}^{\top}q_t,
\]
the final learning signal additionally depends on $B_i^{\top}$; Proposition~\ref{prop:jacobian-path-length} does not provide a lower bound on the full parameter-gradient contribution $G_{t,i}$.

%The proposition describes a deliberately simple and restrictive regime, intended only to isolate the multiplicative effect of composing rollout Jacobians over long temporal paths. In particular, in the illustrative contractive regime, for the directional amplification factor
%\[
%    R_{i,t}
%    :=
%    \frac{\|P_{i\rightarrow t}^{\top}q_t\|}
%         {\|q_t\|},
%    \qquad q_t\neq 0, 
%\]
%the previous bounds immediately imply that the adjoint signal propagated from horizon \(t\) to an earlier step \(i\) is attenuated as $R_{i,t}\leq \rho^{t-i}$, whereas under the equally idealized expansive condition, it is amplified as $R_{i,t}\geq \rho^{t-i}$. Since
%\[
%    G_{t,i} = B_i^{\top}P_{i\rightarrow t}^{\top}q_t,
%\]
%this attenuation or amplification directly affects the learning signal reaching the acquisition parameters at step \(i\), up to the additional action of \(B_i^{\top}\).

%These uniform contraction and expansion assumptions are not intended as realistic descriptions of a general nonlinear neural rollout, nor as necessary conditions for vanishing or exploding gradients. Rather, they provide a transparent regime in which the dependence on temporal path length is explicit. In practice, the realized behavior is directional: it depends on how the particular adjoint vector \(q_t\) aligns with the singular directions of the successive Jacobians. The quantity \(R_{i,t}\) captures precisely this realized amplification or attenuation and is therefore also a natural empirical diagnostic of gradient propagation along the rollout.

\paragraph{Multistep supervision changes the available gradient paths.}
For an early acquisition step \(i\), terminal-only supervision provides
\[
    G_i^{\mathrm{term}}
    =
    B_i^{\top}P_{i\rightarrow T}^{\top}q_T,
\]
so that its learning signal must propagate through a path of length \(T-i\).
By contrast, under multistep supervision,
\[    
    G_i^{\lambda}
    =
    \sum_{t=i}^{T}
    \lambda_t
    B_i^{\top}P_{i\rightarrow t}^{\top}q_t,
\]
which introduces gradient paths of all lengths $0,1,\ldots,T-i$. In particular, the local contribution $ \lambda_i B_i^{\top}q_i$ crosses no subsequent rollout Jacobian.

Multistep supervision therefore does more than modify the scalar training objective: it changes the optimization problem by providing additional, shorter routes through which learning signals can reach early acquisition decisions. In a contractive regime, these paths need not inherit the \(\rho^{T-i}\) attenuation of the terminal signal. In an expansive regime, the interpretation is slightly different. Multistep supervision does not remove the potentially unstable terminal contribution, but supplements it with contributions that traverse fewer expansive Jacobians and are therefore less exposed to the same multiplicative amplification. Provided that the weighting schedule assigns sufficient mass to these shorter horizons and that the terminal contribution does not dominate the sum, the optimization signal can consequently rely less strongly on a single highly amplified long path. Thus, intermediate supervision can mitigate the dependence of gradient propagation on extreme path lengths, although it does not by itself guarantee protection against exploding gradients; strongly expansive terminal paths may still require explicit stabilization such as gradient clipping or normalization.

Importantly, this does not provide a universal stabilization guarantee. The long terminal path remains present whenever \(\lambda_T>0\), and the different horizon-specific contributions may reinforce, cancel, or interfere with one another. The effect therefore depends on the weighting schedule, the rollout dynamics, and the alignment of the corresponding gradient signals.

\paragraph{Gradient variability.}
Path length can also affect the stochastic variability of the gradient. Let
\[
    \widetilde G_{t,i}
    :=
    G_{t,i}-\E[G_{t,i}],
\]
and define the scalar variance of a vector gradient contribution by
\[
    \operatorname{Var}(G_{t,i})
    :=
    \E\|\widetilde G_{t,i}\|^2.
\]
Since \(G_{t,i}\) contains the random product \(P_{i\rightarrow t}\), stochastic amplification or attenuation through a long sequence of Jacobians can also produce highly variable gradient estimates. For the multistep gradient,
\[
    G_i^{\lambda}
    =
    \sum_{t=i}^{T}\lambda_t G_{t,i},
\]
its variance satisfies
\[
    \operatorname{Var}(G_i^{\lambda})
    =
    \sum_{s,t=i}^{T}
    \lambda_s\lambda_t
    \E\!\left[
        \left\langle
        \widetilde G_{s,i},
        \widetilde G_{t,i}
        \right\rangle
    \right].
\]
Thus, shorter paths may reduce the multiplicative stochastic sensitivity of individual contributions, but multistep supervision does not necessarily reduce the variance of their sum: the result also depends on cross-horizon covariances and gradient alignment. We investigate these interactions separately below.

\subsection{Alignment with the terminal objective}
\label{app:gradient-alignment}

The preceding analysis concerns the length and conditioning of gradient paths with respect to the design-policy parameters \(\phi\), for which temporal credit assignment arises. However, shorter paths are useful only if the corresponding gradients remain relevant to the terminal task. We therefore separate the terminal and auxiliary objectives. We note
\begin{equation}
\label{eq:app-auxiliary-objective}
\mathcal J_A
:=
\sum_{t<T}
\lambda_t
\mathbb E
\left[
\ell_t\left(
\pi_{a,t}^{\psi}(h_t),
\theta,
h_t
\right)
\right],
\end{equation}
and consider
\begin{equation}
\label{eq:app-beta-objective}
\mathcal J_{\beta}
:=
\mathcal J_T+\beta\mathcal J_A,
\qquad
\beta\geq0.
\end{equation}
We focus on gradients with respect to the design-policy parameters and let
\[
    g_T:=\nabla_{\phi}\mathcal J_T,
    \qquad
    g_A:=\nabla_{\phi}\mathcal J_A.
\]

\begin{proposition}[Terminal descent under auxiliary supervision]
\label{prop:auxiliary-alignment}
Assume \(g_T\neq0\). The mean multistep gradient with respect to \(\phi\),
\[
    g_{\beta}=g_T+\beta g_A,
\]
defines a strict first-order descent direction for the terminal objective if and only if
\begin{equation}
\label{eq:app-terminal-descent-condition}
\|g_T\|^2
+
\beta
\langle g_T,g_A\rangle
>0.
\end{equation}
In particular, if \(\langle g_T,g_A\rangle\geq0\), every \(\beta\geq0\) satisfies the first-order
alignment condition. If \(\langle g_T,g_A\rangle<0\), it is sufficient and necessary that
\begin{equation}
\label{eq:app-beta-alignment-bound}
\beta
<
\frac{\|g_T\|^2}
{-\langle g_T,g_A\rangle}.
\end{equation}
\end{proposition}

\begin{proof}
For a sufficiently small step size \(\eta>0\), a first-order Taylor expansion of the terminal objective along the design-policy update \(-g_{\beta}\) gives
\[
    \mathcal J_T(\phi-\eta g_{\beta})
    =
    \mathcal J_T(\phi)
    -
    \eta
    \langle g_T,g_{\beta}\rangle
    +
    o(\eta).
\]
Hence \(-g_{\beta}\) is a strict first-order descent direction exactly when $\langle g_T,g_{\beta}\rangle>0$. Using \(g_{\beta}=g_T+\beta g_A\) gives
\[
    \langle g_T,g_{\beta}\rangle
    =
    \|g_T\|^2
    +
    \beta\langle g_T,g_A\rangle,
\]
from which both cases follow.
\end{proof}

%This proposition makes explicit why multistep supervision cannot provide a universal optimization improvement for the design policy: auxiliary gradients can conflict with the terminal objective. Their usefulness depends jointly on the conditioning benefit of shorter credit-assignment paths and on their alignment with the terminal gradient in the design-policy parameter space.

Proposition~\ref{prop:auxiliary-alignment} shows that multistep supervision need not preserve terminal descent: auxiliary gradients may conflict with the terminal objective, and their benefit depends on their alignment with the terminal gradient. However, ensuring a descent direction does not necessarily imply an improvement over terminal-only training, since both updates may decrease the terminal loss while the multistep update performs worse.

We now strengthen this analysis by directly comparing the terminal losses obtained after a single multistep and terminal-only gradient update from the same parameters. Under an additional smoothness assumption, we obtain the following sufficient condition.
\begin{proposition}[Finite-step terminal improvement under auxiliary supervision]
\label{cor:finite_step_improvement}
Assume that $\mathcal J_T(\cdot,\psi)$ has an $L$-Lipschitz continuous gradient with respect to $\phi$, for fixed $\psi$. Let $g_T$ and $g_A$ denote the exact gradients evaluated at the same parameters $\phi$. For $\eta>0$ and $\beta>0$, consider
\[
\phi_T^+=\phi-\eta g_T,
\qquad
\phi_\beta^+=\phi-\eta(g_T+\beta g_A).
\]
Then
\begin{align}
&\mathcal J_T(\phi_\beta^+,\psi)
-\mathcal J_T(\phi_T^+,\psi)
\leq
-\eta\beta\Big(
\langle g_T,g_A\rangle
-L\eta\|g_T\|\|g_A\|
-\frac{L\eta\beta}{2}\|g_A\|^2
\Big).
\end{align}
Consequently, a sufficient condition for
$\mathcal J_T(\phi_\beta^+,\psi)
<\mathcal J_T(\phi_T^+,\psi)$
is
\begin{equation}
\label{eq:finite_step_improvement}
\langle g_T,g_A\rangle >
L\eta\|g_T\|\|g_A\|
+\frac{L\eta\beta}{2}\|g_A\|^2.
\end{equation}
\end{proposition}
\begin{proof}
For fixed $\psi$, write $f(\phi)=\mathcal J_T(\phi,\psi)$. By $L$-smoothness, applying the descent lemma between $\phi_T^+$ and $\phi_\beta^+$ gives
\begin{align}
f(\phi_\beta^+)-f(\phi_T^+)
\leq\;&
\langle\nabla f(\phi_T^+),
\phi_\beta^+-\phi_T^+\rangle
+\frac{L}{2}
\|\phi_\beta^+-\phi_T^+\|^2.
\end{align}
Since $\phi_\beta^+-\phi_T^+=-\eta\beta g_A$,
\begin{align}
f(\phi_\beta^+)-f(\phi_T^+)
\leq\;&
-\eta\beta
\langle\nabla f(\phi_T^+),g_A\rangle 
+\frac{L\eta^2\beta^2}{2}\|g_A\|^2.
\label{eq:smooth_comparison}
\end{align}
Moreover, Lipschitz continuity of the gradient implies
\[
\|\nabla f(\phi_T^+)-g_T\|
\leq L\|\phi_T^+-\phi\|
=L\eta\|g_T\|.
\]
By Cauchy--Schwarz,
\begin{align}
\langle\nabla f(\phi_T^+),g_A\rangle
&=\langle g_T,g_A\rangle
+\langle\nabla f(\phi_T^+)-g_T,g_A\rangle
\nonumber\\
&\geq
\langle g_T,g_A\rangle
-L\eta\|g_T\|\|g_A\|.
\end{align}
Substituting into~\eqref{eq:smooth_comparison}
yields
\begin{align}
&f(\phi_\beta^+)-f(\phi_T^+)\leq
-\eta\beta\Big(
\langle g_T,g_A\rangle
-L\eta\|g_T\|\|g_A\|
-\frac{L\eta\beta}{2}\|g_A\|^2
\Big).
\end{align}
Under condition~\eqref{eq:finite_step_improvement}, the right-hand side is strictly negative, proving the result.
\end{proof}
This result complements Proposition~\ref{prop:auxiliary-alignment} by distinguishing terminal descent from improvement over terminal-only optimization. While the former can hold even with moderately conflicting auxiliary gradients, the latter requires stronger alignment. In particular, as $\eta\to0$, the sufficient condition reduces to $\langle g_T,g_A\rangle>0$, while finite step sizes introduce additional smoothness-dependent terms. The guarantee concerns a single exact gradient update and does not imply a universal improvement over stochastic or multi-step training.

\subsection{Terminal-direction signal-to-noise ratio}
\label{app:terminal-snr}

We now account for stochastic gradient noise in the design-policy parameters $\phi$. Let $G_T$ be an unbiased stochastic gradient estimator of the terminal objective and $G_A$ an unbiased stochastic gradient estimator of the auxiliary objective,
\[
    \mathbb E[G_T]=g_T,
    \qquad
    \mathbb E[G_A]=g_A.
\]
The two estimators may be computed from the same simulated trajectory and are therefore generally correlated. Define
\begin{equation}
    G_{\beta}
    :=
    G_T+\beta G_A.
\end{equation}
Whenever $g_T\neq0$, let
\begin{equation}
    u
    :=
    \frac{g_T}{\|g_T\|}
\end{equation}
be the unit terminal-gradient direction, and define
\begin{equation}
\label{eq:app-snr-def}
    \operatorname{SNR}_T(G)
    :=
    \frac{
        \left(\mathbb E[u^{\top}G]\right)^2
    }{
        \operatorname{Var}(u^{\top}G)
    }.
\end{equation}

Set
\begin{align}
\label{eq:app-snr-quantities}
    \mu_T
    &:=
    \mathbb E[u^{\top}G_T]
    =
    \|g_T\|,
    \\
    \mu_A
    &:=
    \mathbb E[u^{\top}G_A]
    =
    u^{\top}g_A,
    \\
    V_T
    &:=
    \operatorname{Var}(u^{\top}G_T),
    \\
    V_A
    &:=
    \operatorname{Var}(u^{\top}G_A),
    \\
    C
    &:=
    \operatorname{Cov}
    \left(
        u^{\top}G_T,
        u^{\top}G_A
    \right).
\end{align}
Then
\begin{equation}
\label{eq:app-snr-beta-exact}
    \operatorname{SNR}_T(G_{\beta})
    =
    \frac{
        (\mu_T+\beta\mu_A)^2
    }{
        V_T+2\beta C+\beta^2V_A
    }.
\end{equation}

\begin{proposition}[Local improvement of terminal-direction gradient SNR]
\label{prop:snr}
Assume $\mu_T>0$ and $V_T>0$. Then
\begin{equation}
\label{eq:snr-derivative}
    \left.
    \frac{\mathrm d}{\mathrm d\beta}
    \log
    \operatorname{SNR}_T(G_{\beta})
    \right|_{\beta=0}
    =
    2
    \left(
        \frac{\mu_A}{\mu_T}
        -
        \frac{C}{V_T}
    \right).
\end{equation}
Consequently, sufficiently small positive auxiliary weight improves terminal-direction SNR whenever
\begin{equation}
\label{eq:snr-condition}
    \frac{\mu_A}{\mu_T}
    >
    \frac{C}{V_T}.
\end{equation}
\end{proposition}

\begin{proof}
From \eqref{eq:app-snr-beta-exact},
\begin{align}
    \log\operatorname{SNR}_T(G_{\beta})
    &=
    2\log(\mu_T+\beta\mu_A)
    -
    \log(V_T+2\beta C+\beta^2V_A).
\end{align}
Differentiating gives
\begin{align}
    \frac{\mathrm d}{\mathrm d\beta}
    \log\operatorname{SNR}_T(G_{\beta})
    &=
    \frac{2\mu_A}
         {\mu_T+\beta\mu_A}
    -
    \frac{2C+2\beta V_A}
         {V_T+2\beta C+\beta^2V_A}.
\end{align}
Evaluating at $\beta=0$ yields
\[
    2
    \left(
        \frac{\mu_A}{\mu_T}
        -
        \frac{C}{V_T}
    \right).
\]
A strictly positive derivative implies that $\operatorname{SNR}_T(G_{\beta}) > \operatorname{SNR}_T(G_T)$ for all sufficiently small $\beta>0$.
\end{proof}

The condition admits a direct interpretation. The quantity $\mu_A$ measures
the mean auxiliary gradient projected onto the terminally useful direction,
whereas $C$ measures the amount of stochastic variation that the auxiliary
gradient shares with the terminal gradient in that same direction. Auxiliary
supervision improves local terminal-direction SNR when the additional aligned
signal is sufficiently large relative to this covariance contribution.

For completeness, an exact finite-$\beta$ comparison follows directly from
\eqref{eq:app-snr-beta-exact}. For $\beta>0$ such that $\operatorname{Var}(u^{\top} G_\beta) > 0$, we have $\operatorname{SNR}_T(G_{\beta}) > \operatorname{SNR}_T(G_T)$
if and only if
\begin{equation}
\label{eq:app-exact-snr-condition}
    2\mu_T
    \big(
        \mu_A V_T-\mu_T C
    \big)
    +
    \beta
    \big(
        \mu_A^2V_T-\mu_T^2V_A
    \big)
    >0.
\end{equation}
The local criterion
\eqref{eq:snr-condition} is precisely the first-order version of this
condition. Notice also that when $G_T$ and $G_A$ are estimated independently, $C=0$. In this special case, any auxiliary estimator satisfying $\mu_A>0$ locally increases the terminal-direction SNR for sufficiently small $\beta$.

Importantly, terminal-direction SNR is not by itself a measure of whether the resulting gradient is useful for terminal optimization. Its numerator is squared, so a stochastic gradient whose mean projection is large but points strongly against the terminal gradient can still have a large SNR. In particular, at finite \(\beta\), a meaningful optimization interpretation additionally requires the alignment condition
\[
    \mathbb E[u^\top G_\beta]
    =
    \mu_T+\beta\mu_A
    >0,
\]
which is equivalent to $ \langle g_T,g_\beta\rangle>0$ and therefore to the first-order terminal-descent condition of Proposition~\ref{prop:auxiliary-alignment}. The SNR should thus be interpreted jointly with gradient alignment: it quantifies the reliability of the signal along the terminal direction, but not whether that signal has the correct sign.

The preceding results isolate three complementary effects of multistep supervision for long-horizon terminal problems. First, Proposition~\ref{prop:pathwise-gradient-decomposition} shows that a terminal loss supervises an early acquisition decision only through the full remaining rollout, whereas multistep losses introduce additional paths ending at intermediate horizons. Second, Proposition~\ref{prop:jacobian-path-length} shows that the sensitivity carried by these paths is governed by products of rollout Jacobians, whose conditioning can deteriorate multiplicatively with temporal depth. Intermediate losses therefore provide structurally shorter alternatives to the terminal credit-assignment path. Third, Propositions~\ref{prop:auxiliary-alignment} and~\ref{prop:snr} show that shorter paths are beneficial only when the resulting auxiliary gradient remains sufficiently aligned with the terminal task and contributes useful signal relative to its additional stochastic variation.

\newpage
\section{Architecture}
\label{app:architecture}

Throughout the paper, we parameterize the design and downstream action policies by differentiable neural networks, denoted respectively by $\pi_d^\phi$ and $\pi_a^\psi$. The specific architecture can be chosen according to the structure of the experimental problem, but a common choice is an encoder--aggregator--emitter decomposition, in which past design--outcome pairs are first embedded locally, then combined into a representation of the acquisition history, and finally mapped to the next design or downstream action. The aggregation mechanism can be adapted to the statistical structure of the task: permutation-invariant architectures such as DeepSets with symmetric pooling are natural for exchangeable histories, recurrent networks such as LSTMs can encode ordered or non-exchangeable trajectories, while Transformer-based aggregators provide a flexible attention-based alternative. The action policy can follow the same general construction, possibly with shared encoders or history representations to encourage a common representation between acquisition and decision-making, or instead use a simpler task-specific network when the downstream mapping is sufficiently direct. Our framework does not depend on any particular architectural choice, provided that the resulting computation graph remains differentiable and compatible with pathwise optimization.

\paragraph{Design policy architecture.}
For all experiments, we use the same TNP-like design-policy architecture as in \citet{rossa2026actionbed}; see Appendix~E therein for full details. Briefly, each past design--outcome pair $(\xi_t,y_t)$ is encoded using separate MLPs and fused into a latent history token. The resulting sequence is processed by a Transformer-based history aggregator augmented with learned temporal embeddings and a decision token, whose final representation summarizes the information relevant for selecting the next acquisition. An MLP emitter then maps this representation to the next design $\xi_{t+1}$. In our implementation, the history aggregator uses two Transformer encoder layers with four attention heads and feedforward dimension $128$, while the design, outcome, fusion, and emitter modules are lightweight MLPs. This architecture is kept fixed across the long-horizon experiments, so that differences in performance arise from the training objective rather than from the design-policy parameterization.

\paragraph{Multistep downstream action network.}
To produce a downstream prediction after every acquisition step, we use a simple shared MLP acting on fixed-size representations of the observed history; see Table~\ref{tab:multistep-action-architecture} for additional details. Given a trajectory prefix $h_t = \{(\xi_s,y_s)\}_{s=1}^{t},\ t\leq T$, we first concatenate each design--observation pair, $z_s = [\xi_s;y_s] \in \mathbb{R}^{d_\xi+d_y}$, and construct a fixed-length representation by padding all unobserved future entries with zeros:
\begin{equation}
    x_t
    =
    \operatorname{vec}
    \left(
        z_1,\ldots,z_t,
        0,\ldots,0
    \right)
    \in
    \mathbb{R}^{T(d_\xi+d_y)}.
\label{eq:multistep-action-input}
\end{equation}
The same downstream network $f_\psi$ is then applied independently to every prefix,
\begin{equation}
    \hat a_t
    =
    f_\psi(x_t),
    \qquad
    t=1,\ldots,T,
    \label{eq:multistep-action-network}
\end{equation}
yielding a sequence of predictions $(\hat a_1,\ldots,\hat a_T) \in \mathbb{R}^{T\times d_a}$,
where $d_a$ denotes the dimension of the downstream action. Importantly, the network parameters are shared across all acquisition steps: the model therefore learns a single mapping from partially observed, zero-padded histories to downstream actions, rather than using a different prediction head at each horizon. During multistep training, the prediction $\hat a_t$ is evaluated using the downstream loss at every supervised prefix. At test time, the same architecture can either return the complete sequence of intermediate decisions or only the final action $\hat a_T$. This architecture intentionally remains lightweight. It does not maintain a recurrent hidden state or explicitly aggregate the history through attention; temporal position is instead encoded implicitly by the location of each design--observation pair in the flattened, zero-padded input. This makes the downstream predictor inexpensive and ensures that improvements obtained with multistep supervision are not confounded with the introduction of a substantially more expressive action architecture.

\begin{table}[H]
    \centering
    \caption{Architecture of the multistep downstream action network.}
    \label{tab:multistep-action-architecture}
    \begin{tabular}{lll}
        \toprule
        \textbf{Component} & \textbf{Dimension} & \textbf{Description} \\
        \midrule
        Design--observation pair
        & $d_\xi+d_y$
        & $z_t=[\xi_t;y_t]$ \\

        Padded history
        & $T\times(d_\xi+d_y)$
        & $(z_1,\ldots,z_t,0,\ldots,0)$ \\

        Flattened input
        & $T(d_\xi+d_y)$
        & Input to the shared MLP \\

        Hidden layers
        & $(h_1,\ldots,h_L)$
        & Fully connected layers \\

        Output
        & $d_a$
        & Downstream action $\hat a_t$ \\
        \bottomrule
    \end{tabular}
\end{table}

Table~\ref{tab:multistep-action-hparams} summarizes the hyperparameters of the action-policy network across all tasks considered in this paper. The hidden architecture is kept fixed across experiments, while the input/output dimensions and final output transformation are adapted to the downstream task.

\begin{table}[H]
    \centering
    \caption{Hyperparameters of the downstream MLP used in the experiments.}
    \label{tab:multistep-action-hparams}
    \begin{tabular}{lc}
        \toprule
        \textbf{Parameter} & \textbf{Value} \\
        \midrule
        Number of hidden layers & $3$ \\
        Hidden dimensions & $(512, 256, 128)$ \\
        Hidden activation & \texttt{GELU} \\
        Output activation & Task dependent \\
        Input dimension & $T(d_\xi+d_y)$ \\
        Output dimension & $d_a$ \\
        Parameter sharing across steps & Yes \\
        \bottomrule
    \end{tabular}
\end{table}

\paragraph{Alternative architectures and representation sharing.}
The downstream predictor could naturally be made substantially more expressive. In particular, since the design policy $\pi_d^\phi$ already constructs learned representations of the experimental history through its encoder and aggregation modules, the action policy could reuse part or all of this backbone. For example, the two policies could share the design and observation encoders, a common pair representation, or even the complete history aggregator, while retaining separate task-specific output heads. Such weight sharing could provide a richer representation to the downstream predictor, reduce redundant computation, and strengthen the coupling between acquisition and decision-making by allowing both objectives to shape a common latent representation. More generally, the multistep action policy itself could adopt the same encoder--aggregator--emitter architecture as the design policy, using DeepSets, recurrent networks, or Transformer-based aggregation depending on the structure of the experimental history.

We deliberately do not explore these architectural extensions here. Our objective is not to maximize absolute downstream predictive performance, but to isolate the effect of the proposed multistep training objective under a simple and controlled action-policy parameterization. This choice also facilitates comparison with \textsc{Action-BED}, whose terminal downstream policy is likewise implemented using a relatively simple MLP. Using a substantially richer multistep action network or sharing the design-policy backbone would introduce an additional source of performance gain and would therefore make it harder to attribute differences specifically to multistep supervision. Investigating shared representations and more expressive multistep action architectures is left for future work.

\newpage
\section{Experimental Details}
\label{app:experimental_details}

For each experimental task, we provide a detailed description of the experimental setting, including the data-generating process, the considered objectives and loss functions, the architectures of all baseline methods, the training hyperparameters, and all additional details required to reproduce our results. Whenever possible, we make only minimal modifications to the original baseline implementations, so as to preserve their intended training procedures and ensure a fair comparison with \method{}. We further report additional ablations and experimental results to better characterize and contextualize the empirical findings presented in the main paper.

All experiments were implemented in PyTorch \citep{Paszke2019PyTorch}, and all models were trained on the same compute server equipped with an NVIDIA H100 GPU with 80GB of memory (Hopper architecture) and 64 CPU cores. Each training run was performed on a single GPU, ensuring that comparisons of computational cost are not confounded by differences in hardware or parallelization.

\subsection{Dynamic Tracking}
\label{app:dynamic_tracking}

We consider a sequential tracking problem in which an adaptive sensor must localize a moving target throughout a deployment horizon of length $T$. In contrast to classical tasks, the latent quantity of interest is no longer static but evolving between acquisitions according to stochastic dynamics. The objective is therefore inherently sequential, as accurate decisions are required throughout the trajectory rather than only after the final observation.

\paragraph{Target dynamics.}
The target evolves in a two-dimensional domain $\mathcal{X}\subset\mathbb{R}^2$. Its latent state at time $t$ is $s_t=(x_t,v_t,m_t)$, where $x_t\in\mathbb{R}^2$ denotes its position, $v_t\in\mathbb{R}^2$ its velocity, and $m_t\in\{1,\ldots,M\}$ its current motion regime. Each episode is initialized from latent parameters
\[
    \theta
    =
    \bigl(
        x_0,
        v_0,
        m_0,
        p_{\mathrm{switch}},
        \sigma_{\mathrm{dyn}}
    \bigr),
\]
with independent priors
\begin{align*}
    x_0 &\sim \mathcal{N}(\mu_x,\Sigma_x),
    &
    v_0 &\sim \mathcal{N}(\mu_v,\Sigma_v), \\
    m_0 &\sim \operatorname{Categorical}(\pi),
    &
    p_{\mathrm{switch}}
    &\sim
    \operatorname{Beta}(\alpha_s,\beta_s), \\
    \sigma_{\mathrm{dyn}}
    &\sim
    \operatorname{LogNormal}(\mu_\sigma,\sigma_\sigma^2).
\end{align*}

We use a switching coordinated-turn model with three motion regimes corresponding to straight motion, left turns, and right turns,
\[
    \omega_1=0,
    \qquad
    \omega_2=+\omega_0,
    \qquad
    \omega_3=-\omega_0.
\]
Conditionally on the current regime, the dynamics are
\begin{align}
    v_{t+1}
    &=
    R(\omega_{m_t}\Delta t)v_t
    +
    \sigma_{\mathrm{dyn}}c_v\varepsilon_t^v,
    \label{eq:tracking-velocity}\\
    x_{t+1}
    &=
    x_t
    +
    \Delta t\,v_{t+1}
    +
    \sigma_{\mathrm{dyn}}c_x\varepsilon_t^x,
    \label{eq:tracking-position}
\end{align}
where
\[
    R(\varphi)
    =
    \begin{pmatrix}
        \cos\varphi & -\sin\varphi \\
        \sin\varphi & \cos\varphi
    \end{pmatrix},
\]
and $\varepsilon_t^x,\varepsilon_t^v\sim\mathcal{N}(0,I_2)$ are independent process-noise variables. The motion regime evolves according to
\begin{equation*}
    m_{t+1}
    =
    \begin{cases}
        m_t,
        & \text{with probability }1-p_{\mathrm{switch}},\\
        m'\neq m_t,
        & \text{with probability }p_{\mathrm{switch}},
    \end{cases}
    \label{eq:tracking-regime}
\end{equation*}
where, conditional on a switch, the new regime is sampled uniformly among the remaining regimes. 

\paragraph{Observation model.}
At each step $t$, the design policy selects a sensor location $\xi_t\in\mathcal{X}$. The measurement depends on the distance between the sensor and the current target position. We define the noiseless log-intensity as
\begin{equation}
    \mu(x_t,\xi_t)
    =
    \log\left(
        b+
        \frac{1}{
            m+\|\xi_t-x_t\|_2^2
        }
    \right),
    \label{eq:tracking-intensity}
\end{equation}
where $b>0$ is a background signal level and $m>0$ prevents singular behavior near the target. The observation is then generated as
\begin{equation}
    y_t
    =
    \mu(x_t,\xi_t)
    +
    \sigma_y\varepsilon_t^y,
    \qquad
    \varepsilon_t^y\sim\mathcal{N}(0,1).
    \label{eq:tracking-observation}
\end{equation}
Hence, the sensing mechanism is closely related to the source location finding model, while the signal source itself now follows a stochastic, regime-switching trajectory. Table~\ref{tab:dynamic-tracking-parameters} details all the parameters used for this task. 

\paragraph{Downstream objective.}
After observing $h_t$ the downstream action policy produces an estimate of the target's current position, $\hat x_t = \pi_a(h_t)$. Prediction accuracy at step $t$ is measured using the squared localization error $\ell_t= \ell_{\mathrm{track}}(x_t,\hat x_t) = \|\hat x_t-x_t\|_2^2$. The corresponding, uniformly weighted, multistep objective is
\begin{equation}
    \ell^{\mathrm{MS}}_{\text{track}}(\hat{x}, x)
    =
    \frac{1}{T}
    \sum_{t=1}^{T}
    \|\hat x_t-x_t\|_2^2.
    \label{eq:tracking-multistep-loss}
\end{equation} 
Unlike in static localization, the prediction target itself changes with $t$. Consequently, each term evaluates a distinct tracking decision using only the experimental information available up to that point. The objective therefore directly measures the ability of the acquisition policy to maintain accurate localization throughout the rollout. For dynamic tracking, the latent variable in the general formulation may be augmented to include the stochastic target trajectory, whereas $\theta$ denotes only the episode-level parameters governing its dynamics.

\begin{table}[t]
    \centering
    \caption{
        \textbf{Dynamic tracking experimental parameters.}
        Parameters of the target dynamics, latent prior, and observation model.
    }
    \label{tab:dynamic-tracking-parameters}
    \begin{tabular}{lll}
        \toprule
        \textbf{Parameter} & \textbf{Description} & \textbf{Value} \\
        \midrule

        \multicolumn{3}{l}{\textit{Episode and state space}} \\[2pt]
        $T$
        & Acquisition horizon
        & $\in \{20, 40, 60\}$ \\

        $\dim(\mathcal X)$
        & Position/design dimension
        & $2$ \\

        $\Delta t$
        & Time step
        & $1.0$ \\

        $M$
        & Number of motion regimes
        & $3$ \\

        \midrule
        \multicolumn{3}{l}{\textit{Initial-state and trajectory prior}} \\[2pt]

        $\mu_x$
        & Initial-position mean
        & $(0.5,\,0.5)$ \\

        $\Sigma_x$
        & Initial-position covariance
        & $0.15^2 I_2$ \\

        $\mu_v$
        & Initial-velocity mean
        & $(0,\,0)$ \\

        $\Sigma_v$
        & Initial-velocity covariance
        & $0.08^2 I_2$ \\

        $\pi$
        & Initial regime probabilities
        & $(1/3,\,1/3,\,1/3)$ \\

        $\alpha_s$
        & Beta prior shape for $p_{\mathrm{switch}}$
        & $1$ \\

        $\beta_s$
        & Beta prior shape for $p_{\mathrm{switch}}$
        & $19$ \\

        $\mu_\sigma$
        & Log-normal location for $\sigma_{\mathrm{dyn}}$
        & $\log(10^{-2})$ \\

        $\sigma_\sigma$
        & Log-normal scale for $\sigma_{\mathrm{dyn}}$
        & $0.5$ \\

        \midrule
        \multicolumn{3}{l}{\textit{Motion dynamics}} \\[2pt]

        $\omega_1$
        & Straight-motion turn rate
        & $0$ \\

        $\omega_2$
        & Left-turn rate
        & $+0.15$ \\

        $\omega_3$
        & Right-turn rate
        & $-0.15$ \\

        $c_x$
        & Position process-noise factor
        & $1.0$ \\

        $c_v$
        & Velocity process-noise factor
        & $1.0$ \\

        \midrule
        \multicolumn{3}{l}{\textit{Observation model}} \\[2pt]

        $b$
        & Background signal level
        & $0.1$ \\

        $m$
        & Inverse-distance regularization
        & $10^{-4}$ \\

        $\sigma_y$
        & Observation-noise standard deviation
        & $0.25$ \\

        $\dim(y_t)$
        & Observation dimension
        & $1$ \\

        \bottomrule
    \end{tabular}
\end{table}

\paragraph{Baselines and experimental protocol.}
We evaluate the different acquisition strategies on the task of predicting the target location throughout the entire trajectory, considering increasingly long horizons \(T\in\{20,40,60\}\). Increasing the rollout length progressively makes the tracking problem more challenging: the policy must use a growing sequence of designs and noisy observations to maintain an accurate estimate of the target location as process uncertainty accumulates, while implicitly inferring the latent characteristics governing its motion. Importantly, the downstream quantity of interest is here an \emph{evolving latent state}, \(x_t\), rather than a fixed component of \(\theta\). Moreover, even exact knowledge of the episode-level parameters \(\theta\) does not determine the future target trajectory, which additionally depends on stochastic regime transitions and process noise. Consequently, evaluating the likelihood required by standard EIG-based acquisition methods entails marginalizing over the full latent state trajectory, making such approaches particularly cumbersome and poorly matched to this setting; we therefore do not include EIG-optimizing baselines. 

We compare \method{} against a random acquisition policy \textsc{Random}, \textsc{Action-BED}, and a particle-filtering approach paired with a learned fixed sensor rule. Each policy-based method is trained using its native objective. To obtain a meaningful random acquisition policy, we sample designs from the time-aggregated prior-predictive distribution of target locations,
\[
q_{\mathrm{rand}}(\xi)
=
\frac{1}{T}\sum_{t=1}^{T} p(x_t=\xi).
\]
We approximate $q_{\mathrm{rand}}$ empirically by simulating $50{,}000$ trajectories from the prior dynamics and pooling the target positions across all trajectories and time steps. The \textsc{Random} baseline then draws sensor locations from this fixed empirical distribution, independently of the observed history. This ensures that random designs remain concentrated in regions that are plausible under the target dynamics, rather than being sampled uniformly over an arbitrary spatial domain.

\begin{table}[t]
\centering
\caption{\textbf{Training hyperparameters for the dynamic tracking experiment.}}
\label{tab:tracking-training}
\begin{tabular}{lccc}
\toprule
\textbf{Hyperparameter}
& \textbf{Action-BED}
& \textbf{\method{}} \\
\midrule
\textbf{Policy Training} \\
Batch size                            & $2{,}000$ & $2{,}000$ \\
Training iterations                   & $2\times 10^5$ & $2\times 10^5$ \\
Seed                                  & $42$ & $42$ \\
\midrule
\textbf{Policy Optimization} \\
Optimizer                          & Adam & Adam \\
Betas, $\beta$                     & $(0.9, 0.999)$ & $(0.9, 0.999)$ \\
Learning rate                      & $5 \times 10^{-4}$ & $5 \times 10^{-4}$ \\
Scheduler                          & ExpLR & ExpLR\\
Decay                              & $0.95$ & $0.95$ \\
Decay period                       & $2{,}000$ & $2{,}000$ \\
Max. gradient norm (clipping)            & $1.0$ & $1.0$ \\
\midrule
\textbf{Action-Policy Retraining} \\
Retraining iterations                    & $2\times 10^5$ & -- \\
Learning rate                            & $5 \times 10^{-4}$ & -- \\
Betas, $\beta$                           & $(0.9, 0.999)$ & -- \\
Max. gradient norm (clipping)            & $1.0$ & -- \\
\bottomrule
\end{tabular}
\end{table}

Because tracking is inherently online and the downstream decision is itself trajectory-valued, only \method{} directly optimizes predictive performance across the full acquisition trajectory. To obtain a common evaluation protocol, we subsequently freeze the design policy produced by each method and train the same multistep action network on trajectories generated by that policy, using the resulting sequence of designs and observations to predict the target location at every step. The architecture and training parameters are kept the same for training \method{} and the separate action network used for the baselines. This separates the quality of the learned acquisition strategy from differences in downstream estimators and allows all methods to be compared through the same per-step tracking loss. Training and evaluation hyperparameters are reported in Table~\ref{tab:tracking-training}.

\paragraph{Oracle particle filter baseline.}
We compare against a bootstrap particle filter with $N = 65{,}536$ particles. The filter is an ``oracle'' because it is given privileged information that the other methods lack: the true switching probability and trajectory-noise scale of each episode. The initial state is not revealed and is drawn from the prior. Particles are resampled systematically whenever the effective sample size drops below $N/2$, then jittered to counter degeneracy~\citep{gordon1993novel} by adding Gaussian noise to each particle's position and velocity, with standard deviation $0.3$ times the posterior standard deviation. The position estimate at each step is the weighted particle mean. To choose sensor positions, we use a heuristic that circles the filter's predicted target position, advancing a quarter turn each step:
\begin{equation}
  \xi_t = \bar{x}_{t \mid t-1}
    + \max\!\left(0.05,\; 2\, s_t\right)
      \left(\cos\tfrac{t\pi}{2},\; \sin\tfrac{t\pi}{2}\right),
\end{equation}
where $\bar{x}_{t \mid t-1}$ and $\Sigma_{t \mid t-1}$ are the weighted mean and covariance
of the predicted particle positions, and $s_t = \sqrt{\operatorname{tr}(\Sigma_{t \mid t-1})/2}$. The sensor therefore moves closer as the belief tightens.

\subsubsection{Additional Ablation}
\paragraph{Robustness to initial-state uncertainty.}
We further assess robustness to the uncertainty in the target's initial state by varying the standard deviations of the initial position and velocity priors, while keeping their means and all other model parameters fixed. Specifically, we consider low, original, and high uncertainty regimes, with $(\sigma_x,\sigma_v)\in\{(0.075,0.04),(0.15,0.08),(0.30,0.16)\}$. Both methods are independently retrained for each regime under matched architectures and training budgets. As shown in Table~\ref{tab:tracking-initialization-robustness}, tracking error increases with initial-state uncertainty for both methods. Nevertheless, \method{} consistently achieves substantially lower trajectory-averaged MSE, reducing errors by factors of approximately $13.0$, $14.0$, and $7.7$ across the three regimes, respectively. These results demonstrate that the benefits of multistep supervision persist across different levels of initial-state uncertainty, including substantially more diffuse initial-state distributions.

\begin{table}[t]
\centering
\small
\caption{
\textbf{Robustness to initial-state uncertainty in dynamic tracking ($T=40$).}
Trajectory-averaged tracking MSE ($10^{-3}$) across three levels of initial-state uncertainty, controlled by the standard deviations $(\sigma_x,\sigma_v)$ of the initial position and velocity distributions:
$x_0 \sim \mathcal{N}(\mu_x,\sigma_x^2 I_2)$ and
$v_0 \sim \mathcal{N}(\mu_v,\sigma_v^2 I_2)$.
The prior means and all other dynamics parameters are held fixed.
Both methods are independently retrained for each uncertainty level with matched architectures and training budgets.
Results are reported as mean $\pm$ standard error over $10{,}000$ simulated trajectories.
}

\label{tab:tracking-initialization-robustness}
\setlength{\tabcolsep}{7pt}
\begin{tabular}{lccccc}
\toprule
\textbf{Method}
& \textbf{Low}
& \textbf{Original}
& \textbf{High} \\
& $(0.075,0.04)$
& $(0.15,0.08)$
& $(0.30,0.16)$ \\
\midrule

\textsc{Action-BED}
& $24.26 \pm 0.37$
& $45.24 \pm 0.36$
& $63.77 \pm 0.41$ \\

\method{}
& $1.87 \pm 0.14$
& $3.22 \pm 0.05$
& $8.27 \pm 0.11$ \\

\bottomrule
\end{tabular}
\end{table}

%\begin{figure}[t]
%    \centering
%
%    \begin{subfigure}[t]{0.34\textwidth}
%        \centering
%        \includegraphics[width=\linewidth]{plots/trajectory tracking - random.png}
%        \caption{\textsc{Random}}
%        \label{fig:traj-t60-random}
%    \end{subfigure}
%    \hfill
%    \begin{subfigure}[t]{0.34\textwidth}
%        \centering
%        \includegraphics[width=\linewidth]{plots/trajectory tracking - Action-BED.png}
%        \caption{\textsc{Action-BED}}
%        \label{fig:traj-t60-abed}
%    \end{subfigure}
%    \hfill
%    \begin{subfigure}[t]{0.28\textwidth}
%        \centering
%        \includegraphics[width=\linewidth]{plots/trajectory tracking - MS Action-BED.png}
%        \caption{\method{}}
%        \label{fig:traj-t60-msabed}
%    \end{subfigure}

%    \caption{
%        \textbf{Dynamic tracking experimental trajectories. ($T=60$)}
%        Representative acquisition trajectories each method.
%        Sensor locations adapt throughout the rollout to maintain localization
%        of the evolving target.
%    }
%    \label{fig:tracking-trajectories}
%\end{figure}

\subsection{Constant Elasticity of Substitution (CES)}
\label{app:ces}

\paragraph{Setting.} At each experimental step \(t\in\{1,\ldots,T\}\), the participant is presented with a pair of baskets $\xi_t=(\xi_t^{(1)},\xi_t^{(2)}) \in [0,100]^6,$ and reports their relative preference through a scalar response \(y_t\in[0,1]\). Values close to \(0\) or \(1\) indicate a strong preference for one of the two baskets, whereas values near \(1/2\) indicate approximate indifference. Following the standard CES benchmark, the latent parameter is $\theta=(\rho,\alpha,u) \in \R^5$, where \(\rho\in(0,1)\) controls the elasticity of substitution between goods, \(\alpha =(\alpha_1,\alpha_2,\alpha_3)\in\Delta_3\) represents the participant's relative preferences for the three goods, and \(u>0\) controls the sensitivity of the reported preference to utility differences. The utility assigned to a basket \(x=(x_1,x_2,x_3)\) is
\[
    U_\theta(x)
    =
    \left(
        \sum_{i=1}^{3}\alpha_i x_i^\rho
    \right)^{1/\rho}.
\]
We use the conventional prior
\[
    \rho\sim\operatorname{Beta}(1,1),
    \qquad
    \alpha\sim\operatorname{Dirichlet}(1,1,1),
    \qquad
    \log u\sim\mathcal N(1,3).
\]
Given a design \(\xi=(\xi^{(1)},\xi^{(2)})\), the participant's response is generated from a noisy latent utility difference,
\begin{equation}
    \eta
    \sim
    \mathcal N\!\left(
        u\bigl[
            U_\theta(\xi^{(1)})
            -
            U_\theta(\xi^{(2)})
        \bigr],
        \;
        u^2\tau^2
        \bigl(1+\|\xi^{(1)}-\xi^{(2)}\|_2\bigr)^2
    \right),
\end{equation}
which is mapped to the unit interval through a logistic link,
\[
    y
    =
    \operatorname{clip}
    \left(
        \sigma(\eta),
        \varepsilon,
        1-\varepsilon
    \right),
    \qquad
    \sigma(z)=\frac{1}{1+e^{-z}}
\]
The heteroskedastic noise reflects the intuition that comparisons become less reliable when the two baskets are very different, while the logistic transformation converts the latent utility difference into a bounded preference score.

\paragraph{Task objective.} Our objective differs from the one traditionally considered for this benchmark. Previous BED formulations primarily seek a sequence of designs that maximizes information about the participant's latent preference parameter \(\theta\). Here, data acquisition is ultimately decision-oriented: the collected responses should enable the model not only to identify the participant's preferences, but also to provide useful downstream basket recommendations. In particular, at the beginning of each episode, we independently sample a price vector
\[
    p=(p_1,p_2,p_3),
    \qquad
    p_i\sim\operatorname{Unif}(1,2),
\]
which remains fixed throughout the episode and is provided as additional context to the action policy $\pi_a$. Given a fixed budget \(B\), the downstream decision problem is to recommend a basket maximizing the participant's latent utility subject to the budget constraint,
\begin{equation}
    a^\star(\theta,p)
    \in
    \arg\max_{a\in\mathbb R_+^3}
    U_\theta(a)
    \qquad
    \text{s.t.}\qquad
    p^\top a\leq B.
\end{equation}
Given the history \(h_t=\{(\xi_s,y_s)\}_{s=1}^{t}\) and the episode-specific prices \(p\), the action policy therefore produces a feasible recommendation $a_t=\pi_a(h_t,p)$, under the constraint $p^\top a_t=B$. We measure its performance through the normalized utility regret
\[
    r_t(\theta,p)
    =
    1-
    \frac{U_\theta(a_t)}
         {U_\theta(a^\star(\theta,p))}.
\]
Consequently, the acquisition policy is encouraged to collect information that is specifically relevant to the downstream recommendation problem, rather than information that is merely informative about every component of \(\theta\).

We additionally account for participants potentially leaving the experiment before its maximum horizon \(T\). We model this through a constant hazard rate \(q\in(0,1]\). Conditional on remaining in the experiment until step \(t<T\), a participant leaves after that interaction with probability \(q\). The resulting effective recommendation horizon \(H\) follows a truncated geometric distribution,
\[
    \Pr(H=t)
    =
    \begin{cases}
        q(1-q)^{t-1}, & t<T,\\[2mm]
        (1-q)^{T-1}, & t=T,
    \end{cases}
\]
where the final probability accounts for all participants who remain in the experiment until its maximal horizon. These probabilities sum to one and directly define the multistep weights \(\lambda_t=\Pr(H=t)\). Our training objective is therefore
\begin{equation}
    \sum_{t=1}^{T}
    \lambda_t\,
    \mathbb E\!\left[
        r_t(\theta,p)
    \right]
    =
    \mathbb E\!\left[
        r_H(\theta,p)
    \right].
\end{equation}
Thus, the multistep objective has a direct decision-theoretic interpretation as the expected recommendation regret under a stochastic participation horizon. The acquisition policy must trade off the value of collecting additional preference information against the risk that the participant leaves before subsequent recommendations can be reached, thereby encouraging high-quality recommendations throughout the interaction rather than only at a predetermined terminal horizon.

\begin{table}[H]
\centering
\caption{Parameters of the CES task.}
\label{tab:ces-parameters}
\begin{tabular}{l c}
\toprule
\textbf{Parameter} & \textbf{Value} \\
\midrule
Number of goods & $3$ \\
Maximal horizon, $T$ & $10$ \\
$\tau$ & $0.005$ \\
$\varepsilon$ & $2^{-22}$ \\
Budget, $B$ & $100$ \\
Hazard rate  & $q \in \{0.05, 0.1, 0.2, 0.3, 0.4\}$ \\
\bottomrule
\end{tabular}
\end{table}

\paragraph{Baselines and experimental protocol.}
We compare \method{} against \textsc{Random}, \textsc{DAD}, and \textsc{Action-BED}. Each baseline is first trained according to its native objective: \textsc{DAD} learns an acquisition policy by maximizing the sPCE objective, whereas \textsc{Action-BED} jointly learns acquisition and action policies to minimize recommendation regret at the terminal horizon $T$. \textsc{Random} requires no training and independently samples each design as \(\xi_t\sim\mathcal U([0,100]^6)\).

To evaluate all methods under the same stochastic-horizon decision objective, we subsequently freeze each pretrained acquisition policy and, for every hazard rate \(q\) considered in the experiment, train a new multistep action policy using the same architecture, objective, and optimization protocol as the action policy of \method{}. This isolates the decision-relevance of the information collected by each acquisition strategy, because all methods are evaluated through the expected recommendation regret induced by the same distribution over participant stopping times, while differing only in how their designs are acquired. This protocol is conservative in terms of compute for \method{} as each baseline receives a full training budget for its acquisition policy and an additional budget for the hazard-specific action policy, whereas \method{} jointly trains its acquisition and action policies within a single training budget.

\paragraph{Training details.}
All learned acquisition policies use the same design-policy network architecture. Since CES designs must lie in \([0,100]^6\), we apply a sigmoid activation to the emitter output followed by rescaling to \([0,100]\), ensuring that every proposed pair of baskets remains within the admissible design space. For \textsc{DAD}, we optimize the sPCE objective using the REINFORCE gradient estimator. A pathwise gradient through the observation model is not directly applicable because the clipped CES response distribution contains atoms at the clipping boundaries \(y=\varepsilon\) and \(y=1-\varepsilon\). The remaining methods are trained end-to-end through their respective differentiable objectives. For the action policy, the only architectural difference compared to the description in Appendix~\ref{app:architecture} is the input dimension. Indeed, we augment the history with the price vector $p$ so the policy can learn to make useful recommendations under the budget constraint. Unless stated otherwise, the architectural and optimization hyperparameters are shared across methods whenever applicable.

\begin{table}[t]
\centering
\caption{\textbf{Training hyperparameters for the CES experiment.}}
\label{tab:ces-training-hparams}
\begin{tabular}{lccc}
\toprule
\textbf{Hyperparameter}
& \textbf{DAD}
& \textbf{Action-BED}
& \textbf{\method{}} \\
\midrule
\textbf{Policy Training} \\
Batch size                            & $2{,}000$ & $2{,}000$ & $2{,}000$ \\
Training iterations                   & $10^5$ & $10^5$ & $10^5$ \\
Seed                                  & $42$ & $42$ & $42$ \\
Contrastive samples, $L$             & $2{,}000$ & -- & -- \\
\midrule
\textbf{Policy Optimization} \\
Design objective                   & sPCE & Terminal regret & Multistep regret \\
Gradient estimator                 & REINFORCE & Pathwise & Pathwise \\
Optimizer                          & Adam & Adam & Adam \\
Betas, $\beta$                     & $(0.9, 0.999)$ & $(0.9, 0.999)$ & $(0.9, 0.999)$ \\
Learning rate                      & $5 \times 10^{-5}$ & $5 \times 10^{-4}$ & $5 \times 10^{-4}$ \\
Scheduler                          & ExpLR & ExpLR & ExpLR\\
Decay                              & $0.95$ & $0.95$ & $0.95$ \\
Decay period                       & $2{,}000$ & $2{,}000$ & $2{,}000$ \\
\midrule
\textbf{Action-Policy Retraining} \\
Retraining iterations                            & $10^5$ & $10^5$ & -- \\
Learning rate                            & $5 \times 10^{-4}$ & $5 \times 10^{-4}$ & -- \\
Betas, $\beta$                            & $(0.9, 0.999)$ & $(0.9, 0.999)$ & -- \\
\bottomrule
\end{tabular}
\end{table}

\paragraph{Evaluation details.}
For each hazard rate \(q\), we evaluate all policies over \(10{,}000\) independent rollouts for the expected recommendation regret induced by the stopping-time distribution. In particular, varying \(q\) controls the urgency of the recommendation problem: larger hazard rates place greater emphasis on early recommendations, whereas smaller rates allow the policy to exploit longer acquisition trajectories. For \method{}, this trade-off directly affects the acquisition policy itself, which can adapt its designs to when accurate recommendations are most likely to be required.

\begin{figure*}[t]
    \centering
    \includegraphics[width=0.75\textwidth]{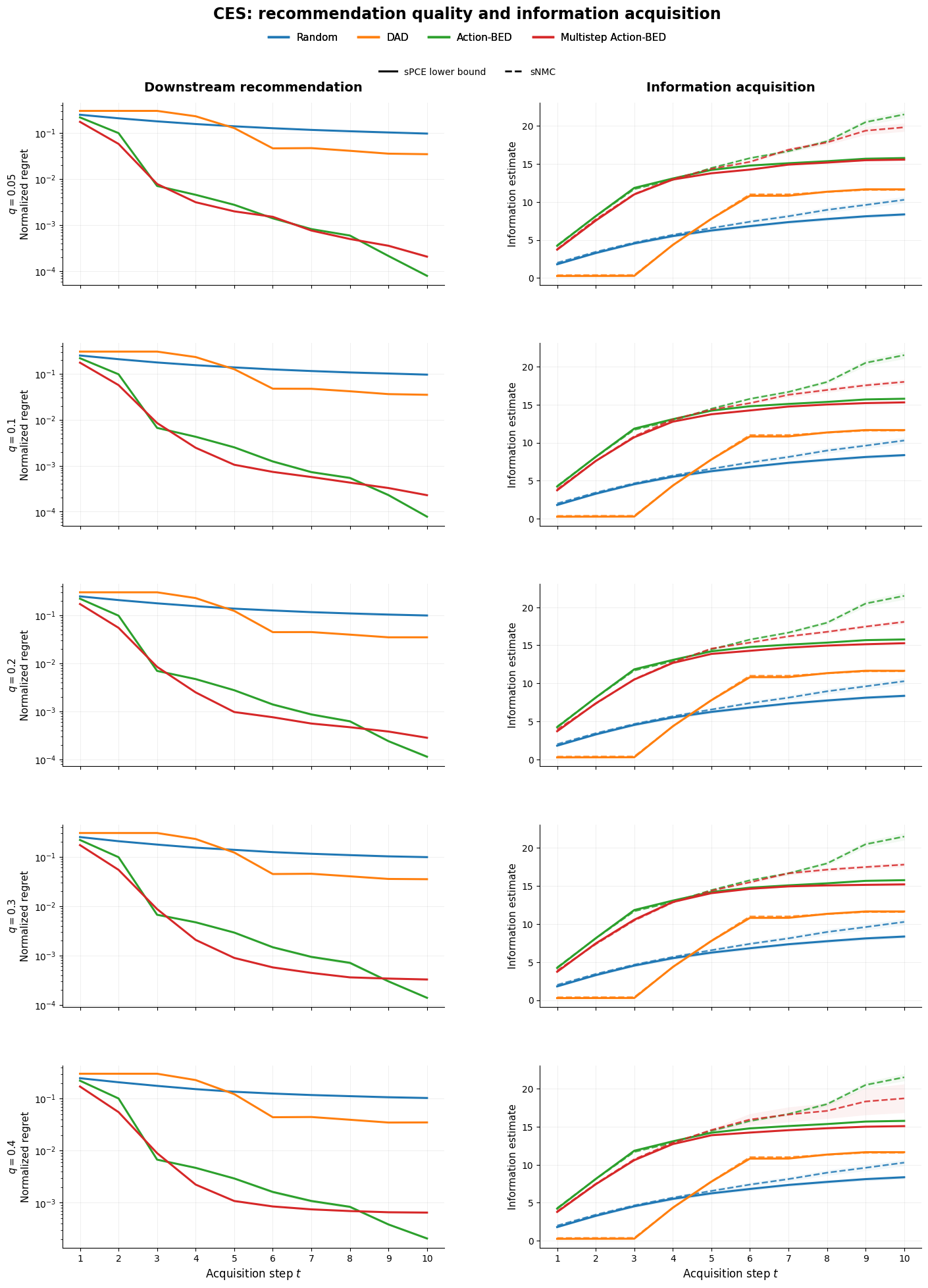}
    \caption{
        \textbf{Per-step recommendation performance and information acquisition
        on CES under stochastic participation horizons.}
        Each row corresponds to a different hazard rate \(q\).
        \emph{Left:} mean normalized recommendation regret at each acquisition
        step, evaluated over \(10{,}000\) independent rollouts; shaded regions
        denote standard errors.
        Increasing \(q\) places greater probability on early termination and
        therefore increases the importance of producing accurate recommendations
        early.
        \emph{Right:} per-step sPCE and sNMC estimates evaluated with $L=10^7$ contrastive samples across $256$ rollouts.
    }
    \label{fig:ces_per_step}
\end{figure*}

As complementary diagnostics, we also report the per-step losses, sPCE and sNMC estimates of EIG for each acquisition policy. Unlike recommendation regret, these latter quantities are not target metrics for the decision problem because they measure how informative the collected designs are about the full latent preference parameter \(\theta\). They therefore allow us to distinguish general parameter identification from decision-relevant information acquisition. Figure~\ref{fig:ces_per_step} reports both the downstream regret trajectories and the corresponding EIG diagnostics for every method and hazard rate considered.

\paragraph{Robustness across training seeds.}
We further assess the robustness of our findings on stochastic-horizon CES by repeating training over five independent seeds. As shown in Table~\ref{tab:ces-seed-robustness}, \method{} consistently outperforms Action-BED across all participant dropout rates $q$, confirming the improvements observed in the single-seed analysis. The gains are even more pronounced when averaged across seeds, suggesting that the original single-seed comparison may have benefited from a favorable initialization for Action-BED. Moreover, \method{} exhibits substantially lower variability across training seeds, highlighting the greater stability of multistep supervision.

\begin{table}[t]
\centering
\small
\caption{
\textbf{Robustness across independent training seeds
on stochastic-horizon CES ($T=10$).}
Expected normalized recommendation regret ($10^{-2}$)
under the stopping-time distribution induced by each
participant dropout rate $q$.
Mean $\pm$ standard error over five independently
trained policies.
}
\label{tab:ces-seed-robustness}
\setlength{\tabcolsep}{6pt}
\begin{tabular}{lccccc}
\toprule
\textbf{Method}
& $q=0.05$
& $q=0.1$
& $q=0.2$
& $q=0.3$
& $q=0.4$ \\
\midrule

\textsc{Action-BED}
& $2.61 \pm 0.40$
& $4.76 \pm 0.61$
& $8.72 \pm 0.93$
& $10.96 \pm 0.85$
& $14.26 \pm 0.91$ \\

\method{}
& $\mathbf{1.28 \pm 0.05}$
& $\mathbf{2.34 \pm 0.02}$
& $\mathbf{4.48 \pm 0.02}$
& $\mathbf{6.48 \pm 0.03}$
& $\mathbf{8.29 \pm 0.03}$ \\

\bottomrule
\end{tabular}
\end{table}
  
\subsection{Source Location Finding}
\label{app:lf}

We use the source location finding benchmark, in which an agent sequentially places a sensor in $\mathbb{R}^d$ to infer the positions of two unknown signal sources. Following the setting of \cite{foster2021dad}, the source locations are sampled independently as
\[
\theta_k \sim \mathcal{N}(0_d,I_d),
\qquad k=1,2.
\]
At step $t$, the agent selects a sensor location $\xi_t\in\mathbb{R}^d$. The noiseless signal intensity is
\begin{equation*}
\mu(\theta,\xi_t) = b +
    \sum_{k=1}^{2}
    \frac{A}{m+||\xi_t-\theta_k||_2^2},
\end{equation*}
and observations are generated according to
\begin{equation*}
\log y_t
=
\log \mu(\theta,\xi_t)
+
\sigma\varepsilon_t,
\qquad
\varepsilon_t\sim\mathcal{N}(0,1).
\label{eq:lf-model}
\end{equation*}
This observation model is explicitly reparameterizable through $\varepsilon_t$. The exact experimental parameters are given in Table~\ref{tab:lf-parameters}.

\begin{table}[H]
\centering
\caption{Parameters of the source location finding environment.}
\label{tab:lf-parameters}
\begin{tabular}{l c}
\toprule
\textbf{Parameter} & \textbf{Value} \\
\midrule
Number of sources, $K$ & $2$ \\
Design dimension & $d \in \{2, 5\}$ \\
Observation dimension & $1$ \\
Horizon & $T \in \{30, 50, 75, 100\}$ \\
Base signal, $b$ & $10^{-1}$ \\
Max. signal, $m$ & $10^{-4}$ \\
$A$ & $1$ \\
Observation noise, $\sigma$ & $0.5$ \\
\bottomrule
\end{tabular}
\end{table}

The objective of this task is therefore to sequentially collect experimental data, $h_t=\{(\xi_i,y_i)\}_{i=1}^{t}$ so as to enable the most accurate possible prediction of the source locations. Since \method{} is trained with the multistep loss, the action policy $\pi_a$ produces, at each step $t$ and given the current history $h_t$, an estimate of the source configuration, $\hat{\theta}_t=\pi_a(h_t)$. 

\subsubsection{Experimental Details}

\paragraph{Downstream losses.}
We evaluate source-location prediction using a permutation-invariant mean squared error (MSE), since the identities of the two sources are exchangeable. At each acquisition step \(t\in\{1,\ldots,T\}\), the prediction \(\hat{\theta}_t\) is evaluated as
\begin{equation}
\ell_{\mathrm{MSE}}(\theta,\hat{\theta}_t)
=
\min_{\sigma\in\mathcal{S}_2}
\frac{1}{2d}
\sum_{k=1}^{2}
\left\|
\hat{\theta}_{t,\sigma(k)}-\theta_k
\right\|_2^2,
\label{eq:lf-permutation-mse}
\end{equation}
where \(\mathcal{S}_2\) denotes the set of permutations of the two sources.

Our first evaluation criterion measures performance when the acquisition horizon is not known in advance. We define the \emph{Random-Horizon MSE} (RH-MSE) as
\begin{equation}
\ell_{\mathrm{RH}}
(\theta,\hat{\theta}_{1:T})
=
\sum_{t=1}^{T}
p_\gamma(t)
\ell_{\mathrm{MSE}}(\theta,\hat{\theta}_t),
\qquad
p_\gamma(t)
=
\frac{\gamma^{T-t}}
{\sum_{s=1}^{T}\gamma^{T-s}},
\label{eq:lf-rh-mse}
\end{equation}
with \(\gamma=0.95\). Equivalently, this is the expected downstream loss at a random stopping time \(\tau\sim p_\gamma\). The same weighting is used in the multistep objective optimized by \method{}, so that RH-MSE directly measures the quality of a policy when a downstream decision may be required at different points along the acquisition trajectory.

\paragraph{Random-horizon evaluation protocol.}
Each acquisition policy is first trained using its native objective. \method{} jointly optimizes its design and action policies using the weighted multistep loss
\begin{equation}
\ell_{\mathrm{MS}}^\lambda
=
\sum_{t=1}^{T}
\lambda_t
\ell_{\mathrm{MSE}}
\bigl(\theta,\pi_a(h_t)\bigr),
\qquad
\lambda_t=p_\gamma(t),
\label{eq:multistep-lf}
\end{equation}
whereas \textsc{Action-BED} jointly trains its design and downstream policies using only the terminal loss
\(\ell_{\mathrm{MSE}}(\theta,\hat{\theta}_T)\), following \citet{rossa2026actionbed}. \textsc{DAD} optimizes its native information-theoretic objective, the sPCE lower bound on expected information gain. \textsc{Static} jointly optimizes a fixed sequence of \(T\) designs for the terminal source-location objective, with all designs chosen before observing any measurements and therefore without adaptation to the acquisition history. \textsc{Random} uses an untrained acquisition policy that samples designs independently from the reference design distribution.

To compare the resulting acquisition policies independently of their native downstream parameterizations, we subsequently freeze each design policy and train a new multistep action network on top of it. The same architecture, multistep objective, and optimization budget are used for every method, with training stopped early if it exceeds five days of wall-clock time. Each method is therefore evaluated through an identical downstream predictor trained to solve the decision problem from every trajectory prefix. We report the resulting RH-MSE in~\eqref{eq:lf-rh-mse}. This protocol isolates differences in the information collected by the design policies from differences in downstream network capacity or training. See Table~\ref{tab:lf-training-hparams} for the exact training hyperparameters.

\begin{table}[t]
\centering
\caption{\textbf{Training hyperparameters for source location finding.}}
\label{tab:lf-training-hparams}
\begin{tabular}{lccc}
\toprule
\textbf{Hyperparameter}
& \textbf{DAD}
& \textbf{Action-BED}
& \textbf{\method{}} \\
\midrule
\textbf{Policy Training} \\
Batch size                            & $2{,}000$ & $2{,}000$ & $2{,}000$ \\
Training iterations                   & $3\times10^5$ & $3\times10^5$ & $3\times10^5$ \\
Seed                                  & $42$ & $42$ & $42$ \\
Contrastive samples, $L$             & $2{,}000$ & -- & -- \\
\midrule
\textbf{Policy Optimization} \\
Optimizer                          & Adam & Adam & Adam \\
Betas, $\beta$                     & $(0.9, 0.999)$ & $(0.9, 0.999)$ & $(0.9, 0.999)$ \\
Learning rate                      & $10^{-3}$ & $10^{-3}$ & $10^{-3}$ \\
Scheduler                          & ExpLR & ExpLR & ExpLR\\
Decay                              & $0.95$ & $0.95$ & $0.95$ \\
Decay period                       & $2{,}000$ & $2{,}000$ & $2{,}000$ \\
\midrule
\textbf{Action-Policy Retraining} \\
Retraining iterations                            & $3 \times 10^5$ & $3 \times 10^5$ & -- \\
Learning rate                            & $10^{-3}$ & $10^{-3}$ & -- \\
Betas, $\beta$                            & $(0.9, 0.999)$ & $(0.9, 0.999)$ & -- \\
\bottomrule
\end{tabular}
\end{table}

\paragraph{Long-horizon terminal evaluation.}
We next study how the methods scale as the acquisition problem becomes longer and higher-dimensional. We consider $d=2$ and $T \in \{30,50,75\}$, as well as $d=5$ and $T \in \{30,50,75, 100\}$. In this experiment, we only focus on the terminal MSE, i.e., the source-location prediction error after all \(T\) acquisitions.

The acquisition policies are again trained using their respective native objectives, under matched architectural and optimization conditions as described in Appendix~\ref{app:architecture}. \method{} is evaluated using the terminal prediction of its jointly trained multistep action network, while \textsc{Action-BED} uses its native terminal action network. Since \textsc{DAD}, \textsc{Static} and \textsc{Random} do not natively optimize a downstream prediction policy, their acquisition policies are frozen after training and an additional action network is fitted specifically for terminal source-location prediction. This provides each acquisition strategy with an appropriate downstream decoder while preserving the end-to-end solutions naturally learned by the two loss-driven methods.

For all values of \((T,d)\), policy-based methods use the same design-policy backbone and are trained under the same experimental conditions; only the acquisition horizon and source dimension are varied. In addition to terminal MSE, we report sPCE and sNMC estimates of the expected information gain as complementary measures of the informativeness of the learned acquisition trajectories. These quantities are not the primary optimization target of the comparison, but provide an information-theoretic characterization of the learned design policies and include the native objective optimized by \textsc{DAD}.

\paragraph{Early-identification of source location with learned confidence.}
We finally investigate whether the acquisition policies learn to identify the source locations reliably early in the rollout. For each method, we freeze both the learned design policy and its associated multistep action network, and train an additional confidence network on trajectories generated by the resulting policy for a prescribed prediction-error tolerance $\epsilon$. The confidence network therefore receives the current history $h_t$ and outputs a logit $c_t(h_t)$, whose sigmoid is trained to estimate
\[
\sigma(c_t(h_t))
\approx
\Pr\left(
\ell_t \leq \epsilon
\mid h_t
\right),
\]
where $\ell_t = \ell_t^{MSE}$ denotes the realized downstream prediction error at step $t$ with the same permutation-invariant MSE. The confidence head is fitted using binary cross-entropy against the labels
\[
z_t=\mathds{1}\{\ell_t\leq\epsilon\},
\]
while keeping both the acquisition and action policies fixed. The confidence-network architecture is reported in Table~\ref{tab:confidence-architecture}, and all methods use the same training hyperparameters reported in Table~\ref{tab:confidence-training}. We additionally verify on held-out trajectories that the resulting confidence estimates are approximately calibrated, by grouping predictions into probability bins and comparing the mean predicted probability in each bin with the corresponding empirical frequency of the event $\ell_t\leq\epsilon$.

For a fixed confidence level $1-\delta=0.95$, we consider
\[
\epsilon
\in
\{0.001,0.005,0.008,0.01,0.015,0.02,0.03,0.05,0.1\},
\]
and record the earliest acquisition step at which the model assigns probability at least $1-\delta$ to achieving the corresponding prediction accuracy. This provides a diagnostic of how rapidly each learned acquisition strategy accumulates enough information to localize the sources with high confidence. In particular, reaching a given accuracy level earlier indicates that the design policy has already acquired sufficient information to identify the sources from a shorter trajectory. The experiment therefore complements the per-step loss analysis by directly probing whether the multistep objective encourages \method{} to resolve the downstream task earlier along the acquisition process. 

To assess the calibration of the learned confidence heads under adaptive stopping, Table~\ref{tab:adaptive_stopping_reliability} reports the fraction of trajectories for which the confidence threshold $1-\delta$ is reached (\textit{Early Stop Rate}), and the empirical success rate conditional on triggering (\textit{Early Success Rate}). The latter is defined as $\Pr(\ell_{\tau}^{\mathrm{MSE}}\leq\epsilon \mid \text{threshold reached})$ and directly measures whether confidence-triggered predictions achieve the nominal success level $1-\delta=0.95$. This provides a deployment-level reliability diagnostic, since calibration at individual horizons does not necessarily imply calibration under adaptive stopping. The triggered success rates are consistently around 96--97\%, slightly above the nominal confidence threshold of 95\%. This is consistent with reliable confidence-based stopping: since acquisition proceeds in discrete steps, the estimated confidence may overshoot the threshold at the triggering step.

\begin{table}[t]
    \centering
    \caption{
        \textbf{Reliability of adaptive stopping for source location finding
        ($T=50$, $d=2$, $\delta=0.05$).}
        \textit{Early Stop} denotes the percentage of trajectories stopping before the maximal horizon $T$. \textit{Early Success} reports the percentage of successful predictions conditional on early stopping, where success means $\ell_{\tau}^{\mathrm{MSE}}\leq\epsilon$.
        \textit{Overall Success} is the percentage of successful predictions
        across all trajectories, even when early stopping is not triggered.
        Statistics are computed as the mean over $50000$ rollouts. 
    }
    \label{tab:adaptive_stopping_reliability}
    \resizebox{\textwidth}{!}{
    \begin{tabular}{cc|ccccc}
        \toprule
        $\mathbf{\epsilon}$ & \textbf{Method}
        & \textbf{Early Stop (\%)}
        & \textbf{Early Success (\%)}
        & \textbf{Overall Success (\%)} \\
        \midrule
        \multirow{3}{*}{$10^{-3}$}
        & \textsc{MA-BED}     & 37.02 & 96.76 & 72.88 \\
        & \textsc{Action-BED} & 0.00 & NA & 30.72 \\
        & \textsc{DAD}        & 0.07 & 100.00 & 35.08 \\
        \midrule
        \multirow{3}{*}{$5\times 10^{-3}$}
        & \textsc{MA-BED}     & 86.74 & 96.58 & 93.01 \\
        & \textsc{Action-BED} & 53.97 & 96.72 & 88.37  \\
        & \textsc{DAD}        & 44.89 & 96.75 & 76.04 \\
        \midrule
        \multirow{3}{*}{$10^{-2}$}
        & \textsc{MA-BED}     & 94.83 & 96.93 & 95.78 \\
        & \textsc{Action-BED} & 87.05 & 97.23 & 95.34  \\
        & \textsc{DAD}        & 69.21 & 96.92 & 85.12 \\
        \midrule
        \multirow{3}{*}{$5\times 10^{-2}$}
        & \textsc{MA-BED}     & 99.45 & 97.39 & 97.29 \\
        & \textsc{Action-BED} & 99.52 & 97.30 & 97.19 \\
        & \textsc{DAD}        & 91.21 & 97.73 & 93.91 \\
        \midrule
        \multirow{3}{*}{$10^{-1}$}
        & \textsc{MA-BED}     & 99.83 & 97.34 & 97.26 \\
        & \textsc{Action-BED} & 99.84 & 97.19 & 97.15 \\
        & \textsc{DAD}        & 93.93 & 98.07 & 95.58 \\
        \bottomrule
    \end{tabular}
    }
\end{table}

\begin{table}[t]
    \centering
    \caption{
        \textbf{Confidence-network architecture.}
        The same architecture is used for all acquisition policies.
    }
    \label{tab:confidence-architecture}
    \small
    \begin{tabular}{ll}
        \toprule
        \textbf{Component} & \textbf{Specification} \\
        \midrule
        History element
        & $(\xi_t,y_t)\in\mathbb{R}^{d_\xi+d_y}$ \\

        Input representation
        & Zero-padded prefix $h_t$ \\

        Input dimension
        & $T(d_\xi+d_y)$ \\

        Backbone
        & MLP \\

        Hidden dimensions
        & $(512, 256, 128)$ \\

        Activation
        & \texttt{GELU} \\

        Parameter sharing
        & Shared across all $t=1,\ldots,T$ \\

        Output dimension
        & $1$ logit per prefix \\

        Confidence estimate
        & $q_t(h_t)=\sigma(c_t(h_t))$ \\

        Training target
        & $\mathds{1}\{\ell_t\leq\epsilon\}$ \\
        \bottomrule
    \end{tabular}
\end{table}

\begin{table}[t]
\centering
\caption{
\textbf{Confidence-network training hyperparameters.}
The same training protocol is used for all acquisition methods.
}
\label{tab:confidence-training}
\small
\begin{tabular}{lc}
\toprule
\textbf{Hyperparameter} & \textbf{Value} \\
\midrule
Horizon, $T$              & $50$ \\
Training objective        & Binary cross-entropy with logits \\
Optimizer                 & Adam \\
Learning rate             & $10^{-3}$ \\
Batch size                & $2{,}000$ \\
Training iterations       & $50{,}000$ \\
\bottomrule
\end{tabular}
\end{table}

\subsubsection{Additional results}
\label{app:additional_results}
\begin{figure*}[t]
    \centering
    \includegraphics[width=0.75\textwidth]{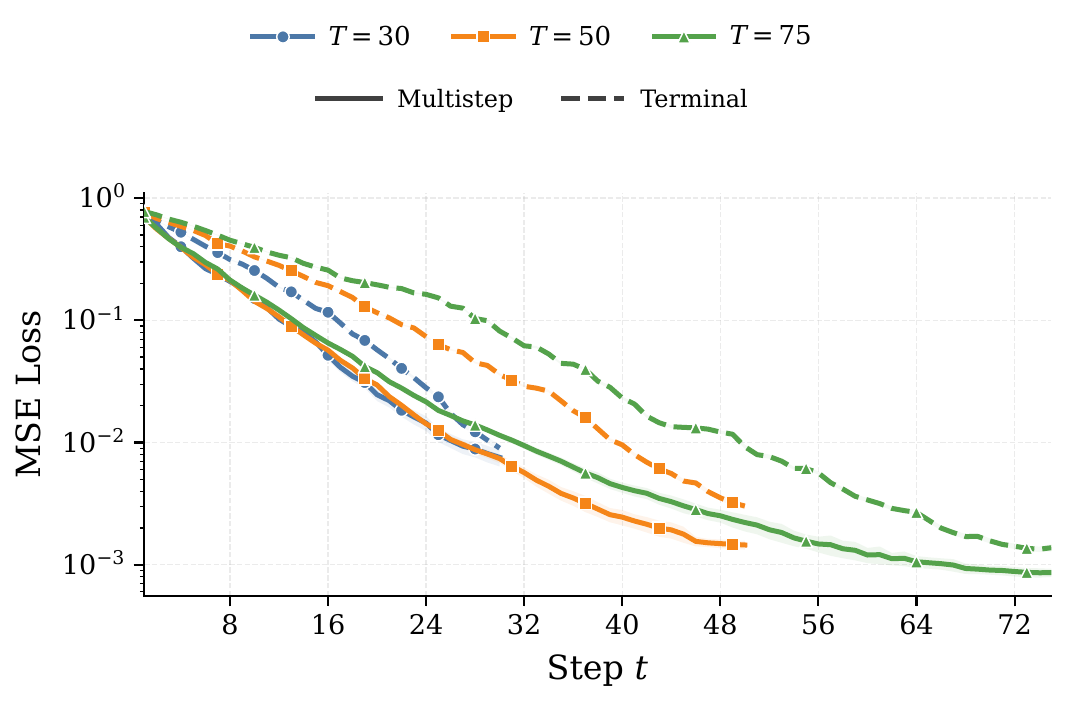}
    \caption{
        \textbf{Per-step loss, $\ell_t^{MSE}$, across training horizons for source location finding (\(d=2\)).}
        We compare \method{} and \textsc{Action-BED} for policies trained with different acquisition horizons \(T\). Each curve reports the average loss at every acquisition step over \(50{,}000\) independent rollouts, using the multistep action network associated with each learned acquisition policy.
        }
    \label{fig:lf_per_step_d2}
\end{figure*}

\begin{figure*}[t]
    \centering
    \includegraphics[width=0.45\textwidth]{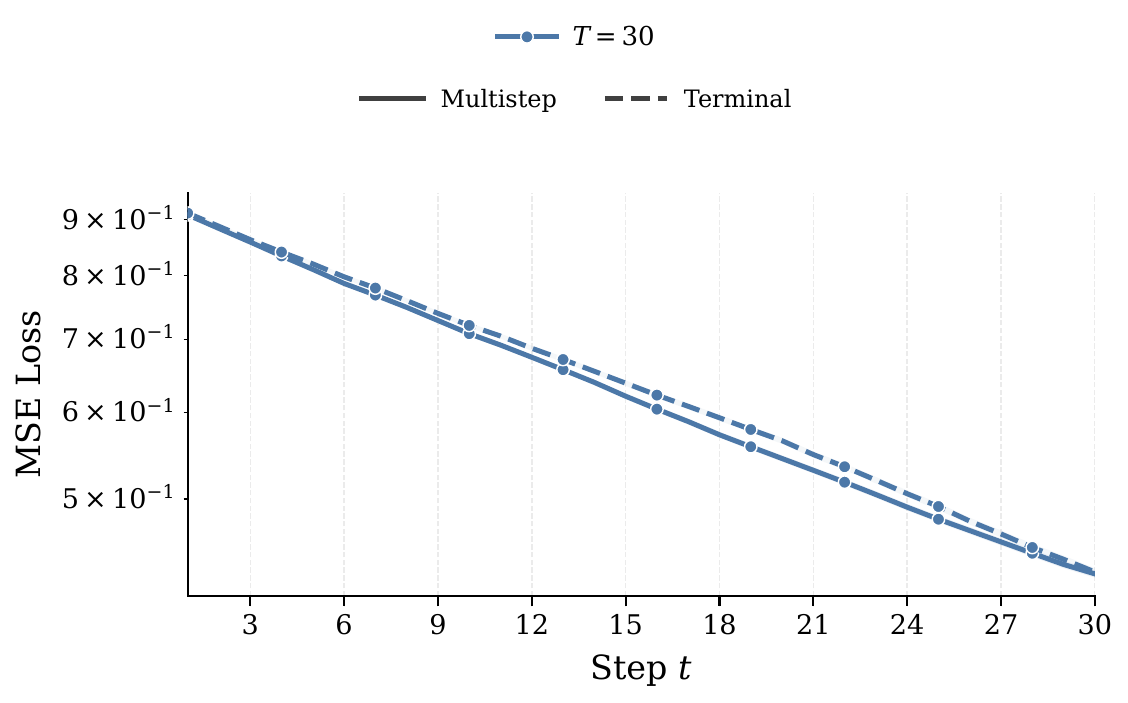}
    \hfill
    \includegraphics[width=0.45\textwidth]{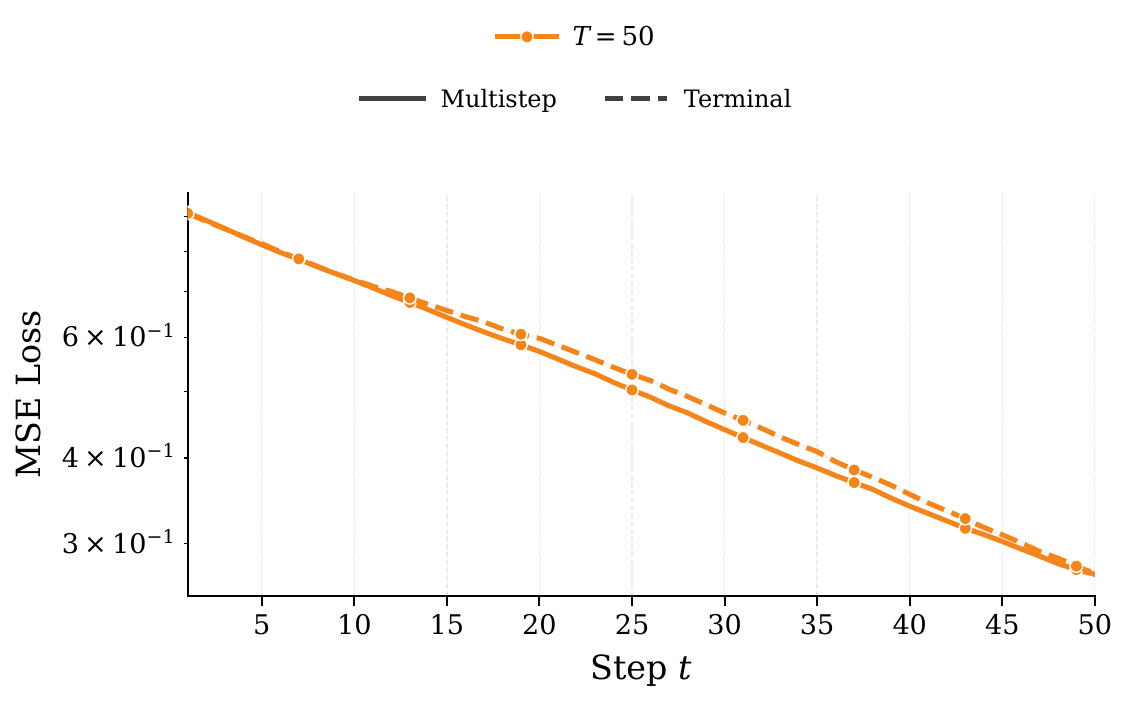}
    \\[-0.2em]
    \includegraphics[width=0.45\textwidth]{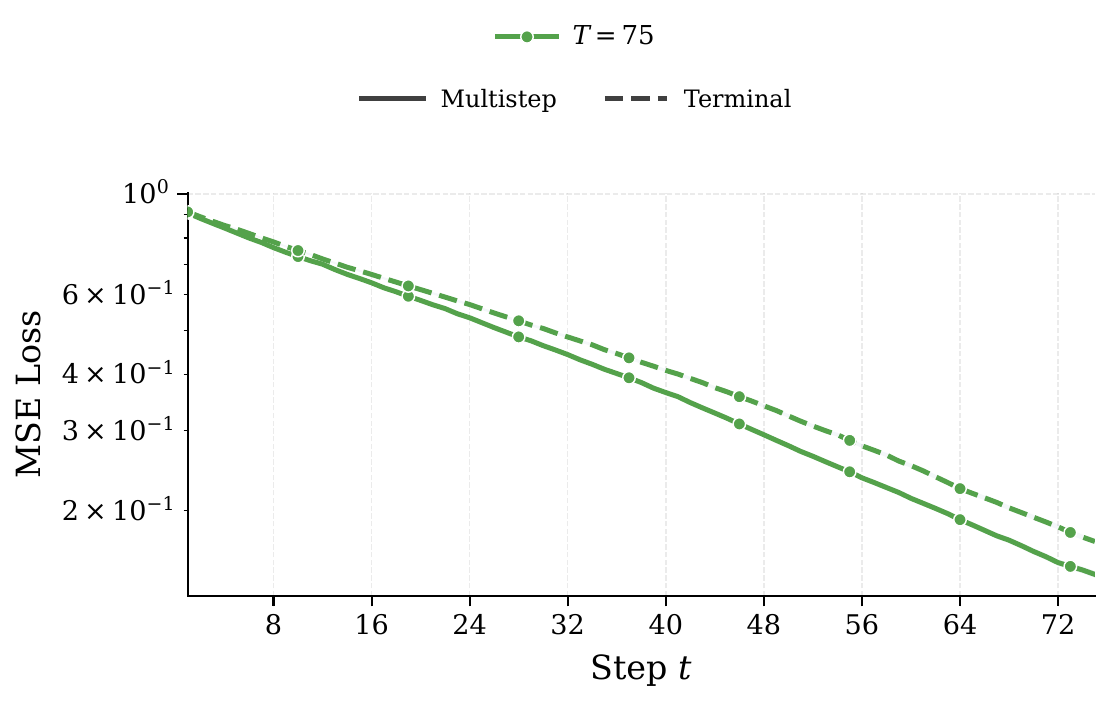}
    \hfill
    \includegraphics[width=0.45\textwidth]{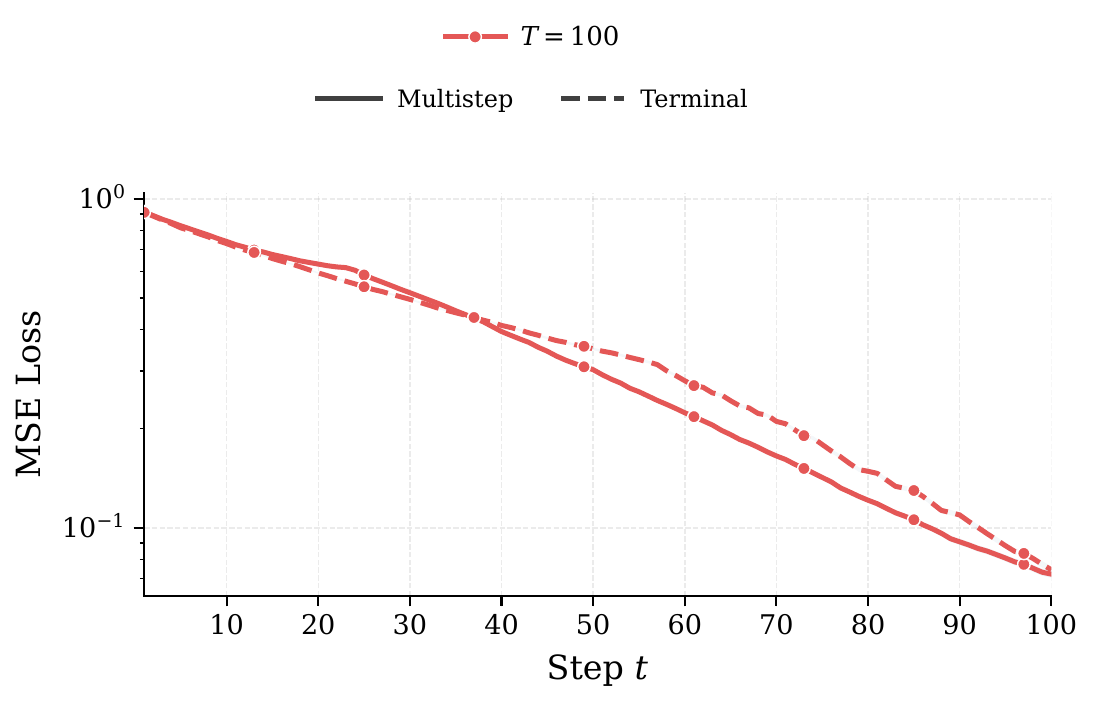}
    \caption{
        \textbf{Per-step loss, $\ell_t^{MSE}$, across training horizons for source location finding (\(d=5\)).}
        Same evaluation protocol as in the $d=2$ setting.
    }
    \label{fig:lf_per_step_d5}
    \vspace{-0.8em}
\end{figure*}

Tables~\ref{tab:location-finding-d2} and~\ref{tab:location-finding-d5} report the complete results for all methods and experimental settings, including terminal MSE, RH-MSE, sPCE, and sNMC. We additionally report the per-step downstream losses of \textsc{Action-BED} and \method{} across all acquisition horizons, in Figures~\ref{fig:lf_per_step_d2} and~\ref{fig:lf_per_step_d5} for \(d=2\) and \(d=5\), respectively. For this comparison, each method is evaluated using its own multistep action network, allowing us to examine how downstream prediction quality evolves throughout the acquisition trajectory under the corresponding learned design policy.

\begin{table}[t]
    \centering
    \small
    \caption{
        \textbf{Varying-horizon source location finding ($d=2$).}
        Prediction performance and information-theoretic evaluation are
        reported for increasing acquisition horizons $T$.
        MSE denotes the terminal MSE, $\ell_T^{MSE}$.
        Uncertainties are reported as one standard error over $50{,}000$ rollouts. sPCE and sNMC are computed with $2{,}000$ outer samples and $1e7$ contrastive samples.
        $\tau$-Action-BED denotes the random-endpoint ablation of Action-BED.
    }
    \label{tab:location-finding-d2}
    \begin{tabular}{c l c c c c c}
        \toprule
        $T$
        & Method
        & MSE ($10^{-3}$) $\downarrow$
        & RH-MSE ($10^{-2}$) $\downarrow$
        & sPCE $\uparrow$
        & sNMC $\uparrow$
        %& Train time (h) $\downarrow$
        \\
        \midrule

        \multirow{5}{*}{$30$}
        & \textsc{Random}      & $183.94 \pm 1.61$ & $28.54 \pm 0.18$ & $8.24 \pm 0.04$ & $8.50 \pm 0.06$ \\
        & \textsc{Static}      & $88.08 \pm 1.58$ & $19.21 \pm 0.17$ & $8.85 \pm 0.04$ & $8.85 \pm 0.04$ \\
        & \textsc{DAD} & $65.89 \pm 1.38$ & $16.59 \pm 0.16$ & $\mathbf{14.66 \pm 0.04}$ & $\mathbf{16.30 \pm 0.09}$ \\
        & \textsc{Action-BED}  & $8.32 \pm 0.24$ & $12.69 \pm 0.06$ & $11.60 \pm 0.05$ & $11.72 \pm 0.06$ \\
        & \textsc{$\tau$-Action-BED}  & $12.72 \pm 0.33$ & $9.01 \pm 0.06$ & $11.17 \pm 0.05$ & $11.23 \pm 0.05$ \\
        & \method{}   & $\mathbf{7.13 \pm 0.22}$ & $\mathbf{8.34 \pm 0.06}$ & $12.78 \pm 0.05$ & $13.13 \pm 0.06$ \\
        \midrule

        \multirow{5}{*}{$50$}
        & \textsc{Random}      & $213.18 \pm 1.71$ & $21.70 \pm 0.16$ & $9.59 \pm 0.03$ & $10.35 \pm 0.06$ \\
        & \textsc{Static}      & $49.27 \pm 1.19$ & $11.16 \pm 0.14$ & $10.28 \pm 0.04$ & $10.29 \pm 0.04$ \\
        & \textsc{DAD} & $22.14 \pm 0.83$ & $7.31 \pm 0.10$ & $\mathbf{15.41 \pm 0.03}$ & $\mathbf{18.67 \pm 0.11}$ \\
        & \textsc{Action-BED}  & $2.95 \pm 0.07$ & $6.30 \pm 0.02$ & $13.24 \pm 0.04$ & $13.68 \pm 0.06$ \\
        & \textsc{$\tau$-Action-BED}  & $4.50 \pm 0.13$ & $3.31 \pm 0.02$ & $13.08 \pm 0.04$ & $13.35 \pm 0.05$ \\
        & \method{}   & $\mathbf{1.37 \pm 0.03}$ & $\mathbf{2.70 \pm 0.02} $ & $15.09 \pm 0.03$ & $17.99 \pm 0.12$ \\
        \midrule

        \multirow{5}{*}{$75$}
        & \textsc{Random}      & $298.21 \pm 1.94$ & $20.40 \pm 0.16$ & $10.39 \pm 0.03$ & $11.98 \pm 0.07$ \\
        & \textsc{Static}      & $27.40 \pm 0.87$ & $4.95 \pm 0.09$ & $11.36 \pm 0.04$ & $11.38 \pm 0.04$ \\
        & \textsc{DAD} & $22.09 \pm 0.87$ & $3.71 \pm 0.09$ & $\mathbf{15.51 \pm 0.02}$ & $18.90 \pm 0.10$ \\
        & \textsc{Action-BED}  & $1.72\pm 0.10$ & $2.66 \pm 0.02$ & $14.48 \pm 0.03$ & $15.78 \pm 0.09$ \\
        & \method{}   & $\mathbf{0.82 \pm 0.02}$ & $\mathbf{0.89 \pm 0.01}$ & $15.43 \pm  0.03$ & $\mathbf{19.16 \pm 0.12}$ \\
        \bottomrule
    \end{tabular}
\end{table}

\begin{table}[t]
    \centering
    \small
    \caption{
        \textbf{Varying-horizon source location finding ($d=5$).} Evaluations use the same settings as Table~\ref{tab:location-finding-d2}.
    }
    \label{tab:location-finding-d5}
    \begin{tabular}{c l c c c c}
        \toprule
        $T$
        & Method
        & MSE ($10^{-1}$) $\downarrow$
        & RH-MSE ($10^{-1}$) $\downarrow$
        & sPCE $\uparrow$
        & sNMC $\uparrow$
        %& Train time (h) $\downarrow$
        \\
        \midrule

        \multirow{5}{*}{$30$}
        & \textsc{Random}      & $6.52 \pm 0.02$ & $7.24 \pm 0.02$ & $4.54 \pm 0.05$ & $4.56 \pm 0.05$ \\
        & \textsc{Static}      & $5.65 \pm 0.02$ & $6.64 \pm 0.02$ & $5.44 \pm 0.05$ & $5.44 \pm 0.05$ \\
        & \textsc{DAD} & $6.07 \pm 0.02$ & $6.87 \pm 0.02$ & $\mathbf{11.23 \pm 0.09}$ & $\mathbf{11.76 \pm 0.10}$ \\
        & \textsc{Action-BED}  & $\mathbf{4.23 \pm 0.02}$ & $5.82 \pm 0.01$ & $6.47 \pm 0.07$ & $6.50 \pm 0.08$  \\
        & \textsc{$\tau$-Action-BED}  & $4.41 \pm 0.02$ & $\mathbf{5.78 \pm 0.02}$ & $6.41 \pm 0.08$ & $6.43 \pm 0.08$  \\
        & \method{}   & $4.30 \pm 0.02$ & $\mathbf{5.75 \pm 0.02}$ & $6.62 \pm 0.08$ & $6.67 \pm 0.08$ \\
        \midrule

        \multirow{5}{*}{$50$}
        & \textsc{Random}      & $6.53 \pm 0.02$ & $6.69 \pm 0.02$ & $6.37 \pm 0.05$ & $6.41 \pm 0.06$  \\
        & \textsc{Static}      & $4.60 \pm 0.02$ & $5.46 \pm 0.02$ & $7.31 \pm 0.06$ & $7.31 \pm 0.06$ \\
        & \textsc{DAD} & $5.31 \pm 0.02$ & $5.91 \pm 0.02$ & $\mathbf{14.81 \pm 0.05}$ & $\mathbf{18.29 \pm 0.12}$ \\
        & \textsc{Action-BED}  & $\mathbf{2.66 \pm 0.01}$ & $4.21 \pm 0.02$ & $10.34 \pm 0.09$ & $11.06 \pm 0.12$ \\
        & \textsc{$\tau$-Action-BED}  & $2.72 \pm 0.02$ & $4.07 \pm 0.01$ & $10.59 \pm 0.09$ & $11.52 \pm 0.13$  \\
        & \method{}   & $2.68 \pm 0.01$ & $\mathbf{4.05 \pm 0.01}$ & $10.51 \pm 0.10$ & $11.51 \pm 0.14$ \\
        \midrule

        \multirow{5}{*}{$75$}
        & \textsc{Random}      & $6.31 \pm 0.01$ & $6.59 \pm 0.02$ & $8.05 \pm 0.05$ & $8.28 \pm 0.06$ \\
        & \textsc{Static}      & $3.71 \pm 0.02$ & $4.41 \pm 0.02$ & $9.17 \pm 0.06$ & $9.19 \pm 0.06$ \\
        & \textsc{DAD} & $4.58 \pm 0.02$ & $4.97 \pm 0.02$ & $\mathbf{15.71 \pm 0.03}$ & $\mathbf{21.80 \pm 0.13}$ \\
        & \textsc{Action-BED}  & $1.70 \pm 0.01$ & $2.84 \pm 0.01$ & $13.12 \pm 0.08$ & $15.26 \pm 0.14$ \\
        & \textsc{$\tau$-Action-BED}  & $1.58 \pm 0.01$ & $2.60 \pm 0.01$ & $13.90 \pm 0.07$ & $19.27 \pm 0.22$  \\
        & \method{}   & $\mathbf{1.41 \pm 0.01}$ & $\mathbf{2.47 \pm 0.01}$ & $14.23 \pm 0.07$ & $21.17 \pm 0.23$ \\
        \midrule

        \multirow{5}{*}{$100$}
        & \textsc{Random}      & $6.28 \pm 0.01$ & $6.29 \pm 0.02$ & $9.29 \pm 0.05$ & $9.86 \pm 0.07$ \\
        & \textsc{Static}      & $3.13 \pm 0.02$ & $3.63 \pm 0.02$ & $10.43 \pm 0.06$ & $10.47 \pm 0.06$ \\
        & \textsc{DAD}         & $3.95 \pm 0.02$ & $4.22 \pm 0.02$ & $\mathbf{15.87 \pm 0.02}$ & $23.37 \pm 0.14$ \\
        & \textsc{Action-BED}  & $0.75 \pm 0.01$ & $1.60 \pm 0.01$ & $15.73 \pm 0.03$ & $34.04 \pm 0.37$ \\
        & \method{}   & $\mathbf{0.72 \pm 0.01}$ & $\mathbf{1.38 \pm 0.01}$ & $15.57 \pm 0.04$ & $\mathbf{39.99 \pm 0.50}$ \\

        \bottomrule
    \end{tabular}
\end{table}

%\paragraph{Per-horizon performance comparison across objectives.}
%The previous experiments compared methods primarily through terminal prediction performance. Although \method{} does not optimize the terminal loss in isolation, its multistep objective provides supervision across the full acquisition trajectory and can therefore improve the terminal solution reached by optimization. We now examine the intermediate behavior induced by these objectives by evaluating each learned design policy at every horizon \(t\leq T\).

%For each method, we report the downstream prediction loss after every acquisition step. Because several baselines do not natively produce anytime predictions, we freeze their learned design policies and train an auxiliary multistep action network with the same architecture as the action network used by \method{}. This yields a common per-horizon predictor for every acquisition strategy and isolates differences due to the design policy rather than to downstream model capacity.  To summarize performance under uncertain deployment length, we also report the \emph{Random-Horizon MSE},
%\[
%    \mathbb{E}_{\tau}\!\left[\ell_\tau\right]
%    =
%    \sum_{t=1}^{T} p(\tau=t)\,\ell_t,
%\]
%with \(p(\tau=t)\propto 0.95^{T-t}\). Under this stopping-time distribution, the metric is exactly the expected per-horizon loss associated with the weighting used in the multistep objective, and therefore measures how well a single acquisition policy performs when deployment may terminate at different points along the rollout.

%\begin{figure*}[t]
%    \centering
%    \includegraphics[width=0.75\textwidth]{plots/per_horizon_loss_lf_d5.png}
    %\caption{
    %\textbf{Per-step loss, $\ell_t^{MSE}$, across training horizons for source location finding (\(d=5\)).}
    %Same evaluation protocol as in the $d=2$ setting.
    %}
    %\label{fig:lf_per_step_d5}
%\end{figure*}

\paragraph{Sensitivity to temporal weighting.}
We investigate how the choice of temporal weights affects the performance of \method{} in the setting with $(d, T) = (2, 30)$, when the loss of interest is terminal. We consider normalized weights $\lambda_t\propto\gamma^{T-t}$ for $\gamma\in\{0.4,0.5,\ldots,0.9,0.95,0.99,1\}$. Smaller values of $\gamma$ concentrate supervision on later horizons, whereas $\gamma=1$ corresponds to uniform weighting. Table~\ref{tab:lf-weights-ablation} reports terminal MSE, sPCE, and sNMC for the different schedules.

All evaluated schedules achieve lower mean terminal MSE and higher information-gain bounds than terminally trained \textsc{Action-BED}, although the magnitude of the gains depends on $\gamma$. In particular, $\gamma=0.6$ achieves the lowest terminal MSE among the tested schedules ($6.64\times10^{-3}$), compared with $8.32\times10^{-3}$ for \textsc{Action-BED} and $8.00\times10^{-3}$ for uniform weighting. The highest sPCE and sNMC values are instead obtained at $\gamma=0.9$, illustrating that the weighting schedule can favor different aspects of policy performance. These results suggest that balancing intermediate and late-horizon supervision is important for terminal optimization and that temporal weighting provides a useful hyperparameter for this trade-off.

\begin{table}[t]
\centering
\caption{
\textbf{Ablation of loss weighting schemes for location finding ($d=2$, $T=30$).}
Comparison of \textsc{Action-BED} (terminal-only objective)
and \method{} with normalized exponential weights
$\lambda_t \propto \gamma^{T-t}$.
Only mean terminal performance is reported, with uncertainties evaluated over $50,000$ independent rollouts.
}
\label{tab:lf-weights-ablation}
\small
\setlength{\tabcolsep}{6pt}
\begin{tabular}{l c ccc}
\toprule
\textbf{Method}
& $\boldsymbol{\gamma}$
& \textbf{Terminal MSE $(10^{-3})$} $\downarrow$
& \textbf{sPCE} $\uparrow$
& \textbf{sNMC} $\uparrow$ \\
\midrule

\textsc{Action-BED}
& -- & $8.32 \pm 0.24$ & $11.60 \pm 0.05$ & $11.72 \pm 0.06$ \\

\midrule

\multirow{9}{*}{\method{}}
& $0.40$ & $7.59 \pm 0.16$ & $12.03 \pm 0.05$ & $12.18 \pm 0.06$ \\
& $0.50$ & $7.92 \pm 0.22$ & $12.00 \pm 0.05$ & $12.13 \pm 0.05$ \\
& $0.60$ & $\mathbf{6.64 \pm 0.27}$ & $12.58 \pm 0.05$ & $12.90 \pm 0.06$ \\
& $0.70$ & $6.83 \pm 0.18$ & $12.29 \pm 0.04$ & $12.47 \pm 0.06$ \\
& $0.80$ & $6.99 \pm 0.23$ & $12.76 \pm 0.05$ & $13.10 \pm 0.07$ \\
& $0.90$ & $7.02 \pm 0.27$ & $\mathbf{13.20 \pm 0.05}$ & $\mathbf{13.67 \pm 0.07}$ \\
& $0.95$ & $7.13 \pm 0.22$ & $12.78 \pm 0.05$ & $13.13 \pm 0.06$ \\
& $0.99$ & $7.59 \pm 0.26$ & $12.83 \pm 0.05$ & $13.19 \pm 0.07$ \\
& $1.00$ (uniform) & $8.00 \pm 0.26$ & $12.75 \pm 0.05$ & $13.07 \pm 0.06$ \\

\bottomrule
\end{tabular}
\end{table}

\paragraph{Disentangling objective matching and dense supervision.}
To distinguish the benefits of dense intermediate supervision from those of optimizing the appropriate deployment objective, we introduce a random-endpoint variant of \textsc{Action-BED}. Rather than training exclusively on the terminal loss, this baseline samples a single horizon $\tau$ per rollout from the deployment distribution $p(\tau=t)\propto0.95^{T-t}$ and optimizes the corresponding downstream loss. We match the policy architectures, horizon distribution, and training budget to \method{}. Both approaches therefore optimize the same expected random-horizon objective, but \textsc{Action-BED} (random $\tau$) supervises only one sampled prefix per rollout, whereas \method{} evaluates the weighted losses at all prefixes. Due to the computational cost of training additional policies at longer horizons, we conduct this ablation on a subset of five configurations spanning both problem dimensions and multiple acquisition horizons.

Tables~\ref{tab:location-finding-d2} and \ref{tab:location-finding-d5} show that random-endpoint training generally improves RH-MSE over terminally trained \textsc{Action-BED}, confirming the importance of objective matching. However, \method{} achieves the lowest mean RH-MSE across the evaluated settings, with the clearest additional improvements in the two-dimensional experiments. For instance, at $d=2$ and $T=50$, RH-MSE decreases from $3.31\times10^{-2}$ with random-endpoint training to $2.70\times10^{-2}$ with \method{}. Moreover, random-endpoint training can degrade terminal performance, whereas \method{} often improves both metrics simultaneously: at $d=2$, $T=30$, terminal MSE is $12.72\times10^{-3}$ for random-endpoint training and $7.13\times10^{-3}$ for \method{}. In higher dimensions, some differences are small relative to their standard errors.

These results indicate that objective matching alone does not fully account for the improvements of \method{}. Conditional on a shared rollout, its full-prefix gradient estimator is the Rao--Blackwellization of the random-endpoint estimator, and therefore has no greater variance under matched sampling and parameterization assumptions. This provides a complementary explanation for the benefits of dense supervision, although lower estimator variance does not by itself guarantee better optimization outcomes.

\paragraph{Reinforcement learning as an alternative optimization scheme.}
Although our experiments rely on end-to-end pathwise gradients, the \method{} objective is not restricted to this optimization approach. In particular, its sequential decision structure and intermediate losses naturally lend themselves to reinforcement learning (RL), which could extend its applicability to non-differentiable simulators and discrete design spaces.

To investigate this alternative, we adapt the RL-based optimization scheme of \citet{blau2022rlbed}, replacing their information-theoretic rewards with the negative weighted intermediate downstream losses of \method{} and introducing a jointly learned action policy. We retain their underlying RL algorithm (REDQ), with the aim of assessing whether an existing RL-based BED optimization scheme can be directly
adapted to our decision-theoretic formulation.

Table~\ref{tab:rl_ablation} reports the results for source location finding with $(d,T)=(2,30)$. The RL-based variant performs substantially worse than its end-to-end counterpart, despite targeting the same multistep objective. While further algorithmic adaptations and hyperparameter tuning could potentially improve its performance, these results suggest that directly transferring existing RL-based optimization schemes may not be sufficient for effectively solving loss-driven BED problems. Developing RL algorithms that exploit the particular structure of \method{}, notably the coupling between acquisition and downstream decision policies, remains an interesting direction for future work.

\begin{table}[t]
    \centering
    \caption{\textbf{Ablation of the optimization scheme for
    source location finding ($d=2$, $T=30$).}
    We compare the standard pathwise-gradient implementation
    of \method{} with an RL-based variant adapting the
    optimization scheme of \citet{blau2022rlbed},
    alongside the baselines from our main experiments.
    Both variants of \method{} target the same multistep
    objective.}
    \label{tab:rl_ablation}
    \begin{tabular}{lcc}
        \toprule
        Method
        & MSE ($10^{-3}$) $\downarrow$
        & RH-MSE ($10^{-2}$) $\downarrow$ \\
        \midrule
        \textsc{Random}
        & $183.94 \pm 1.61$
        & $28.54 \pm 0.18$ \\
        \textsc{Static}
        & $88.08 \pm 1.58$
        & $19.21 \pm 0.17$ \\
        \textsc{DAD}
        & $65.89 \pm 1.38$
        & $16.59 \pm 0.16$ \\
        \textsc{Action-BED}
        & $8.32 \pm 0.24$
        & $12.69 \pm 0.06$ \\
        $\tau$-\textsc{Action-BED}
        & $12.72 \pm 0.33$
        & $9.01 \pm 0.06$ \\
        \midrule
        RL-BOED (Variant)
        & $179.00 \pm 10.00$
        & $11.20 \pm 1.10$ \\
        \method{} (Pathwise)
        & $\mathbf{7.13 \pm 0.22}$
        & $\mathbf{8.34 \pm 0.06}$ \\
        \bottomrule
    \end{tabular}
\end{table}

\paragraph{Gradient diagnostics during training.}
We further investigate the optimization mechanisms discussed in Section~\ref{sec:optimization} and Appendix~\ref{app:gradient-alignment} by monitoring gradient alignment and signal-to-noise ratio throughout training on location finding with $d=2, T=30$. Specifically, we measure the normalized terminal-descent factor
\[
M
=
1+\beta
\frac{\langle g_T,g_A\rangle}{\|g_T\|^2},
\]
and the relative signal-to-noise ratio $\mathrm{SNR}_{\beta}/\mathrm{SNR}_T$ along the terminal-gradient direction. According to the conditions derived in Appendix~\ref{app:gradient-alignment}, $M>0$ indicates that the multistep gradient remains a strict first-order descent direction for the terminal objective, while a relative SNR greater than one indicates an improvement in terminal-direction gradient SNR.

Table~\ref{tab:gradient_diagnostics} reports these quantities at different stages of training, alongside the terminal MSE achieved by \textsc{Action-BED} and \method{}. During the first $75\%$ of training, both conditions are satisfied: $M$ remains positive and the relative SNR exceeds one. Over this period, \method{} converges faster and achieves lower terminal MSE than \textsc{Action-BED}. At the final checkpoint, after \method{} has nearly converged, $M$ becomes negative ($-0.24$) and the relative SNR falls below one ($0.58$), while terminal MSE slightly increases from $7.01\times10^{-3}$ to $7.13\times10^{-3}$.

These observations are consistent with the theoretical characterization of auxiliary supervision: intermediate losses can improve terminal optimization when they provide sufficiently aligned, low-noise gradient signals, but may become less beneficial as training progresses. Beyond interpreting the observed behavior, these diagnostics suggest practical heuristics for selecting temporal weights or adjusting the strength of auxiliary supervision during training, without implying a universal improvement guarantee.

\begin{table}[t]
    \centering
    \small
    \caption{\textbf{Gradient diagnostics -- Location Finding ($T=30$).}
    Terminal MSE and gradient diagnostics at successive
    training checkpoints. A terminal descent factor $M>0$
    indicates a descent direction, while a relative gradient
    SNR $>1$ indicates improved terminal-direction SNR.}
    \label{tab:gradient_diagnostics}
    \setlength{\tabcolsep}{6pt}
    \begin{tabular}{lcccc}
        \toprule
        \textbf{Training}
        & \multicolumn{2}{c}{\textbf{Terminal MSE} ($10^{-3}$)}
        & \textbf{Descent}
        & \textbf{Relative} \\
        & \textbf{Action-BED}
        & \textbf{MA-BED}
        & \textbf{factor} $M$
        & \textbf{SNR} $\uparrow$ \\
        \midrule
        10\%  & 17.23 & 12.26 &  8.18 & 3.44 \\
        25\%  & 12.71 &  8.81 &  1.82 & 6.55 \\
        50\%  &  9.59 &  7.44 &  2.46 & 2.17 \\
        75\%  &  9.44 &  7.01 &  1.05 & 5.30 \\
        100\% &  8.32 &  7.13 & -0.24 & 0.58 \\
        \bottomrule
    \end{tabular}
    \vspace{1mm}

    \footnotesize{
    $M=1+\beta\langle g_T,g_A\rangle/\|g_T\|^2$;
    relative SNR $=\mathrm{SNR}_{\beta}/\mathrm{SNR}_T$,
    measured along the terminal-gradient direction.
    }
\end{table}

\paragraph{Training robustness across seeds.}
To assess whether the performance gains depend on favorable optimization runs, we repeat the complete training procedure over five independent random seeds for both ACTION-BED and MA-BED across five configurations, spanning both problem dimensions and multiple acquisition horizons. Due to the substantial computational cost of repeated training at longer horizons, we restrict this analysis to \(T\in\{30,50\}\) for \(d=2\) and \(T\in\{30,50,75\}\) for \(d=5\). Each seed corresponds to an independent policy initialization and training run, followed by evaluation under the same protocol. We omit \textsc{DAD} from this additional comparison because it achieved substantially worse performance in our experiments while incurring significantly higher training costs, with unfavorable scaling as the problem dimension increases.

Table~\ref{tab:lf-seed-robustness} reports terminal MSE, RH-MSE, sPCE, and sNMC across the five trained policies. Overall, the results reproduce the main trends identified in the original single-seed analysis, with consistent improvements in mean RH-MSE across all evaluated settings, particularly for $d=2$ and longer horizons. Terminal improvements are also observed in most settings, with the five-seed evaluation additionally revealing a clearer advantage for \method{} at $d=5$, $T=50$, where it achieves lower terminal MSE than \textsc{Action-BED}, unlike in the original single-seed comparison. Furthermore, \textsc{Action-BED} generally exhibits greater variability across independent training runs, particularly at longer horizons, suggesting that multistep supervision may also stabilize optimization and reduce the occurrence of poor optimization outcomes. Together, these results confirm the robustness of the main performance trends and provide further evidence that dense supervision can improve both terminal performance and training stability, especially as the acquisition horizon increases.
%To verify that the gains observed as the problem difficulty increases are not driven by favorable optimization runs, we repeat the complete training procedure with five independent random seeds for both \textsc{Action-BED} and \method{}. We restrict this experiment to the two-dimensional setting, \(d=2\), both to illustrate the phenomenon clearly and because training becomes computationally expensive at larger dimensions. We also omit \textsc{DAD} from this comparison: in our experiments, it consistently achieved substantially worse performance while incurring significantly higher training costs, with particularly unfavorable scaling as the problem dimension increases. Each seed corresponds to an independent policy initialization and training run, followed by evaluation under the same protocol. Table~\ref{tab:lf-seed-robustness} reports the terminal MSE and Random-Horizon MSE, averaged across the five trained policies. The advantage of \method{} is preserved across independent runs for both metrics, showing that its improved terminal and Random-Horizon performance is robust to training variability rather than being attributable to a particular initialization.

\begin{table}[h]
\centering
\caption{
\textbf{Robustness across independent training seeds
in source location finding ($d\in\{2,5\}$).}
Mean $\pm$ standard error over five independently
trained policies. For $d=2$, terminal MSE and RH-MSE
are reported in units of $10^{-3}$ and $10^{-2}$,
respectively; for $d=5$, both are in units of $10^{-1}$.
sPCE and sNMC are estimated with $2000$ outer samples and $1e7$ inner samples when $T=30$, and $1e8$ otherwise to limit the variability due to approximation in EIG. }
\label{tab:lf-seed-robustness}
\small
\setlength{\tabcolsep}{5pt}
\begin{tabular}{cc l cccc}
\toprule
$\mathbf{d}$
& $\mathbf{T}$
& \textbf{Method}
& \textbf{MSE} $\downarrow$
& \textbf{RH-MSE} $\downarrow$
& \textbf{sPCE} $\uparrow$
& \textbf{sNMC} $\uparrow$ \\
\midrule

\multirow{4}{*}{$2$}

& \multirow{2}{*}{$30$}
& \textsc{Action-BED}
& $8.19 \pm 0.34$
& $12.72 \pm 0.19$
& $11.65 \pm 0.14$
& $11.77 \pm 0.15$ \\
& & \method{}
& $\mathbf{6.73 \pm 0.02}$
& $\mathbf{8.21 \pm 0.06}$
& $\mathbf{13.03 \pm 0.07}$
& $\mathbf{13.47 \pm 0.10}$ \\

\cmidrule(lr){2-7}

& \multirow{2}{*}{$50$}
& \textsc{Action-BED}
& $3.20 \pm 0.12$
& $6.13 \pm 0.11$
& $13.29 \pm 0.07$
& $13.44 \pm 0.09$ \\
& & \method{}
& $\mathbf{1.46 \pm 0.08}$
& $\mathbf{2.82 \pm 0.03}$
& $\mathbf{15.86 \pm 0.07}$
& $\mathbf{16.37 \pm 0.11}$ \\

\midrule

\multirow{6}{*}{$5$}

& \multirow{2}{*}{$30$}
& \textsc{Action-BED}
& $\mathbf{4.26 \pm 0.01}$ & $5.84 \pm 0.01$ & $6.52 \pm 0.04$ & $6.55 \pm 0.05$ \\
& & \method{}
& $4.32 \pm 0.01$ & $\mathbf{5.76 \pm 0.01}$ & $6.57 \pm 0.03$ & $6.61 \pm 0.03$ \\

\cmidrule(lr){2-7}

& \multirow{2}{*}{$50$}
& \textsc{Action-BED}
& $2.74 \pm 0.02$ & $4.22 \pm 0.06$ & $10.26 \pm 0.16$ & $10.44 \pm 0.19$ \\
& & \method{}
& $\mathbf{2.65 \pm 0.01}$ & $\mathbf{4.03 \pm 0.01}$ & $\mathbf{11.16 \pm 0.09}$ & $\mathbf{11.60 \pm 0.13}$ \\

\cmidrule(lr){2-7}

& \multirow{2}{*}{$75$}
& \textsc{Action-BED}
& $1.61 \pm 0.08$ & $2.76 \pm 0.05$ & $14.69 \pm 0.50$ & $17.02 \pm 1.47$ \\
& & \method{}
& $\mathbf{1.45 \pm 0.04}$ & $\mathbf{2.48 \pm 0.02}$ & $\mathbf{15.34 \pm 0.06}$ & $\mathbf{18.92 \pm 0.42}$ \\

\bottomrule
\end{tabular}
\end{table}

\paragraph{Scaling of training cost with horizon.}
We further verify that the performance gains of \method{} do not arise from a larger optimization budget. Across methods, we keep the policy architecture, batch size, number of optimization steps, optimizer, and training protocol fixed, so that increasing the horizon changes only the cost of processing longer acquisition trajectories. The multistep objective reuses the intermediate representations already produced during the rollout and only evaluates the downstream loss at additional prefixes. Consequently, \method{} achieves its improved terminal and Random-Horizon performance with little to no additional training cost relative to the corresponding terminally trained policy with \textsc{Action-BED} as reported in Table~\ref{tab:lf-training-time}. In particular, its computational scaling with $T$ closely follows that of \textsc{Action-BED}, indicating that dense supervision improves how the available training signal is used rather than relying on additional optimization compute.

\begin{table}[t]
\centering
\small
\caption{
\textbf{Training time for source location finding.}
Wall-clock training time (hours) on a single GPU under matched architectures and optimization budgets.
All methods are trained for a target budget of $300$k gradient steps.
DAD runs exceeding the five-day wall-clock limit are stopped early; for these runs, we additionally report the fraction of the prescribed training budget completed at termination.
}
\label{tab:lf-training-time}
\setlength{\tabcolsep}{6pt}
\begin{tabular}{cccccc}
\toprule
$d$ & $T$ & \textsc{Action-BED} & \method{} & \textsc{DAD} & DAD completed (\%) \\
\midrule
    \multirow{3}{*}{$2$}
    & $30$ & 13.88 & 13.96 & 32.4  & 100 \\
    & $50$ & 31.52 & 31.21 & 119.8 & $93.3$ \\
    & $75$ & 65.86 & 66.00 & 119.7 & $63.5$ \\

    \midrule

    \multirow{4}{*}{$5$}
    & $30$  & 13.79  & 13.95  & 43.3  & 100 \\
    & $50$  & 31.54  & 31.62  & 94.3  & 100 \\
    & $75$  & 66.12  & 66.63  & 119.7 & $77.5$ \\
    & $100$ & 110.62 & 111.10 & 119.6 & $43.3$ \\

    \bottomrule
\end{tabular}
\end{table}

\subsection{Stochastic Double Pendulum}
\label{app:double_pendulum}

We further evaluate \method{} on the stochastic double-pendulum benchmark of \citet{testbed}, adapted from \citet{iqbal2024nesting}. Unlike in source location finding, observations are not exchangeable: each one depends on the previous state and on the applied control, so a design affects both the immediate observation and the subsequent evolution of the system.

\paragraph{Setting.}
The state $y_t=(q_{1,t},q_{2,t},\dot{q}_{1,t},\dot{q}_{2,t})^\top\in\R^4$ collects the two joint angles and their angular velocities, and is observed directly. The unknown parameters are the link masses and lengths, $\theta=(m_1,m_2,l_1,l_2)^\top$, with prior $\log\theta\sim\mathcal{N}(0,0.01\,I_4)$. At each step, the design policy selects joint torques $\xi_t\in[-4,4]\times[-2,2]$, and the state follows the Euler--Maruyama discretization of the controlled double-pendulum dynamics,
\[
    y_t = y_{t-1} + \Delta t\, f_\theta(y_{t-1},\xi_t) + \sigma\sqrt{\Delta t}\,\varepsilon_t,
    \qquad
    \varepsilon_t\sim\mathcal{N}(0,I_4),
\]
with $\Delta t=0.05$, $\sigma=0.1$, $T=50$, and the pendulum initially at rest, $y_0=0$. The drift $f_\theta$ combines gravity ($g=9.81$) and the applied torques; we refer to \citet{rossa2026actionbed} for its explicit form.

\paragraph{Losses and training.}
At each step, the action policy estimates the parameters, $\hat{\theta}_t=\pi_a(h_t)$, evaluated with $\ell_{\mathrm{MSE}}(\theta,\hat{\theta}_t)=\frac{1}{4}\|\hat{\theta}_t-\theta\|_2^2$. We report the terminal MSE and the RH-MSE in~\eqref{eq:lf-rh-mse} with $\gamma=0.95$. Following \citet{rossa2026actionbed}, the loss-driven methods are trained on the coordinate-wise log-MSE surrogate $\frac{1}{4}\sum_{j=1}^{4}\bigl[e_{t,j}^2+\log(e_{t,j}^2+\epsilon)\bigr]$, where $e_t=\hat{\theta}_t-\theta$ and $\epsilon=10^{-6}$: \textsc{Action-BED} applies it at $t=T$ only, and \method{} sums it over all steps with weights $\lambda_t\propto\gamma^{T-t}$. \textsc{DAD} maximizes sPCE with $L=8{,}192$ contrastive samples, since with $L=2{,}000$ the bound is already close to its ceiling $\log(L+1)$ for random designs. All design policies share the architecture of Appendix~\ref{app:architecture}.

\paragraph{Evaluation protocol.}
As for source location finding, we freeze each trained design policy and fit a new multistep action network on top of it using the \method{} objective, with the same architecture and budget for every method. Both metrics are computed from this network on $50{,}000$ evaluation trajectories shared across methods and seeds; the terminal MSE is its error at $t=T$. Hyperparameters are listed in Table~\ref{tab:double_pendulum_hyperparams}.

\begin{table}[h]
    \centering
    \caption{\textbf{Stochastic double pendulum:} training hyperparameters.}
    \label{tab:double_pendulum_hyperparams}
    \begin{tabular}{lccc}
        \toprule
        Hyperparameter & \textsc{DAD} & \textsc{Action-BED} & \method{} \\
        \midrule
        \multicolumn{4}{l}{\textit{Policy training}} \\
        Batch size               & $1{,}024$ & $2{,}000$ & $2{,}000$ \\
        Training iterations      & $1.5\times10^5$ & $1.5\times10^5$ & $1.5\times10^5$ \\
        Training seeds           & $5$ & $5$ & $5$ \\
        Contrastive samples, $L$ & $8{,}192$ & -- & -- \\
        \midrule
        \multicolumn{4}{l}{\textit{Policy optimization}} \\
        Optimizer                & Adam & Adam & Adam \\
        Betas, $\beta$           & $(0.9, 0.999)$ & $(0.9, 0.999)$ & $(0.9, 0.999)$ \\
        Learning rate            & $5\times10^{-4}$ & $5\times10^{-4}$ & $5\times10^{-4}$ \\
        Scheduler                & ExpLR & ExpLR & ExpLR \\
        Decay                    & $0.95$ & $0.95$ & $0.95$ \\
        Decay period             & $2{,}500$ & $2{,}500$ & $2{,}500$ \\
        \midrule
        \multicolumn{4}{l}{\textit{Action-policy retraining}} \\
        Batch size               & $2{,}000$ & $2{,}000$ & $2{,}000$ \\
        Retraining iterations    & $1.5\times10^5$ & $1.5\times10^5$ & $1.5\times10^5$ \\
        Learning rate            & $5\times10^{-4}$ & $5\times10^{-4}$ & $5\times10^{-4}$ \\
        Betas, $\beta$           & $(0.9, 0.999)$ & $(0.9, 0.999)$ & $(0.9, 0.999)$ \\
        \bottomrule
    \end{tabular}
\end{table}

\begin{table}[h]
    \centering
    \caption{\textbf{Stochastic double pendulum ($T=50$).}
    Terminal MSE and RH-MSE ($\gamma=0.95$) of the retrained multistep action network
    for estimating the physical parameters.
    Mean $\pm$ standard error over five training seeds, on $50{,}000$ shared evaluation trajectories.}
    \label{tab:double_pendulum_results}
    \begin{tabular}{lcc}
        \toprule
        Method & MSE ($10^{-4}$) $\downarrow$ & RH-MSE ($10^{-4}$) $\downarrow$ \\
        \midrule
        \textsc{Random}     & $18.588 \pm 0.054$ & $27.552 \pm 0.052$ \\
        \textsc{DAD}        & $1.359 \pm 0.082$ & $4.395 \pm 0.268$ \\
        \textsc{Action-BED} & $1.236 \pm 0.011$ & $4.444 \pm 0.172$ \\
        \method{}           & $\mathbf{1.133 \pm 0.006}$ & $\mathbf{4.020 \pm 0.017}$ \\
        \bottomrule
    \end{tabular}
\end{table}

\paragraph{Results.}
Table~\ref{tab:double_pendulum_results} shows that \method{} attains the lowest terminal MSE and RH-MSE. All learned policies improve substantially over \textsc{Random} designs. Relative to \textsc{Action-BED}, \method{} reduces terminal MSE by about $8\%$ and RH-MSE by about $10\%$, even though its objective does not target the terminal step exclusively. \textsc{DAD} has the highest terminal MSE among the learned policies and is the least stable across seeds, while the RH-MSE of \textsc{Action-BED} is also sensitive to the training seed; \method{} is markedly more consistent on both metrics. Multistep supervision thus also improves terminal optimization in a setting with nonlinear controlled dynamics and non-exchangeable observations.

\end{document}